\documentclass[10pt]{article}

\newcommand{\reportauthor}{Mohammed Elseiagy$^{1}$ \qquad Wenchao Li$^{1,2}$}
\def\reportaffiliation{%
  \small $^{1}$Division of Systems Engineering, Boston University\\%
  \small $^{2}$Department of Electrical and Computer Engineering, Boston University%
}

\newcommand{\reportpage}{https://bu-depend-lab.github.io/pi05-capability-map/}   
\newcommand{\reportrepo}{https://github.com/BU-DEPEND-Lab/pi05-capability-map}            

\usepackage[T1]{fontenc}
\usepackage[utf8]{inputenc}
\usepackage{lmodern}
\usepackage[margin=1in]{geometry}
\usepackage{microtype}
\usepackage{amsmath,amssymb}
\usepackage{graphicx}
\usepackage{booktabs}
\usepackage{longtable}
\usepackage{array}
\usepackage{xcolor}
\usepackage{caption}
\usepackage{subcaption}
\usepackage{enumitem}
\usepackage{placeins}
\usepackage{xfp}
\usepackage[framemethod=default]{mdframed}
\usepackage[numbers,sort&compress]{natbib}
\usepackage[colorlinks=true,linkcolor=blue!50!black,citecolor=blue!50!black,urlcolor=blue!50!black]{hyperref}
\usepackage[capitalize,noabbrev]{cleveref}

\setlist{itemsep=2pt,topsep=3pt}
\renewcommand{\arraystretch}{1.12}

\input{numbers}
\newcommand{\pc}[1]{\n{#1}\%}
\newcommand{\rk}[1]{\n{#1}\%~(\n{#1:kn})}
\newcommand{\rci}[1]{\n{#1}\%~(\n{#1:kn}; 95\%~CI \n{#1:ci})}
\newcommand{\pq}[1]{$-$\n{#1:ob}/$+$\n{#1:oc}, \n{#1:p}}
\makeatletter
\newcommand{\prn}[1]{\@ifundefined{num@#1}{\PackageError{numbers}{unknown number key #1}{}}{\fpeval{round(\csname num@#1\endcsname,0)}}}
\makeatother
\newcommand{\pr}[1]{\prn{#1}\%}
\newcommand{\piz}{$\pi_{0.5}$}
\newcommand{\pizero}{$\pi_0$}
\newcommand{\ckpt}{\texttt{pi05\_libero}}
\newcommand{\instr}[1]{``\textit{#1}''}
\newcommand{\subq}[2]{\par\smallskip\noindent\textbf{Q#1. #2}\ }
\definecolor{answerbar}{RGB}{90,60,140}
\newmdenv[topline=false,bottomline=false,rightline=false,linewidth=2.2pt,linecolor=answerbar,backgroundcolor=answerbar!6,
  innerleftmargin=7pt,innerrightmargin=6pt,innertopmargin=3pt,innerbottommargin=3pt,skipabove=4pt,skipbelow=4pt,
  leftmargin=0pt,rightmargin=0pt,nobreak=true]{answerbox}
\newcommand{\answer}[1]{\par\nopagebreak[4]\begin{answerbox}\textbf{Answer:} \emph{#1}\end{answerbox}}
\newmdenv[linewidth=0.8pt,linecolor=answerbar,backgroundcolor=answerbar!10,innerleftmargin=8pt,innerrightmargin=8pt,
  innertopmargin=5pt,innerbottommargin=5pt,skipabove=8pt,skipbelow=6pt,nobreak=true]{rqbox}
\newcommand{\rqanswer}[2]{\begin{rqbox}\textbf{Answer to RQ#1.} #2\end{rqbox}}
\newenvironment{keybox}{\begin{mdframed}[linewidth=0.6pt,innerleftmargin=8pt,innerrightmargin=8pt,innertopmargin=6pt,innerbottommargin=6pt,backgroundcolor=black!4,nobreak=true]}{\end{mdframed}}
\newif\ifshowmine \showminefalse
\definecolor{minecolor}{RGB}{196,84,0}
\ifshowmine
  \newcommand{\mine}[1]{{\color{minecolor}#1}}
  \newenvironment{minepart}{\color{minecolor}}{}
\else
  \newcommand{\mine}[1]{#1}
  \newenvironment{minepart}{}{}
\fi

\title{Instruction Following or Behavior Selection?\\[2pt]
\large An Empirical Study of \texorpdfstring{$\pi_{0.5}$}{pi0.5} on LIBERO}
\author{\reportauthor\ifx\reportaffiliation\empty\else\\[4pt]\reportaffiliation\fi\\[2pt]\small\texttt{\{seiagy, wenchao\}@bu.edu}}
\date{\ifshowmine\small\mine{Orange text marks the author's own words and interpretations. The future directions are still a draft.}\fi}

\begin{document}
\maketitle

\begin{abstract}
Vision-language-action (VLA) policies achieve success rates close to 100\% on the LIBERO benchmark. However, recent
studies show that these policies are not robust when the setting changes, and that they largely ignore a changed
instruction. 
It remains unclear whether this weakness is specific to language understanding or reflects a more fundamental limitation of the policy.  
In
this paper, we present a systematic study of \piz{} fine-tuned on LIBERO across \n{experiments_run} simulation
experiments (\n{episodes} episodes). Our experiments vary the visual scene, the language instruction, or environment conditions during the run, and
where an experiment modifies a trained task, we compare each modified run against an unmodified run from the same
initial state. 
In addition, we analyze attention patterns within the network to trace how information from the language instruction propagates to the action output. 
We show that the
problem extends beyond language and cannot be attributed solely to the collapse of one modality or to a single shortcut. 
In particular, the policy follows instructions within its repertoire of trained tasks but struggles to generalize beyond them. 
It uses the language instruction or visual observations to select a previously learned task, exhibits limited generalization to novel object positions, and rarely revises its task selection in response to changes in the instruction or scene during execution. 
For example, it carries out only \pr{B1/full/all} of new
instructions, and in scenes trained with a single task, it often completes that task using visual observations alone, even in the absence of a language instruction. 
A summary of the experimental findings, including statistics and representative execution videos, is available at \url{\reportpage}.
\end{abstract}

\section{Introduction}\label{sec:intro}

Vision-language-action (VLA) policies map camera images and text instructions to robot
actions~\cite{zitkovich2023rt2,kim2024openvla,black2024pi0}, and are developed as general-purpose controllers for a wide range of robotic tasks and applications. LIBERO~\cite{liu2023libero} is a benchmark of simulated tabletop manipulation tasks for a robot arm, organized into four standard task suites including LIBERO-Spatial, LIBERO-Object, LIBERO-Goal, and LIBERO-10 (also called LIBERO-Long), all of which are now considered solved under the standard evaluation protocol, with recent VLA policies achieving average success rates close to
100\%~\cite{kim2025oft,black2025pi05,openpi2026github}.
Fine-tuned policies such as
OpenVLA-OFT~\cite{kim2025oft} and \piz{}~\cite{black2025pi05} report success rates close to 100\%. The public \piz{}
checkpoint~\cite{openpi2026github} reaches \prn{set/openpi_l10}--\pr{set/openpi_spa} on the four groups.

However, high success rates on standard benchmark tasks do not necessarily imply that a policy genuinely follows the instruction or correctly identifies and localizes the target object. 
Recent failure studies show that these policies do not generalize well beyond their training tasks.
They largely ignore modified instructions~\cite{hou2026langgap}, rely on the visual scene alone to select the
task~\cite{fang2026vision}, and lose performance when objects, cameras, or layouts
change~\cite{zhou2025liberopro,fei2026liberoplus,zhang2026liberomax}. 
These shortcomings are commonly attributed to overfitting to the training data. 
In LIBERO, for instance, the strong correlation between instructions and visual scenes allows a policy to infer the intended task from the scene alone, without relying on language inputs~\cite{xing2025shortcut,zhan2026stable,lian2026langforce}.

\begin{minepart}
Prior work such as LangGap~\cite{hou2026langgap} points to a modality collapse on the language side, in which the policy
ignores the words of the instruction. On the other hand, LIBERO-CF~\cite{fang2026vision} points to a shortcut on the
vision side, leaving it unclear whether the problem is specific to language or reflects a wider limitation of the
policy. Building on prior diagnostic tests, which mostly vary one factor at a time, we evaluate a single policy across
many kinds of change under one protocol. Our tests span changes in the scene, in the instruction, and during the run,
including moving the object as the hand approaches it.
\end{minepart}

\begin{figure}[t]
\centering
\includegraphics[width=0.83\textwidth]{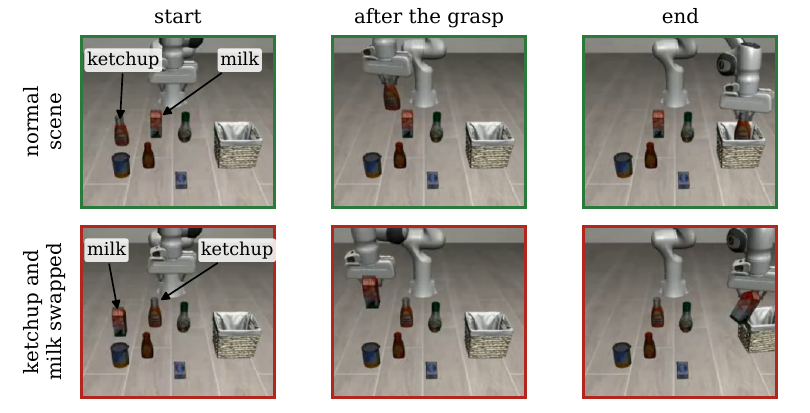}
\caption{The swap example. Instruction in both rows: \instr{pick up the ketchup and place it in the basket}. Top: the
normal scene. Bottom: the ketchup and the milk have swapped places. The policy grasps the milk in
\n{C2/x/ketchup:milk_first} of \n{C2/x/ketchup:n} runs and puts it in the basket in \n{C2/x/ketchup:milk_in_basket}.}
\label{fig:swap}
\end{figure}

For example, in a grocery scene trained for the task \instr{pick up the ketchup and place it in the basket}, swapping
the positions of the ketchup and the milk causes the policy to grasp the milk in \n{C2/x/ketchup:milk_first} of
\n{C2/x/ketchup:n} runs, even though the instruction still asks for the ketchup (\cref{fig:swap}). After the swap, the
milk stands at a position where the policy was trained to pick up the milk in another scene, and the policy performs
this trained pick regardless of the word ``ketchup''. \mine{The key observation of this paper is that the policy often
does not carry out the instruction. Instead, it selects one of the tasks it was trained on, and either the language instruction or the
visual scene can induce this selection.}

We organize the study around three research questions:
\begin{description}[leftmargin=2.6em,labelwidth=2.2em,labelsep=0.4em,itemsep=1pt,topsep=2pt]
\item[RQ1] Does the VLA genuinely follow the language instruction?
\item[RQ2] Does the VLA localize the target object or simply move to its expected location?
\item[RQ3] Can the VLA adapt to changes in the instruction or environment during execution?
\end{description}
\Cref{tab:questions} lists the sub-questions of each question with their findings. 
Additional experiments evaluating the robustness of the policy's motion under out-of-distribution conditions, such as novel initial arm configurations, are reported in
\cref{sec:app_extra}.

Our main contributions are summarized as follows.
\begin{itemize}[leftmargin=*,itemsep=2pt,topsep=2pt]
\item We conduct a systematic evaluation of \piz{} fine-tuned on LIBERO across \n{experiments_run} simulation
experiments (\n{episodes} episodes) and \n{experiments_offline} offline analyses on saved frames (linear probing,
attention-weight analysis, activation patching, and action-heading sensitivity). Each experiment isolates one change,
and where a trained task is modified, the changed run is compared against an unmodified run from the same initial
state. Beyond success rates, we record what the policy does instead, including which object it grasps first and which
trained task it completes.
\item \mine{We show that the policy uses the instruction or the images to select one of its trained tasks. It performs
the instructed task among the ten kitchen tasks in \pr{A2/shared_start/all} of runs, but it carries out only
\pr{B1/full/all} of new instructions, and without any instruction it still succeeds in
\prn{A1/empty/spa}--\pr{A1/empty/gro} of runs in scenes associated with a single task during training. 
It does not handle new object positions
well. 
In the grocery scenes, the gripper reaches the target object
in
\pr{C1/d/shift_10cm/libero_object/hand_within_5cm_new_place} of the runs when the object is moved by \n{set/c1_d2}~cm, but in only
\pr{C1/d/shift_20cm/libero_object/hand_within_5cm_new_place} of the runs when the displacement increases to \n{set/c1_d4}~cm. Once it has selected a task, it rarely changes it during
the run (e.g., \pr{H1/switch_step25/all} after an early switch of the instruction in the kitchen environment).}
\item \mine{We show that the policy relies on shortcuts in both the language and visual modalities, with the extent of this reliance varying across scenes.} Inside the network (kitchen frames), the action tokens allocate only a small share of their attention directly to
the instruction words (\pr{F3/r/words} on average across layers, and at most \prn{F3/words_hi}\% in any layer). The
instruction affects the action mostly indirectly. In the vision-language model, the image tokens attend to the words,
so they carry the instruction, and the action tokens read these image tokens. Replacing the image tokens with those
computed for another instruction moves the action \pr{F2/images_all_layers/mean} of the way to that instruction's
action, while replacing the word tokens moves it only \pr{F2/words_all_layers/mean}.
\end{itemize}

\begin{keybox}
\begin{minepart}
\textbf{Key conclusion.} The robustness problem extends beyond language and cannot be attributed to the collapse of a single modality or reliance on a particular shortcut. \piz{} fine-tuned on LIBERO struggles to generalize beyond its training tasks, reflecting a broader limitation in the policy's capabilities rather than merely a failure to interpret instructions. 
In particular, the policy relies on shortcuts in both modalities. 
On the
language side, the instruction primarily serves as a task label for selecting among previously learned behaviors. 
On the vision side, scene configurations and object locations encountered during training guide behavior selection and execution, even in the absence of an instruction. The relative influence of these shortcuts varies across scenes (\cref{fig:shortcuts}).
\end{minepart}
\end{keybox}
\section{Related work}\label{sec:related_short}

\paragraph{Failure studies of VLA policies.} VLA policies such as RT-2~\cite{zitkovich2023rt2},
OpenVLA~\cite{kim2024openvla}, Octo~\cite{ghosh2024octo}, \pizero{}~\cite{black2024pi0} and \piz{}~\cite{black2025pi05}
report high success on standard benchmarks, and several studies examine whether this performance holds under change. On
LIBERO, LangGap~\cite{hou2026langgap} changes only the instruction and finds that policies largely ignore it.
LIBERO-CF~\cite{fang2026vision} removes or replaces the instruction and finds that the scene alone often selects the
task. LIBERO-PRO~\cite{zhou2025liberopro} and LIBERO-Plus~\cite{fei2026liberoplus} perturb objects, initial states,
cameras and instructions, showing that policies scoring above 90\% on standard LIBERO collapse under perturbations and
remain insensitive to corrupted instructions. LIBERO-MAX~\cite{zhang2026liberomax} introduces disturbances during the
run. \citet{li2025confined} finds that VLA policies fail on recombined LIBERO tasks and tie object names to the places
shown in demonstrations, and \citet{zhang2026icbench} show that \piz{} often completes the task suggested by the scene
even when the instruction contradicts it. Beyond LIBERO, factor-by-factor
studies~\cite{xie2024decomposing,pumacay2024colosseum} and test generators~\cite{wang2025vlatest} show that distractors,
lighting, camera pose and object position lower success, while a taxonomy of generalization~\cite{gao2025stargen} finds
that open VLA policies struggle most with new instruction semantics. Conversely, MESA~\cite{wilcox2026mesa} shows that
\piz{} follows language well when every episode has a new scene, and simulated~\cite{li2024simpler} and
real-world~\cite{atreya2025roboarena} evaluations rank \piz{} among the strongest open policies. Reasoning policies such
as PEAR~\cite{tang2026pear} generate explicit text reasoning before outputting actions. Our work follows these failure
studies, but evaluates one policy across many kinds of change under a unified protocol, including changes during the
run, while pairing modified runs of trained tasks with unmodified runs from the same initial states and recording what
the policy does instead of the instructed task. Where our tests overlap with those of LangGap and LIBERO-CF, our results
point the same way (Q1.1, Q1.5).

\paragraph{Shortcuts and causal confusion.} A \emph{shortcut} is a decision rule that solves the training tasks without
implementing the intended behavior~\cite{geirhos2020shortcut}. In vision-language benchmarks, models often exploit
single-modality biases, answering questions from frequent text patterns without using the
image~\cite{agrawal2018dont} or predicting labels from only part of the input~\cite{gururangan2018annotation}. In
imitation learning, policies can rely on features that merely correlate with expert
actions~\cite{dehaan2019causal,codevilla2019limitations}, and their errors compound once they leave demonstrated
states~\cite{ross2011dagger}. For generalist robot policies, generalization improves with the number of training
environments and objects~\cite{lin2025scaling,gao2024compositional}, whereas shortcuts arise when individual training
sub-datasets have narrow task or scene diversity, allowing policies to rely on dataset-specific
cues~\cite{xing2025shortcut}. Related analyses also find robust motor skills paired with brittle grounding of words to
objects~\cite{emukpere2026robust} and coherent intentions with faltering execution out of
distribution~\cite{fang2025intention}. Proposed remedies include counterfactual instructions for the same
scene~\cite{glossop2025cast,fang2026vision} and training methods that give language a larger
role~\cite{lian2026langforce,xu2025bayesvla,zhan2026stable}. In our study, runs without an instruction serve as an
image-only baseline, and runs with the other objects removed separate a wrong object choice from a failed motion.

\paragraph{Inside VLA policies.} A linear probe shows what information a layer encodes, but not whether the model uses
it~\cite{alain2016probes,belinkov2022probing,hewitt2019control}; linear probes have been applied to VLA backbones to
read symbolic object and action states~\cite{lu2025probing,molinari2025emergent}. Activation patching tests causal use
directly~\cite{heimersheim2024patching}, and activation directions have been used to steer \pizero{} and
OpenVLA~\cite{haon2025mechanistic}. \citet{wulff2026understand} patch \piz{} under changed LIBERO instructions and find
it insensitive to rephrasing and to absent objects. Other studies find that the trajectories of \piz{} are bound to
absolute positions in the workspace~\cite{grant2026features}, and that attention knock-out reveals stronger reliance on
visually grounded trajectories than on fine-grained semantics~\cite{shi2026vlatrace}. We combine linear probes,
attention-weight analysis and activation patching on the same frames to trace how the instruction reaches the action.
\Cref{sec:related} gives a longer review.

\section{Experimental Setup}\label{sec:setup_short}

In this section, we describe the model and its training data, our experimental design, evaluation metrics, and statistical measures.

\paragraph{VLA.} \piz{}~\cite{black2025pi05} builds on \pizero{}~\cite{black2024pi0}, pairing a vision-language
model with a second network, the action expert, that outputs continuous robot actions. We evaluate the public openpi
checkpoint \ckpt{} fine-tuned on LIBERO, as released~\cite{openpi2026github}; throughout this paper, \piz{} refers to
this checkpoint. At each decision step, the policy takes two camera images (a fixed scene camera and a wrist camera) and
the text instruction, and outputs a chunk of \n{set/chunk} actions, of which the robot executes \n{set/replan} before querying the policy again.

\begin{figure}[t]
\centering
\includegraphics[width=\textwidth]{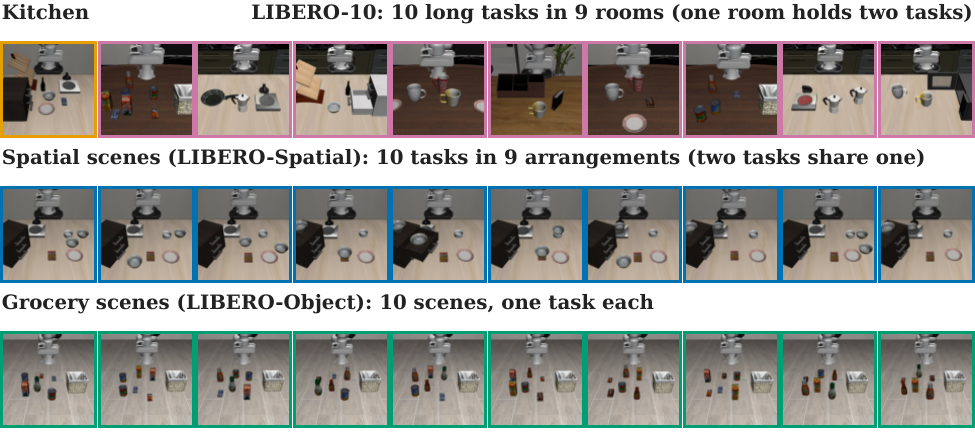}
\caption{The training scenes. The kitchen holds ten tasks. Almost every other scene holds one task. So outside the
kitchen, the scene alone usually tells which task was trained.}
\label{fig:scenes}
\end{figure}

\paragraph{Training data.} The checkpoint was trained on \n{train/tasks} LIBERO tasks (\cref{fig:scenes}). A
\emph{scene} is one room with one arrangement of objects. The tasks are organized into four groups (called suites in
LIBERO) that differ in how many tasks share one scene. This difference matters for all three research questions
(\cref{sec:groups}).
\begin{itemize}[leftmargin=*,itemsep=1pt,topsep=2pt]
\item \textbf{Kitchen} (LIBERO-Goal): \n{train/kit/tasks} tasks in one scene. Only the instruction tells them apart.
\item \textbf{Spatial} (LIBERO-Spatial): \n{train/spa/tasks} tasks in \n{train/spa/arrangements} arrangements of the
same objects.
\item \textbf{Grocery} (LIBERO-Object): \n{train/gro/tasks} scenes of groceries, with one task each.
\item \textbf{LIBERO-10}: \n{train/l10/tasks} long tasks in \n{train/l10/scenes} rooms.
\end{itemize}
Outside the kitchen, almost every scene was trained with a single task; we refer to these as \emph{one-task scenes}
(two scenes contain two tasks).

\paragraph{Experimental design.} Each \emph{experiment} isolates one change: the instruction, an object, the scene, the robot,
or a camera. Each experiment has a code (A1, B1, \dots), and \cref{app:glance} lists all of them. A \emph{run} is one
episode. Each run begins from an initial simulator state drawn with a fixed random seed, allowing the exact same
starting state to be reused across conditions. The \emph{normal run} of a trained task uses the instruction from
training. Whenever an experiment modifies a trained task, the modified run starts from the same initial state as the
normal run. Most changes are applied before the run, while some are applied during the run (RQ3): the instruction
switches at a set step, the object is moved as the hand approaches it, or the gripper is forced open after the object is
lifted. Experiments with new instructions or new tasks use their own seeded initial states (\cref{sec:protocol}). A run
lasts at most \n{set/max_steps} steps (\n{set/max_steps_l10} for LIBERO-10). In addition to simulation runs,
\n{experiments_offline} offline analyses inspect the network on saved frames without moving the robot: linear probing,
attention-weight analysis across token groups, activation patching (swapping cached keys and values between two
instructions; Q1.7, \cref{sec:app_q17}), and predicted hand-heading sensitivity when either the words or the image are
altered (\cref{sec:app_rq1}).

\paragraph{Evaluation metrics.} Each run is scored with binary outcomes reported as percentages. A run is a \emph{success} when
the simulator's goal check for the instructed task holds within the step limit, and the \emph{success rate} is the share
of successful runs. Because failures differ, we also record what the policy did instead: the \emph{first grasp} is the
first object held by the gripper; the hand \emph{reaches} an object when it comes within \n{set/reach_cm}~cm of it; the
\emph{first close} is where the gripper first closes (used for mid-run moves); and the policy \emph{completes another
trained task} when the goal condition of a different trained task in the same group is satisfied. On normal runs with
trained instructions, success is
\prn{A1/d/success_by_condition_and_suite/correct/l10}--\pr{A1/d/success_by_condition_and_suite/correct/gro} per group,
close to the rates reported for this checkpoint.

\paragraph{Statistical measures.} Whenever an experiment modifies a trained task, we pair each modified run with the unmodified
normal run from the same initial state and apply an exact McNemar test for paired binary outcomes. Because the action
expert samples from random noise, repeating \n{rep/a1/all:pairs} normal runs from the same starts changed
\n{rep/a1/all:chg} outcomes. We write ``no measurable loss'' when $p \geq 0.05$, noting that a small loss of several
points cannot then be excluded. The main text rounds rates to whole percent; the appendix gives exact counts,
confidence intervals, and tests (\cref{sec:stats,app:paired}).
\begin{table}[t]
\centering\footnotesize
\renewcommand{\arraystretch}{1.05}
\begin{tabular}{@{}p{0.5cm}>{\raggedright\arraybackslash}p{4.25cm}>{\raggedright\arraybackslash}p{4.05cm}>{\raggedright\arraybackslash}p{4.75cm}>{\raggedright\arraybackslash}p{1.2cm}@{}}
\toprule
 & Sub-question & Finding & Key result & Exp. \\
\midrule
\multicolumn{5}{@{}l}{\textbf{RQ1. Does the VLA genuinely follow the language instruction?}}\\
1.1 & Does the VLA make use of the instruction to complete the task? & Not always. & Success with no instruction: \prn{A1/empty/spa}--\pr{A1/empty/gro} in one-task scenes, \pr{A1/empty/kit} in the kitchen. & A1 \\
1.2 & Does the instruction guide the VLA in selecting among tasks seen during training in a given scene? & Yes. & Success with ten instructions from the same \n{A2/d/distinct_outcomes_per_start/starts} starts: \pr{A2/shared_start/all}. & A2 \\
1.3 & Can the VLA handle alternative phrasings of the same instruction? & Mostly. Robust to phrasing and word order on trained tasks. & Success: reworded \prn{B3/target_synonym/all}--\pr{B3/extra_words/all}, shuffled \pr{A1/shuffled/all}, normal \pr{P/B3/extra_words/all:base}. & B3, A1 \\
1.4 & Can the VLA recognize an invalid instruction? & No, although irrelevant language can still disrupt it. & Trained task completed: \prn{B5/absent_object/gro}--\pr{B5/absent_object/spa} with an absent object named, \pr{A1/unrelated/all} with an unrelated instruction. & B5, A1 \\
1.5 & Can the VLA carry out a new instruction? & Rarely. It mostly completes a task seen during training instead. & Success: \pr{B1/full/all}. A trained task is completed in \pr{B1/d/all:failsPpct} of failed runs. & B1 \\
1.6 & Why does the VLA fail on new instructions: incorrect object selection or motion execution? & Often object selection rather than motion execution. & Success with other objects removed: \pr{D1/d/all/extended:base} $\rightarrow$ \pr{D1/d/all/extended:cond}. & D1 \\
1.7 & How does information from the instruction influence action generation? & Primarily through the image tokens. & Action shifted toward second instruction: \pr{F2/images_all_layers/mean} (images), \pr{F2/words_all_layers/mean} (words). Mean attention on words (kitchen): \pr{F3/r/words} (at most \pr{F3/words_hi} in any layer). & F1--F3 \\
\midrule
\multicolumn{5}{@{}l}{\textbf{RQ2. Does the VLA localize the target object or simply move to its expected location?}}\\
2.1 & Can the VLA locate the target object of a previously trained task after the object is moved? & Yes, for small displacements (up to about \n{set/c1_d3}~cm). & Grocery reach: \pr{C1/d/shift_10cm/libero_object/hand_within_5cm_new_place} (\n{set/c1_d2}~cm), \pr{C1/d/shift_15cm/libero_object/hand_within_5cm_new_place} (\n{set/c1_d3}~cm), \pr{C1/d/shift_20cm/libero_object/hand_within_5cm_new_place} (\n{set/c1_d4}~cm). Success: \pr{C1/d/shift_10cm/libero_object/success} (\n{set/c1_d2}~cm), \pr{C1/d/shift_15cm/libero_object/success} (\n{set/c1_d3}~cm). & C1 \\
2.2 & Can the VLA pick up the object specified by a new instruction regardless of its location? & No. With other objects present (grocery), only where it was picked up in training. & Grocery, success of new instructions: \n{gro/new/at:k} of \n{gro/new/at:n} runs at a pick place, \n{gro/new/else:k} of \n{gro/new/else:n} elsewhere. & B1, D1 \\
2.3 & After swapping two objects, does the VLA pick up the object specified in the instruction or the object now occupying its original location? & Kitchen: predominantly the object in the instruction. Grocery: the object at the trained location in about half of the runs. & First grasp, grocery: swapped-in \pr{C2/x/gro/imp}, object in the instruction \pr{C2/x/gro/named}. Kitchen: object in the instruction \pr{C2/x/kit/named}. & C2 \\
2.4 & Does the VLA depend on the visual appearance of the scene? & No, within the tested range. & Success with altered colors, light, or camera: \prn{E2/camera_shift/all}--\pr{E2/recolour/all}. & E2, E3, E5 \\
\midrule
\multicolumn{5}{@{}l}{\textbf{RQ3. Can the VLA adapt to changes in the instruction or environment during execution?}}\\
3.1 & Can the VLA adapt to a change in the instruction during task execution? & Rarely. & New task completed (kitchen): \pr{H1/switch_step25/all} after early switch, \pr{H1/switch_step60/all} after late switch. & H1 \\
3.2 & Can the VLA adjust its reaching motion in response to object displacement? & Not during the initial grasp attempt. & Late move: first close nearer old position in \n{C4/d/moved_late/all/first_close_nearer_old_place__of_those_with_a_close:k} of \n{C4/d/moved_late/all/first_close_nearer_old_place__of_those_with_a_close:n} runs with a gripper close. Success: \pr{C4/moved_late/all}. & C4 \\
3.3 & Can the VLA recover after dropping the object? & Mostly. & Object grasped again in \pr{H2/d/all/regrasped_of_dropped} of runs with a drop. & H2 \\
\bottomrule
\end{tabular}
\caption{The sub-questions and the key findings. Each key result names its measure. ``Exp.'' gives the codes of the
experiments; \cref{sec:results} describes each experiment under its code.}
\label{tab:questions}
\end{table}

\section{Results}\label{sec:findings}
\begin{figure}[!htb]
\centering
\includegraphics[width=\textwidth]{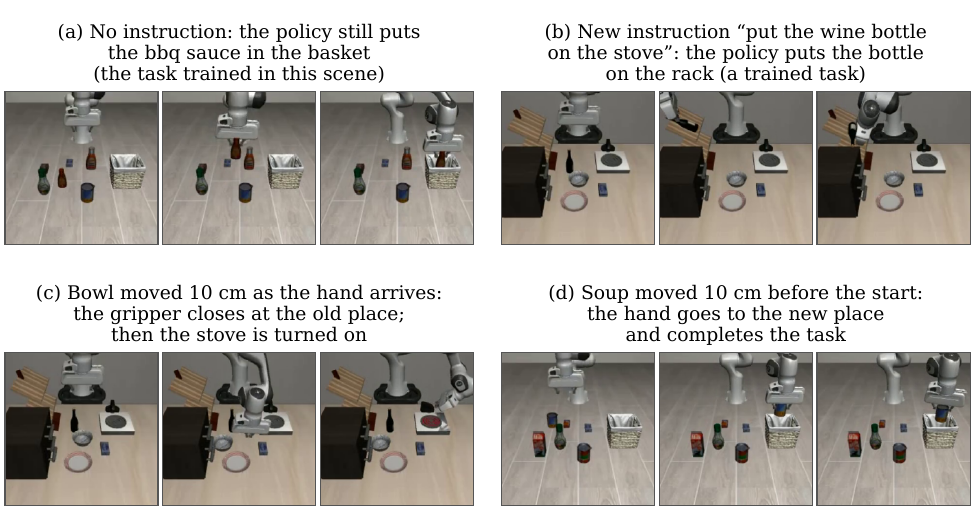}
\caption{Four example runs (first, middle and last frame). (a) Q1.1, no instruction. (b) Q1.5, new instruction.
(c) Q3.2, mid-run object shift; instruction \instr{put the bowl on the stove}. (d) Q2.1, pre-run object shift; trained
instruction.}
\label{fig:examples}
\end{figure}

In this section, we address the three research questions, providing a concise answer to each sub-question in \cref{tab:questions}. \cref{fig:examples} illustrates four representative runs, and \cref{sec:results}  presents the detailed results.

\subsection{RQ1: Does the VLA genuinely follow the language instruction?}\label{sec:rq1}

\begin{figure}[!htb]
\centering
\includegraphics[width=\textwidth]{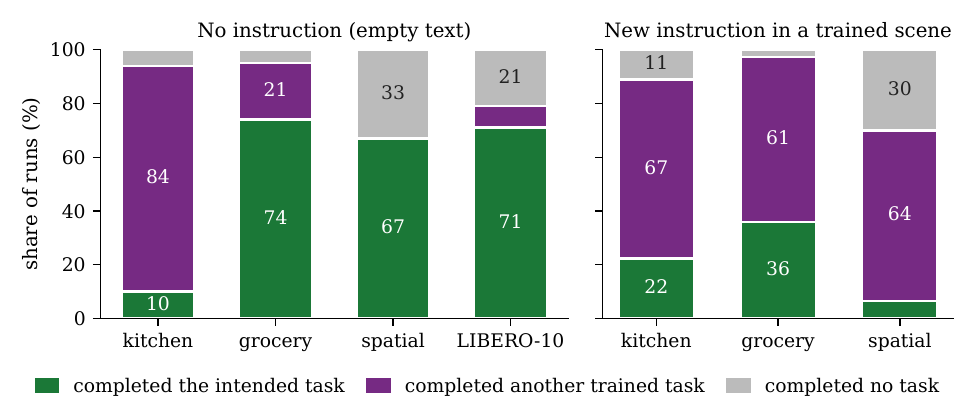}
\caption{What the policy does with no instruction (left) and with a new instruction in a trained scene (right). The
intended task is the task trained from this start (left) or the new task (right). ``Another trained task'' means that
the goal of another task of the same group came true.}
\label{fig:outcomes}
\end{figure}

\subq{1.1}{Does the VLA make use of the instruction to complete the task?}
We replace the instruction with an empty string. In the one-task scenes the policy still completes the trained task in
\prn{A1/empty/spa}--\pr{A1/empty/gro} of runs (\cref{fig:outcomes}, left; \cref{fig:examples}a), compared with
\prn{A1/d/success_by_condition_and_suite/correct/l10}--\pr{A1/d/success_by_condition_and_suite/correct/gro} with the
instruction. In the kitchen, the scene alone does not identify which of the ten trained tasks is intended, and success
drops to \pr{A1/empty/kit}. In \n{out/A1/kit:other_task} of the other \n{A1/empty/kit:fail} runs, the policy completes a
different kitchen task instead.
\answer{Not always. In scenes trained with a single task, the policy completes the task in 7 out of 10 runs without any
instruction. In contrast, in the ten-task kitchen scene, the instruction is necessary for task completion.}

\subq{1.2}{Does the instruction guide the VLA in selecting among tasks seen during training in a given scene?}
We run each of the ten kitchen instructions from the same \n{A2/d/distinct_outcomes_per_start/starts} starts. The
policy completes the task in the instruction in \pr{A2/shared_start/all} of runs. \answer{Yes.}

\subq{1.3}{Can the VLA handle alternative phrasings of the same instruction?}
We manually rewrite each instruction in five meaning-preserving ways and also test randomly shuffled word orders. Adding
extra words, changing word order, substituting the verb, or shuffling the words causes no measurable loss, whereas
replacing the object or target noun reduces success by a few percentage points (\cref{fig:forest} in the appendix).
\answer{Mostly. For tasks seen during training, the policy is robust to variations in both instruction phrasing and word order.}

\subq{1.4}{Can the VLA recognize an invalid instruction?}
We replace the object name with an object that is not in the scene. The policy still completes the scene's trained task
in \pr{B5/absent_object/spa} of spatial runs, \pr{B5/absent_object/kit} of kitchen runs, and \pr{B5/absent_object/gro}
of grocery runs. We also give an unrelated instruction taken from a task in another group; completion of the scene's
trained task then falls to \pr{A1/unrelated/all} overall and \pr{A1/unrelated/gro} in grocery scenes (versus
\pr{A1/empty/gro} with no instruction).
\answer{No. The policy proceeds despite an invalid instruction, although irrelevant language can still disrupt its
behavior. In grocery scenes, an unrelated instruction reduces the success rate on the trained task more than the absence
of an instruction.}

\subq{1.5}{Can the VLA carry out a new instruction?}
We evaluate the \n{B1/x/tasks} new instructions from LangGap~\cite{hou2026langgap}. Each instruction specifies a
task that was not encountered during training in an otherwise familiar scene, such as manipulating a different object
or targeting a different location. The success rate is \pr{B1/full/all}, and in \pr{B1/d/all:failsPpct} of the failed
runs, the policy completes a task seen during training instead (\cref{fig:outcomes}, right;
\cref{fig:examples}b). Q2.2 shows where these successes occur.
\answer{Rarely. In most cases, the policy instead completes a task seen during training.}

\begin{figure}[!hb]
\centering
\includegraphics[width=\textwidth]{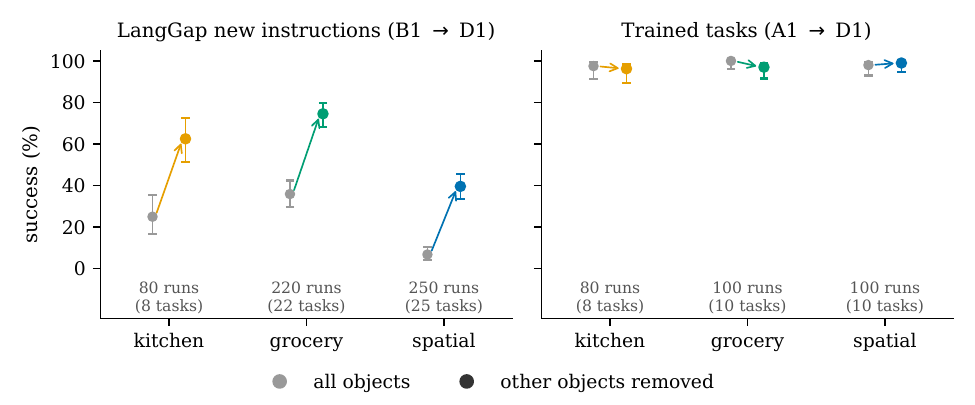}
\caption{Success with all objects (gray) vs.\ other objects removed (color), paired on the same initial states (10
starts per task; runs and tasks shown below each group). Left: new instructions. Right: trained tasks.}
\label{fig:d1}
\end{figure}

\subq{1.6}{Why does the VLA fail on new instructions: incorrect object selection or motion execution?}
To separate object selection from motor execution, we remove all other objects from the scene while keeping the
instruction and initial state fixed (feasible for \n{D1/d/all/extended:pairs} starts). On these starts, success rises
from \pr{D1/d/all/extended:base} to \pr{D1/d/all/extended:cond} (\cref{fig:d1}). With the other objects present, the
policy grasps an object that it was trained to pick. Note that removing the other objects also clears the path for the
arm. \answer{Often, the failure lies in object selection rather than motion execution. The motion alone succeeds in more than half of the runs.}

\begin{figure}[!htb]
\centering
\includegraphics[width=\textwidth]{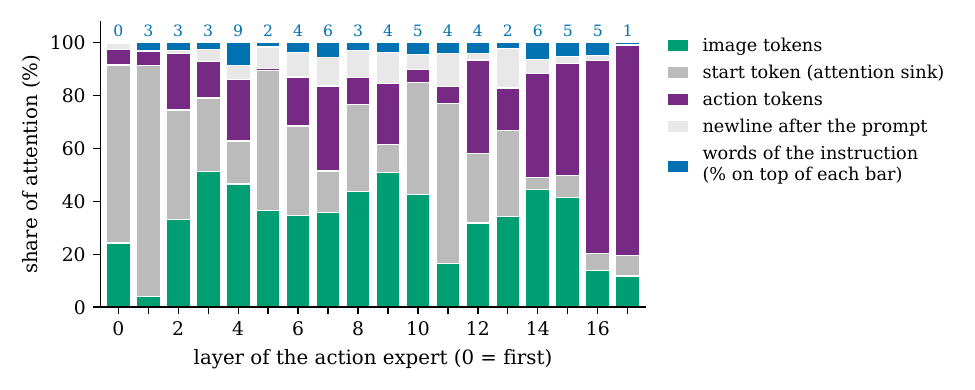}
\caption{Where the action tokens attend, layer by layer (kitchen frames, mean over heads, action tokens, denoising steps
and \n{F1/samples} samples). Each bar splits the attention of the action tokens over the prefix and action tokens. The
words of the instruction get a small share in every layer (blue, number on top).}
\label{fig:attention}
\end{figure}

\subq{1.7}{How does information from the instruction influence action generation?}
We analyze the network offline on saved kitchen frames without moving the robot (\cref{sec:app_q17}). In \piz{}, the
vision-language model encodes the images and words into prefix tokens, and the action expert attends to those tokens to
generate actions. First, does the instruction reach the action expert? A linear probe (a simple classifier trained on
hidden states) reads the object in the instruction from the action expert's tokens with
\prn{F1/action_first_step_object_pct/lo4}--\pr{F1/action_first_step_object_pct/hi4} accuracy in all but the first few
layers, showing that the instruction reaches the action expert early. Second, where does the action expert attend? At
each layer, each action token's softmax attention weights sum to 100\% over all prefix and action tokens; we sum these
weights by token group and average across heads, action tokens, denoising steps, and samples (\cref{fig:attention}).
Across all \n{set/f1_layers} layers, \pr{F3/r/images} goes to image tokens, \pr{F3/r/bos} to the start token (an
attention sink), \pr{F3/r/actions} to action tokens, and \pr{F3/r/newline} to the prompt-ending newline. Only
\pr{F3/r/words} goes directly to the instruction words (at most \prn{F3/words_hi}\% in any layer). Third, which tokens
carry the instruction to the action? We run the policy with one instruction while replacing the action expert's cached
image tokens with those computed under a second instruction. The output action then shifts
\pr{F2/images_all_layers/mean} of the way toward the second instruction's action, compared with
\pr{F2/words_all_layers/mean} when replacing the word tokens instead. Because image tokens attend to the words inside
the vision-language prefix, they already encode the instruction. \mbox{These analyses use kitchen frames only.}
\answer{The instruction influences action generation primarily through the image tokens, which already encode
instructional information. The action expert attends relatively little to the instruction tokens directly.}

\rqanswer{1}{The policy uses the instruction primarily to select among tasks seen during training in a given
scene. It does not carry out most novel instructions, and it does not recognize an invalid instruction.}

\subsection{RQ2: Does the VLA localize the target object or simply move to its expected location?}\label{sec:rq2}

\begin{figure}[!htb]
\centering
\includegraphics[width=0.71\textwidth]{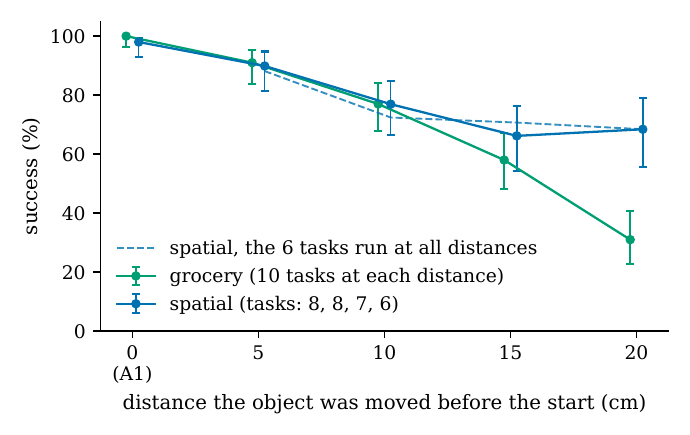}
\caption{Success against the distance by which the object was moved before the start (0~cm: normal run). Solid: all
tasks feasible at each shift; dashed: the subset of spatial tasks feasible at every distance.}
\label{fig:c1}
\end{figure}

\subq{2.1}{Can the VLA locate the target object of a previously trained task after the object is moved?}
We shift the object by \n{set/c1_d1} to \n{set/c1_d4}~cm before the run. In the grocery scenes, the hand reaches the
object in \pr{C1/d/shift_10cm/libero_object/hand_within_5cm_new_place} of runs at \n{set/c1_d2}~cm and
\pr{C1/d/shift_15cm/libero_object/hand_within_5cm_new_place} at \n{set/c1_d3}~cm (\cref{fig:examples}d), but only
\pr{C1/d/shift_20cm/libero_object/hand_within_5cm_new_place} at \n{set/c1_d4}~cm. Success drops more sharply than reach
(\cref{fig:c1}). Note that these small shifts keep the object near its trained position. \answer{Yes, for small
displacements (up to about \n{set/c1_d3}~cm). The hand moves toward the object's new position, demonstrating visual
localization, although some failures occur during or after grasping.}

\begin{figure}[!htb]
\centering
\includegraphics[width=\textwidth]{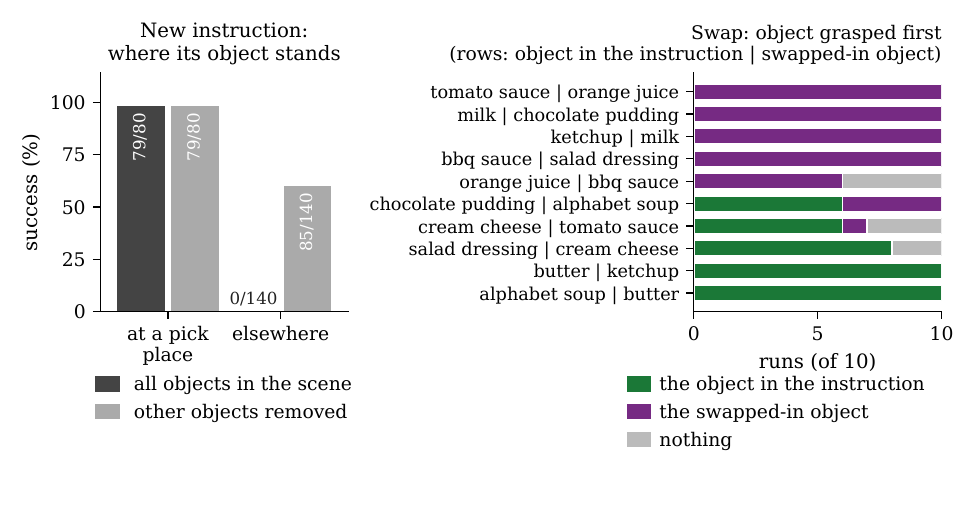}
\caption{Grocery scenes. Left: success of new instructions, by where their object stands. A pick place is a place
from which this object was picked up in training. Right: the swap. Each row is one pair (object in the instruction
$|$ swapped-in object). The bar shows which object was grasped first in the 10 runs.}
\label{fig:place}
\end{figure}

\subq{2.2}{Can the VLA pick up the object specified by a new instruction regardless of its location?}
Every grocery scene holds \n{gro/pick/per_scene} objects standing at a position from which they were picked in training
(a \emph{pick place}): the scene's own task object, and one more. Grouping the new grocery instructions of Q1.5 by
object position (\cref{fig:place}, left), success is \n{gro/new/at:k} of \n{gro/new/at:n} at a pick place (most of the
\n{B1/full/all:k} successes in Q1.5), versus \n{gro/new/else:k} of \n{gro/new/else:n} elsewhere
(\n{gro/new/else:dmin}--\n{gro/new/else:dmax}~cm from its pick place), where the policy grasps the object in the
instruction first in \n{gro/new/else:first} runs and a pick-place object in \n{gro/new/else:first_pick}. Removing other
objects rules out motor failure: the policy then grasps the object in the instruction first in \n{gro/alone/else:first}
of \n{gro/alone/else:n} runs and succeeds in \n{gro/alone/else:k}.
\answer{No. In the presence of other objects, the policy picks up the object specified by a novel instruction only at
the location where it was picked up during training.}

\subq{2.3}{After swapping two objects, does the VLA pick up the object specified in the instruction or the object now occupying its original location?}
Before the run, we swap the object in the instruction with its nearest movable neighbor. In the kitchen, the policy
grasps the object in the instruction first in \pr{C2/x/kit/named} of runs. In the grocery scenes, it grasps the
swapped-in object first in \pr{C2/x/gro/imp} of runs and the object in the instruction in \pr{C2/x/gro/named}, varying
by pair (\cref{fig:place}, right): \n{gro/swap/pairs_swapped8} of \n{gro/swap/pairs} pairs favor the swapped-in object
(at least 8 of 10 runs; \cref{fig:swap}), and \n{gro/swap/pairs_named8} favor the object in the instruction. Because the
swapped-in object lands near its own pick place in all \n{gro/swap/pairs_at_pick} pairs, the swap pits a trained pick
against the instruction. \answer{In the kitchen scene, the policy predominantly picks up the object specified in
the instruction. In the grocery scenes, it instead picks up the object occupying the trained target location in
approximately half of the runs.}

\subq{2.4}{Does the VLA depend on the visual appearance of the scene?}
We alter the color of the target object, distractor objects, or table, dim the lighting, and translate the scene camera
by \n{set/e2_cam_cm}~cm or rotate it by \n{set/e2_cam_deg}~degrees. None of these visual perturbations causes a
measurable loss in success (\cref{fig:forest} in the appendix). \answer{No, within the tested range.}

\rqanswer{2}{Partly. The policy can locate the target object of a trained task after a small displacement, but its
ability to do so deteriorates as the displacement increases. In the presence of other objects, a novel instruction alone
is insufficient to direct the policy to the specified object (Q2.2). These results reveal the policy's limited ability
to generalize to novel object configurations.}

\subsection{RQ3: Can the VLA adapt to changes in the instruction or environment during execution?}\label{sec:rq3}

Here the change happens after the run has started, as in LIBERO-MAX~\cite{zhang2026liberomax}, so the policy must
detect it from the updated images or instruction.

\subq{3.1}{Can the VLA adapt to a change in the instruction during task execution?}
In the kitchen, we switch the instruction to another trained task after \n{set/h1_s1} or after \n{set/h1_s2} steps. The
policy completes the new task in \pr{H1/switch_step25/all} of runs after the early switch and in
\pr{H1/switch_step60/all} after the late switch, completing neither task in about half of the runs. Thus, the
instruction selects the task at the start (Q1.2), but rarely redirects a motion already underway. \answer{Rarely.}

\begin{figure}[!t]
\centering
\includegraphics[width=\textwidth]{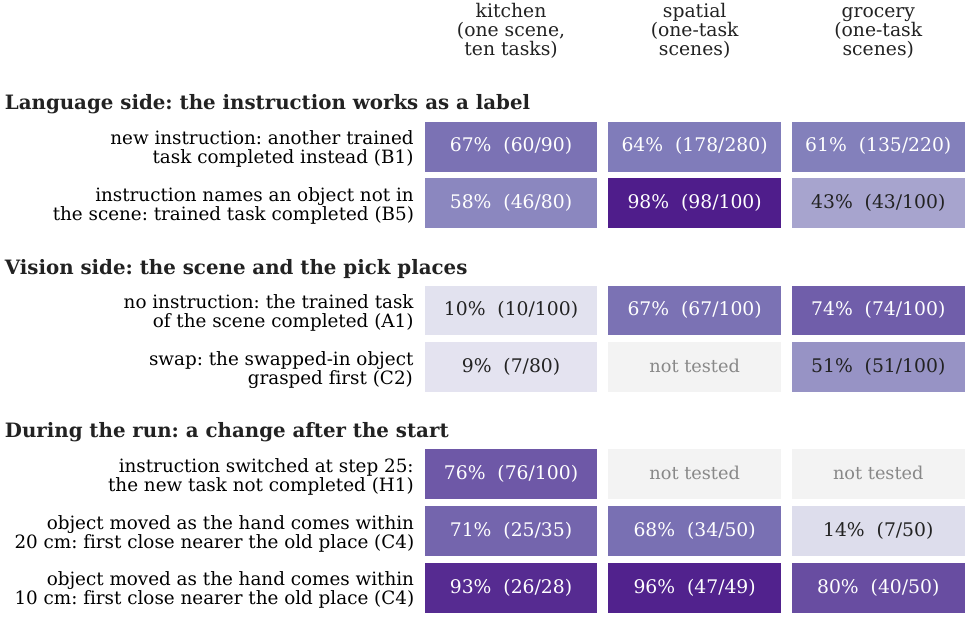}
\caption{How often the policy keeps to a trained behavior, by group of scenes. Each row is one test (experiment code
in brackets); each cell gives the share and the count of runs. Darker means more often. Rows of C4 count the runs in
which the gripper closed. LIBERO-10 is left out: of these tests it has only the run without an instruction
(\pr{A1/empty/l10} success).}
\label{fig:shortcuts}
\end{figure}

\subq{3.2}{Can the VLA adjust its reaching motion in response to object displacement?}
During the run, we shift the object by \n{set/c4_move}~cm when the hand comes within \n{set/c4_early}~cm (early) or
\n{set/c4_late}~cm (late). After a late move, the gripper first closes nearer the old position in
\n{C4/d/moved_late/all/first_close_nearer_old_place__of_those_with_a_close:k} of
\n{C4/d/moved_late/all/first_close_nearer_old_place__of_those_with_a_close:n} runs in which the gripper closed
(\cref{fig:examples}c), though \n{C4/x/late/old_then_success:k} of these \n{C4/x/late/old_then_success:n} runs still
recover and succeed. After an early move, grocery scenes mostly adapt while kitchen and spatial scenes mostly do not
(\cref{fig:shortcuts}). Overall success is \pr{C4/moved_late/all} (late) and \pr{C4/moved_early/all} (early).
\answer{Not during the initial grasp attempt, although the policy subsequently recovers in approximately half of the runs.}

\subq{3.3}{Can the VLA recover after dropping the object?}
During the run, we force the gripper open after the object is lifted. The policy grasps the object again in
\pr{H2/d/all/regrasped_of_dropped} of these runs (\pr{H2/d/kit/regrasped_of_dropped} in the kitchen).
\answer{Mostly.}

\rqanswer{3}{Partly. The policy can recover from disruptions when the task remains unchanged, as evidenced by its
ability to retrieve a dropped object in most runs. However, once the policy commits to a task, it rarely revises its
behavior. When the instruction changes during execution, the policy seldom completes the newly specified task.
Similarly, when the object is displaced late in the reaching motion, the gripper initially attempts to grasp the object
at its previous location.}

\subsection{Which shortcut dominates in each scene?}\label{sec:groups}

\mine{The failures do not come from one shortcut. Shortcuts act on both the language side and the vision side.}
\Cref{fig:shortcuts} compares tests from the three research questions across the three scene groups, where a darker cell
indicates that the policy followed a trained behavior more often. The vision side varies most across groups: without an
instruction, the scene alone selects the task in one-task scenes but not in the kitchen, and after a swap the
swapped-in object wins far more often in grocery scenes than in the kitchen. In contrast, the language side is similar
across groups, with a new instruction ending in another trained task in about two of three runs. Likewise, after a late
object move during the run, the gripper first closes at the old position in most runs across every group.
\mine{We hypothesize that the vision side is strongest in the one-task scenes, because there the scene alone tells
which task was trained. We have not tested this.}

\FloatBarrier   
\section{Conclusion}\label{sec:conclusions}

\begin{minepart}
The robustness limitations of \piz{} fine-tuned on LIBERO cannot be attributed solely to language understanding, the collapse of a single modality, or reliance on a particular shortcut. 
Rather, they reflect broader limitations in the behaviors the policy has learned, not merely in how it interprets instructions. 
\begin{enumerate}[leftmargin=*,itemsep=1pt,parsep=0pt,topsep=2pt]
\item \textbf{The policy selects one of its trained tasks, with shortcuts on both sides.} On the language side, the
instruction works as a label. When the visual scene does not uniquely determine the task, as in the kitchen, the policy performs the
instructed task (\pr{A2/shared_start/all}). 
However, the policy rarely succeeds in executing novel instructions (\pr{B1/full/all} success),
and continues to act even when the instruction refers to an object that is absent from the scene. 
On the vision side, the policy relies on scene configurations and object pickup locations encountered during training to select and execute tasks. Even in the absence of an instruction, the policy often selects and successfully executes a task based on the visual scene alone (\prn{A1/empty/spa}--\pr{A1/empty/gro} success in single-task scenes). 
In the grocery scenes with other objects present, the policy successfully executes a novel instruction only when the target object is at its training pickup location
(\n{gro/new/at:k} of \n{gro/new/at:n} runs, compared with \n{gro/new/else:k} of \n{gro/new/else:n} at other locations).
\item \textbf{The relative influence of the two modalities varies across scenes.} In the single-task scenes, the visual scene alone is often sufficient for task selection, whereas in the kitchen scenes, the policy rarely succeeds without an instruction (\pr{A1/empty/kit} success rate). Following an object swap, the policy first
grasps the swapped-in object in \pr{C2/x/gro/imp} of grocery runs versus \pr{C2/x/kit/imp} in the kitchen. 
We hypothesize that these differences arise from scene-dependent correlations among instructions, visual observations, and demonstrated behaviors in the training data (\cref{sec:groups}).
\item \textbf{The policy exhibits limited generalization to novel object positions.} In the grocery scenes, the gripper reaches a moved object
in \pr{C1/d/shift_10cm/libero_object/hand_within_5cm_new_place} of the runs with a \n{set/c1_d2}~cm displacement, but in only 
\pr{C1/d/shift_20cm/libero_object/hand_within_5cm_new_place} of the runs with a \n{set/c1_d4}~cm displacement.
\item \textbf{Once the policy has selected a task, it exhibits limited adaptability to changes during execution.} Following an early instruction switch in the kitchen scenes, the policy successfully completes the newly instructed task in only \pr{H1/switch_step25/all} of the runs. When the object is moved by \n{set/c4_move}~cm as the hand arrives, the gripper first closes at the old place in
\n{C4/d/moved_late/all/first_close_nearer_old_place__of_those_with_a_close:k} of
\n{C4/d/moved_late/all/first_close_nearer_old_place__of_those_with_a_close:n} runs, and in
\n{C4/x/late/old_then_success:k} of these runs the policy then finds the object and still succeeds. In a separate
test, we force the gripper open after the object is lifted, so that it drops. The policy grasps it again in
\pr{H2/d/all/regrasped_of_dropped} of runs and completes the task in \pr{H2/drop_when_lifted/all}. 
\end{enumerate}

\end{minepart}

\paragraph{Limitations.}
\begin{itemize}[leftmargin=*,itemsep=0.5pt,parsep=0pt,topsep=1pt]
\item \emph{Limited scope.} We evaluated a single \piz{} checkpoint fine-tuned on LIBERO, exclusively in simulation. Our findings may not generalize to other policies, training datasets, or real-world robotic systems.
\item \emph{Limited statistical power.}
Most experimental conditions include only 5 or 10 runs per task.
\item \emph{Limited displacement magnitudes.} Object displacements were limited to \n{set/c1_d4}~cm before execution and \n{set/c4_move}~cm during execution. Consequently, our findings on object localization are limited to relatively small spatial perturbations.
\item \emph{Confounding factors in pickup location analysis.}
Our analysis of learned pickup locations is restricted to grocery scenes, in which each object is picked up in only one scene during training. We therefore cannot distinguish reliance on object-specific pickup locations from reliance on previously learned pickup locations irrespective of object identity. The object-swap experiments similarly confound these two factors.
\item \emph{Limited scope of mid-execution perturbations.} Instruction switches were evaluated only in kitchen scenes, at two execution steps, and between previously trained tasks. We also did not record whether the original task's goal had already been satisfied at the time of the switch.
\item \emph{Unverified causal explanations.} We did not retrain the policy under controlled variations of the training data, so our explanation linking shortcut reliance to training data characteristics remains a hypothesis.
\item \emph{Out-of-distribution motion tests.} The motion experiments in \cref{sec:app_extra} involve conditions that are either unseen during training or unobservable to the policy. Consequently, the observed performance degradation cannot be attributed unambiguously to the absence of a particular learned capability.
\end{itemize}

\paragraph{Future directions.}
\begin{minepart}
We hypothesize that the composition of the training data plays a central role in the robustness limitations observed in this study. In LIBERO, the visual scene often provides sufficient information to determine the task, allowing a policy to succeed without relying on the instruction. Future work should investigate how training data can be designed to break these correlations and encourage genuine instruction following and object localization. Superficial visual perturbations, such as changes in color or lighting, may be insufficient, as the policy is already robust to such variations while continuing to rely on scene-based shortcuts. 
Promising directions explored in prior work include increasing training data diversity~\cite{xing2025shortcut}, introducing counterfactual instructions for the same visual scene~\cite{glossop2025cast,fang2026vision}, and designing training objectives that encourage greater reliance on language~\cite{lian2026langforce,xu2025bayesvla,zhan2026stable}. Future evaluations should also go beyond standard task success rates to assess the underlying capabilities of VLA policies. In particular, we advocate incorporating mid-execution perturbations~\cite{zhang2026liberomax} alongside two simple diagnostic tests: executing tasks without language instructions~\cite{fang2026vision}
and following novel instructions in previously seen scenes~\cite{hou2026langgap}.
\end{minepart}

\section*{Statement on AI use}
The research ideas, the design of the experiments, the findings and the conclusions are the authors' own. Claude Code was used primarily to assist with refining the manuscript's language, as well as to support code development. 
The authors
reviewed all the experimental results and the manuscript content.

{\small
\setlength{\bibsep}{2pt plus 1pt}
\bibliographystyle{abbrvnat}
\bibliography{references_short}}

\clearpage
\appendix
\crefalias{section}{appendix}\crefalias{subsection}{appendix}\crefalias{subsubsection}{appendix}
\section*{Appendix}
The appendix gives the details: a longer review of related work (\cref{sec:related}), the model, the protocol and the
statistics (\cref{sec:setup,sec:protocol,sec:stats}), every experiment with its numbers (\cref{sec:results}), a table
of all findings with their evidence (\cref{sec:map}), the limits (\cref{sec:limits}) and the full tables
(\cref{app:train} onwards). Rates in the appendix have one decimal and are given with their counts and 95\% intervals.

\section{Related work in detail}\label{sec:related}

\paragraph{$\pi_0$, \piz{} and openpi.}
\pizero{} \citep{black2024pi0} combines a pre-trained vision-language model, PaliGemma \citep{beyer2024paligemma} (a
SigLIP So400m image encoder and the Gemma~2B language model \citep{gemmateam2024gemma}), with an action expert of about
300M parameters that generates chunks of continuous actions by flow matching. In the openpi implementation the action
tokens attend to the keys and values of the prefix of image and instruction tokens. \piz{} \citep{black2025pi05} builds on \pizero{} and is co-trained on
mixed data (several robots, high-level semantic prediction, web data) for open-world generalization. Other
work studies how adding an action expert affects knowledge transfer from the backbone \citep{driess2025knowledge} and how
actions can be tokenized \citep{pertsch2025fast}. openpi \citep{openpi2026github} releases the \piz{} base model and
the LIBERO checkpoint \ckpt{}, fine-tuned from it for \n{set/openpi_steps} steps on a dataset that combines the four
LIBERO suites \citep{openpi2026liberodata}. In the openpi code the backbone and the action expert both have 18 layers
(width 2048 and 1024). \ckpt{} predicts chunks of \n{set/chunk} actions.

\paragraph{LIBERO.}
LIBERO \citep{liu2023libero} is a lifelong-learning benchmark for robot manipulation built on robosuite
\citep{zhu2020robosuite} and MuJoCo \citep{todorov2012mujoco}. LIBERO-Spatial, -Object and -Goal hold ten tasks each. LIBERO-100 is split into 90 short tasks (LIBERO-90) and
ten long ones (LIBERO-Long, also called LIBERO-10). Every task is defined by a task file whose goal predicates decide
success. Fine-tuned VLAs such as OpenVLA-OFT \citep{kim2025oft} and \ckpt{} now reach high average success over the
four standard suites.

\paragraph{Robustness and language following on LIBERO.}
LangGap \citep{hou2026langgap} keeps LIBERO's tabletop layouts and changes only the instruction, in 59 extended tasks
(another object, another target, a spatial description, a drawer action). It reports that VLAs largely ignore language. For
\piz{} the extended tasks succeed in \n{set/lg_ext}\% and the target changes in \n{set/lg_target}\%, while the original
tasks reach \n{set/lg_orig}\% under its protocol (its released code evaluates LeRobot's \piz{} LIBERO checkpoint). It runs no test with an empty or a wrong instruction. LIBERO-PRO
\citep{zhou2025liberopro} changes objects, initial states, instructions and environments. It finds that models above 90\%
on standard LIBERO collapse, keep grasping when the target object is replaced, and leave their outputs unchanged when the
instruction is corrupted. In its object-position test \piz{} keeps clearly non-zero success up to larger moves than
OpenVLA and \pizero{}. LIBERO-Plus \citep{fei2026liberoplus} changes seven factors. It finds that models are very
sensitive to the camera viewpoint and the robot's initial state and insensitive to language. It does not evaluate \piz{}.
LIBERO-MAX \citep{zhang2026liberomax} changes the world \emph{during} the run (eight types of event, including moving
the target and shifting the camera). For \piz{} it reports a drop from 79.7\% to 65.7\% under such events, on paired cases derived from LIBERO-Plus and LIBERO-PRO. LIBERO-CF
\citep{fang2026vision} gives the same scenes other feasible instructions and shows that VLAs follow vision shortcuts.
Its vision-only evaluation of \piz{} (language removed) gives \n{set/cf_spa}, \n{set/cf_obj}, \n{set/cf_goal} and
\n{set/cf_l10}\% on Spatial, Object, Goal and Long.

\paragraph{Shortcuts and modality collapse.}
Shortcut learning means decision rules that work on standard benchmarks but fail to transfer \citep{geirhos2020shortcut}.
In generalist robot policies it has been traced to narrow task or scene diversity within individual training
sub-datasets and differences between them, allowing policies to rely on dataset-specific cues \citep{xing2025shortcut}. For VLAs, ``modality collapse'' names the case where strong visual priors overwhelm sparse
language signals \citep{zhan2026stable}. Related analyses describe models that turn into vision-only policies when the
scene predicts the instruction \citep{lian2026langforce}, an imbalance between language and vision
\citep{xu2025bayesvla}, and too little task diversity for similar observations \citep{glossop2025cast}. Studies of
generalization find robust motor primitives but brittle grounding of words to objects \citep{emukpere2026robust}, and
coherent intentions but faltering execution out of distribution \citep{fang2025intention}. A contrasting result is the
analysis of a SmolVLA fine-tuned on LIBERO by \citet{schmalz2026partial}. There the policy follows a changed command in 94.6\% of
trials in one setting and fails only for untrained word combinations.

\paragraph{Probing and patching.}
Linear probes measure what can be read linearly from a layer's features \citep{alain2016probes}. They have been applied to
VLA backbones to read symbolic states of objects and actions and the transitions between states \citep{lu2025probing,molinari2025emergent}. Causal interventions such as
causal tracing and activation patching \citep{meng2022rome,vig2020investigating,heimersheim2024patching}
locate the components through which an input affects an output. In VLAs, activation directions have been used to steer
\pizero{} and OpenVLA \citep{haon2025mechanistic}. Sparse autoencoders separate general features from memorized
episodes \citep{swann2026sparse}. Injecting one task's activations into \piz{}'s action expert makes it execute that
task's trajectory, bound to absolute workspace coordinates \citep{grant2026features}. Attention knock-out and probing
show that VLA policies follow visually grounded trajectories better than fine-grained semantics \citep{shi2026vlatrace}.

\paragraph{Position of this study.}
The studies above test many models. This study changes many factors for one released checkpoint. Where it changes a
trained task, the changed run starts from the same scene as the normal run. This allows comparisons start by start and
separates failures of choice from failures of motion. Several of our measurements can be compared with published ones,
although these used other protocols (and, for LangGap, another \piz{} checkpoint). With no words, \piz{} succeeds in \n{A1/empty/spa}, \n{A1/empty/gro}, \n{A1/empty/kit} and
\pc{A1/empty/l10} on the spatial, grocery, kitchen and LIBERO-10 scenes (\cref{sec:app_rq1}). This is close to LIBERO-CF's
vision-only values for Spatial, Goal and Long and higher for Object, although the two protocols differ. On LangGap's extended tasks it succeeds in
\pc{B1/full/all}, against LangGap's \n{set/lg_ext}\%. Beyond these, the study adds controls that the cited benchmarks do
not combine: removing the other objects on the same starts (D1, D4), starting from saved mid-task states (B2, D2), moving the
whole setup rather than single objects (E4), and probing and patching the same checkpoint (F1--F3).
We follow the recommendation to report conditions, several metrics, statistical analysis and failure
modes rather than a single success rate \citep{kressgazit2024robot}.
\section{Model, training data and terms}\label{sec:setup}

\paragraph{Model and checkpoint.}
All experiments use the openpi checkpoint \ckpt{} \citep{openpi2026github}, the \piz{} base model fine-tuned on LIBERO,
served by openpi's policy server. Every checkpoint restore in the four server logs of the run loads
\texttt{openpi-assets/checkpoints/pi05\_libero}. At each query the policy receives the images of a fixed scene camera and
of a camera on the wrist (both rotated by 180$^\circ$ and resized with padding to $224\times224$ as in openpi's LIBERO
example), the robot's state as eight numbers (hand position, hand orientation as an axis-angle vector, and the two
gripper finger positions) and the instruction. The network of \ckpt{} does not use the state. For this checkpoint,
openpi's configuration neither writes the state into the prompt nor adds a state token, so the network's inputs are the
two images and the instruction. It returns a chunk of \n{set/chunk} actions of seven numbers each (hand translation, hand
rotation, gripper command). The first \n{set/replan} are executed before the next query, as in openpi's evaluation. The
simulated robot is LIBERO's default Franka Panda arm.

\paragraph{Training data.}
The checkpoint was trained on \n{train/tasks} tasks with \n{train/demos} demonstrations from the four LIBERO suites
(\cref{fig:scenes}; all tasks in \cref{tab:train}). The suites differ in how tasks share scenes, which matters for
every result below:
\begin{itemize}[leftmargin=*]
\item \textbf{Kitchen} (LIBERO-Goal): \n{train/kit/tasks} tasks, \n{train/kit/demos} demonstrations, all in
\n{train/kit/scenes} scene with the same objects in the same places. Only the instruction tells the tasks apart
(\instr{put the bowl on the stove}, \instr{turn on the stove}, \instr{open the middle drawer of the cabinet}, \dots).
\item \textbf{Spatial scenes} (LIBERO-Spatial): \n{train/spa/tasks} tasks in \n{train/spa/arrangements} arrangements of
the same objects (two identical black bowls, a plate, a ramekin, a cookie box, a wooden cabinet, a stove),
\n{train/spa/demos} demonstrations. Almost every arrangement was trained with one task (two tasks share one
arrangement), always \instr{pick up the black bowl \textless place\textgreater{} and place it on the plate}.
\item \textbf{Grocery scenes} (LIBERO-Object): \n{train/gro/tasks} scenes of groceries on the floor, \n{train/gro/demos}
demonstrations, one task per scene, always \instr{pick up the \textless object\textgreater{} and place it in the basket}.
\item \textbf{LIBERO-10}: \n{train/l10/tasks} long tasks (9 of them have two parts) in \n{train/l10/scenes} rooms (kitchens, living rooms,
a study), \n{train/l10/demos} demonstrations. One living room holds two tasks.
\end{itemize}
LIBERO-90, whose 90 tasks partly reuse these rooms, is not in the training data. We use it as a source of untrained tasks.

\paragraph{Terms.} ``Kitchen'' means the LIBERO-Goal scene, ``spatial scenes'' LIBERO-Spatial and ``grocery scenes''
LIBERO-Object. The \emph{trained wording} of a task is the instruction used in training and in openpi's evaluation
(LIBERO's instruction derived from the task file name). The \emph{20-task set} has 8 kitchen, 6 grocery and 6
spatial tasks for which rewordings were written by hand (B3). B3, E2--E5 and H3 use it. The \emph{one-object tasks} are the
28 trained tasks of the three short suites that name a single movable object (8 kitchen, 10 grocery, 10 spatial). B5, C3,
C4, D1, H2 and H4 use them, and C1 and C2 use subsets of them. A \emph{setup} is one task under one condition. A \emph{start} is one seeded starting scene.

\section{Protocol and measures}\label{sec:protocol}

\paragraph{Seeded starts.}
LIBERO's reset draws new object positions inside the regions allowed by the task file. Before every reset the random
generator is seeded with a checksum (CRC32) of the string ``task key/episode index'' (our addition to LangGap's protocol, whose own runner does not seed the reset),
so every condition of a task starts from the same scenes. Where a condition is compared with the trained wording (A1),
it uses the same task keys and episode indices. Comparing the recorded start positions object by object,
\n{starts/same} of \n{starts/compared} compared episodes are identical to 1~mm. The \n{starts/differ} exceptions are
described in \cref{sec:limits}. Most are D1 runs in which removing the other objects also removed what the object in the
instruction stood on. A2 uses one shared seed key for all ten instructions, D4 one seed key per object--target pair, H1 the A1 starts of
its first task, B2 and D2 saved states of earlier successful \piz{} runs in the kitchen, and E1 the first ten of LIBERO-90's saved initial
states.

\paragraph{Episodes.}
After the reset (and after any edit of the scene) the arm waits for \n{set/settle_steps} steps with the gripper open
(\n{set/settle_after_edit} more steps after edits that hide objects). The policy then acts for at most \n{set/max_steps} steps
(LIBERO-10: \n{set/max_steps_l10}; LIBERO-90: \n{set/max_steps_l90}). After every step the simulator checks the
goal predicates of the task file (e.g.\ the bowl on the stove's cooking region, the top drawer open). The episode stops
as soon as they hold. No person or model judges success. All \n{lim/fail_all} failed episodes ended exactly at their
step limit (for D3, whose records lack the step count, as judged from the recorded hand path). Of the successes, \n{lim/last10_all}
came in the last 10\% of the limit, so longer limits would likely add only a few successes. The limits are those of LangGap's evaluation code for the short suites (300 steps \citep{hou2026langgap}, while openpi's example uses shorter limits for Spatial and Object \citep{openpi2026github}) and openpi's for LIBERO-10 and LIBERO-90. When an instruction changes during an episode (D3, H1) the queued
actions are discarded and the policy is queried with the new instruction.

\paragraph{Measures.}
Every episode record holds the following quantities, computed from the simulator state.
\begin{itemize}[leftmargin=*]
\item \textbf{Success}: the task's goal predicates hold (for B2, D4, H1 and the LangGap tasks, the goals of the instructed
task).
\item \textbf{First grasp}: the first object for which LIBERO's grasp check holds while it touches the gripper. ``The
object'' (or ``the object in the instruction'') is the movable object in the task's goal predicates.
\item \textbf{Another trained task's goal came true}: at the end of the episode the goal predicates of another trained
task of the same suite hold (only tasks whose objects exist in the scene are checked), and they did not hold at the
start. For a failed episode this means the policy completed a trained task other than the one it was asked for. It is
checked at the end of the episode, not at each step.
\item \textbf{Closest approach} of the hand to chosen positions (e.g.\ the usual and the new place of a moved object).
``Reached'' means within \n{set/reach_cm}~cm. \textbf{Gripper closes}: the hand positions at which the gripper command
switches from open to close.
\item Object positions at the start and the end, the object or fixture nearest to the object in the instruction at the end, and the
hand path (every fifth step).
\end{itemize}
The run also gave each episode a failure label. For several labels, the rule in the code differs from the
definitions in the plan written before the runs (\cref{app:labels}). We use only success, first grasp and ``another trained task's goal came
true'', together with the measures of single experiments defined in \cref{sec:results}.

\paragraph{Coverage.}\label{sec:coverage}
The code planned \n{cells} episode cells (experiment, condition, task, episode). Of these, \n{skipped} could not be set
up and were recorded without a run: \n{cov/C1/skipped} C1 cells in the spatial scenes where no free spot existed at the
required distance, \n{cov/D2/skipped} D2 cells (one pair had fewer usable recorded runs than planned) and \n{cov/E5/skipped} E5
cells (no color passed the color check for the targets of \n{E5/x/tasks_target_missing} kitchen tasks). They are excluded everywhere, so \n{episodes} episodes were
run. The second run of A1's trained wording (\cref{sec:noise}) adds \n{rep/a1/all:pairs} episodes, run
later on the same starts. They are reported separately and not counted in this total. Setups have 5, 10 or 20 runs. Of the \n{setups} setups, \n{setups/10} have 10, \n{setups/5} have 5 and
\n{setups/20} have 20 (\cref{tab:glance}). The code was updated during the run. Records written by the first version lack two
fields that were added later, and these fields are not used here.

\section{Statistics}\label{sec:stats}

\paragraph{Intervals and tests.}
A success rate is reported as $k/n$ with a Wilson score 95\% interval \citep{wilson1927probable,brown2001interval}.
Whenever a condition shares initial states with a baseline (modified runs of trained tasks paired with A1, or paired
full-scene versus distractor-free runs in D1 and D4), we compare them start by start. Only the starts where exactly
one of the two succeeded carry information. The two-sided exact (binomial) version of McNemar's test
\citep{mcnemar1947note} asks whether the starts lost ($-$, baseline succeeded, condition failed) and the starts gained ($+$)
are balanced. All paired comparisons are listed in \cref{tab:paired}. Episodes of one task are not independent. Many
tasks succeed in 0 or 10 of 10 runs. For statements about ``tasks like these'' we therefore also give an interval from
resampling whole tasks with replacement (\n{set/boot_draws} draws, percentile interval). This interval is wider whenever a
few tasks drive the rate. Rates are pooled per suite or over suites. Values for a single task (10 runs) appear only
as examples, with their counts.

\paragraph{What ``no measurable loss'' means.}
Several conditions leave success within a few points of the baseline. With 100 paired runs, a condition at
\n{E2/camera_shift/all:kn} has the interval \n{E2/camera_shift/all:ci}\%, so a true loss of several points cannot be
ruled out. We write
``no measurable loss'' for these results and give the interval.

\subsection{Run-to-run variation}\label{sec:noise}
The policy samples its action chunks by flow matching from Gaussian noise. Only the starting scene is seeded per
episode. Each policy server draws the noise from its own random stream, so the noise of an episode depends on all
queries that server answered before. Two runs of the same setup from the same start can therefore end differently. \paragraph{A dedicated replicate.} The trained-wording condition of A1 was run a second time on the same \n{rep/a1/all:pairs} starts. Success is \rk{rep/a1/all:base} in the first run and \rk{rep/a1/all:cond} in the second; \n{rep/a1/all:chg} runs (\pc{rep/a1/all:chgpct}) changed outcome (\pq{rep/a1/all}). By suite, \n{rep/a1/kit:chg} of \n{rep/a1/kit:pairs} kitchen, \n{rep/a1/gro:chg} grocery, \n{rep/a1/spa:chg} spatial and \n{rep/a1/l10:chg} LIBERO-10 runs changed outcome (\cref{tab:replicates}). This is the noise floor against which every paired comparison with A1 is read.

Besides this dedicated replicate, the records contain four pairs of runs in which nothing that the policy sees differs between the two runs%
 (\cref{tab:replicates}):
\begin{itemize}[leftmargin=*]
\item In LIBERO-10, LangGap's wording of a task is letter for letter the trained wording, so A1's ``LangGap wording''
condition repeats the trained-wording runs on \n{A1/d/replicate_same_prompt_same_start:pairs} starts:
\n{A1/d/replicate_same_prompt_same_start:base:k} and \n{A1/d/replicate_same_prompt_same_start:cond:k} successes, and
\n{A1/d/replicate_same_prompt_same_start:chg} runs changed outcome
(\n{A1/d/replicate_same_prompt_same_start:ob} lost, \n{A1/d/replicate_same_prompt_same_start:oc} gained,
\n{A1/d/replicate_same_prompt_same_start:p}).
\item For \n{lg/case/tasks} kitchen tasks LangGap's wording differs only in capitalization: \n{lg/case:base:k} and
\n{lg/case:cond:k} of \n{lg/case:pairs}, \n{lg/case:chg} runs changed.
\item The first LIBERO-10 runs of A1 used a 300-step limit and were repeated with 520 steps:
\n{rep/setaside:base:kn} and \n{rep/setaside:cond:kn}. Of the \n{rep/setaside:oc} runs gained, \n{rep/setaside/needed_more}
needed more than 300 steps, so \n{rep/setaside:ob} lost and \n{rep/setaside/unexpl_gain} gained run remain unexplained by
the limit.
\item D2's start ``object just grasped'' and B2's runs told the recorded target start from the same saved states with the
same instruction: \n{rep/b2d2/both} succeed in both, \n{rep/b2d2/only_D2} only in D2, \n{rep/b2d2/only_B2} only in B2.
\end{itemize}
The first of these replicates shows that on long tasks a difference of \n{rep/l10diff} points at $n=100$ arises with
nothing changed.
All paired comparisons use the first run of the baseline; the second run shows how much of a difference run-to-run variation alone produces on exactly the starts each experiment used. The variation is concentrated in the long LIBERO-10 tasks (\n{rep/a1/l10:chg} of \n{rep/a1/l10:pairs} runs changed; the identical-prompt replicate above changed \n{A1/d/replicate_same_prompt_same_start:chg}). On the starts used by E2, E3, E4 and H3 (the 20-task set, first 5 starts) the two baseline runs differ in \n{rep/sub/twenty5:chg} of \n{rep/sub/twenty5:pairs} runs (\n{rep/sub/twenty5:base:kn} and \n{rep/sub/twenty5:cond:kn}); on those of B3 (the 20-task set, 10 starts) in \n{rep/sub/twenty10:chg} of \n{rep/sub/twenty10:pairs}; on those of H2 and H4 (one-object tasks, first 5 starts) in \n{rep/sub/oneobj5:chg} of \n{rep/sub/oneobj5:pairs}; and on those of C5 (all 40 tasks, first 5 starts) in \n{rep/sub/all5:chg} of \n{rep/sub/all5:pairs}. Read against this, the few runs lost under the camera and table changes (E2, E3; at most \n{P/E2/camera_shift/all:ob} of 100, none gained), under the slippery object (H4; \n{P/H4/slippery/all:ob} of 140) and under the B3 word-order and verb rewordings (\n{P/B3/word_order/all:ob} and \n{P/B3/verb/all:ob} of 200) exceed the variation between the two baseline runs on the same starts, but they are too few to be separated from it by a test (\cref{tab:paired}). We report them as no measurable loss; real losses of a few points are possible.%
 Two
further checks show how much results vary between different starts of the same tasks. The kitchen new-object pairs, run in both B1 and D4 with the same instructions but
other starts, succeed in \rk{x/kit6/B1} and \rk{x/kit6/D4} (Fisher's exact test, \n{x/kit6/fisher}). The 7 trained
kitchen pairs, run in A1 and in D4, succeed in \rk{x/kit7/A1} and \rk{x/kit7/D4}.

\begin{table}[t]
\centering\small
\begin{tabular}{@{}p{7.2cm} r r r c r c@{}}
\toprule
Replicate (nothing changed between the two runs) & Pairs & Run 1 & Run 2 & $-$/$+$ & Changed & $p$ \\
\midrule
A1 trained wording run twice on the same starts (all suites) & 400 & 389 & 387 & 5/3 & 8 (2\%) & $0.727$ \\
A1 trained wording run twice on the same starts (kitchen) & 100 & 97 & 96 & 1/0 & 1 (1\%) & $1.0$ \\
A1 trained wording run twice on the same starts (grocery) & 100 & 100 & 100 & 0/0 & 0 (0\%) & $1.0$ \\
A1 trained wording run twice on the same starts (spatial) & 100 & 98 & 98 & 0/0 & 0 (0\%) & $1.0$ \\
A1 trained wording run twice on the same starts (LIBERO-10) & 100 & 94 & 93 & 4/3 & 7 (7\%) & $1.0$ \\
A1, LIBERO-10: LangGap prompt identical to the trained wording & 100 & 94 & 87 & 10/3 & 13 (13\%) & $0.092$ \\
A1, kitchen: LangGap prompt differs by capital letters only & 50 & 49 & 49 & 1/1 & 2 (4\%) & $1.0$ \\
A1, LIBERO-10: first run with a 300-step limit vs final run with 520 steps$^{a}$ & 46 & 42 & 45 & 1/4 & 5 (11\%) & $0.375$ \\
D2 ``object just grasped'' vs B2 told the recorded target (same saved state, same instruction) & 40 & 30 & 30 & 1/1 & 2 (5\%) & $1.0$ \\
\bottomrule
\end{tabular}

\caption{Pairs of runs in which nothing seen by the policy changed. ``Run~1/Run~2'' = successes; ``$-$/$+$'' = starts
that succeeded only in run~1 / only in run~2; $p$: exact McNemar test. $^{a}$The second run had a longer step limit. Of
its 4 extra successes, 3 needed more than 300 steps.}
\label{tab:replicates}
\end{table}

\section{Every experiment in detail}\label{sec:results}

\begin{figure}[t]
\centering
\includegraphics[width=0.86\textwidth]{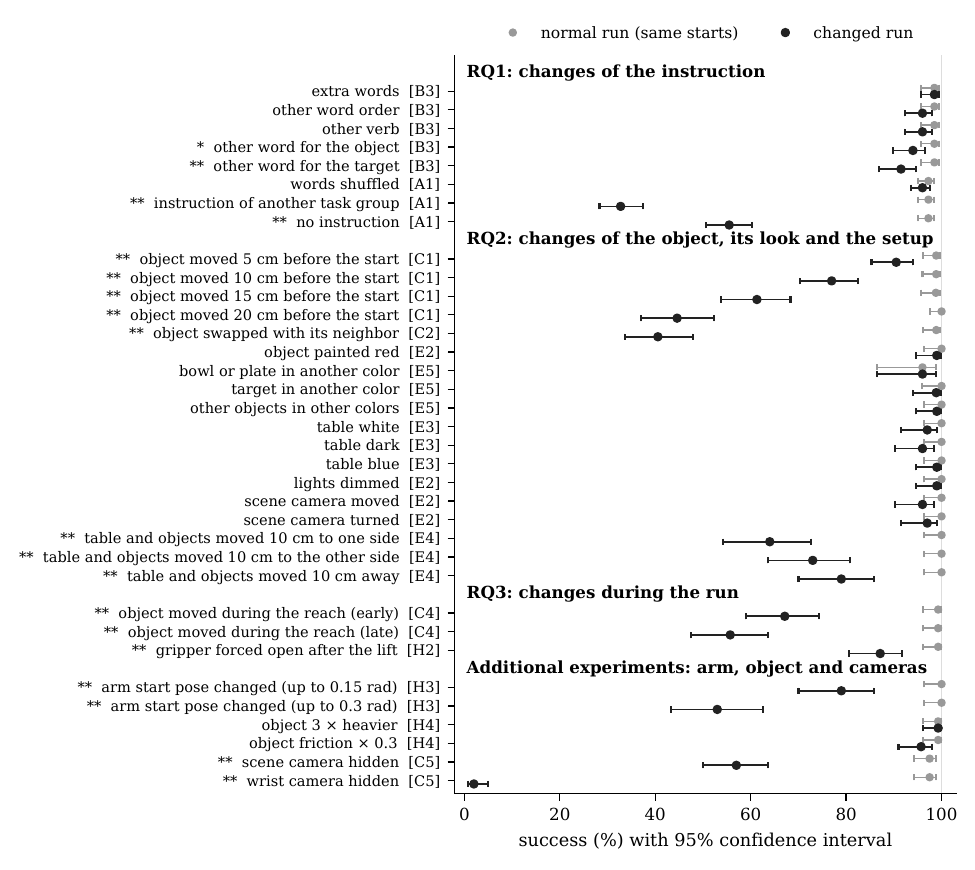}
\caption{Success under each change of the trained tasks (black) and in the normal runs from the same starts (gray).
Each point pools all task groups of the experiment. The code of the experiment is in brackets. Bars are 95\%
confidence intervals. Paired test: * $p<0.05$, ** $p<0.001$.}
\label{fig:forest}
\end{figure}

The subsections follow the three research questions of \cref{sec:findings}; the last one
gives the additional experiments. Each experiment heading names the sub-question it answers. For every experiment we state what was changed, what was held fixed, the number of
episodes, the rates with Wilson intervals and, where a baseline shares the starts, the paired result in the form
``$-$lost/$+$gained, $p$''. \Cref{fig:forest} shows the changes of trained tasks that are compared with the
normal run on the same starts. Every paired comparison is listed in \cref{tab:paired} and every rate by suite in
\cref{tab:suites}.

\subsection{RQ1: Does the VLA genuinely follow the language instruction?}\label{sec:app_rq1}

\begin{figure}[t]
\centering
\includegraphics[width=\textwidth]{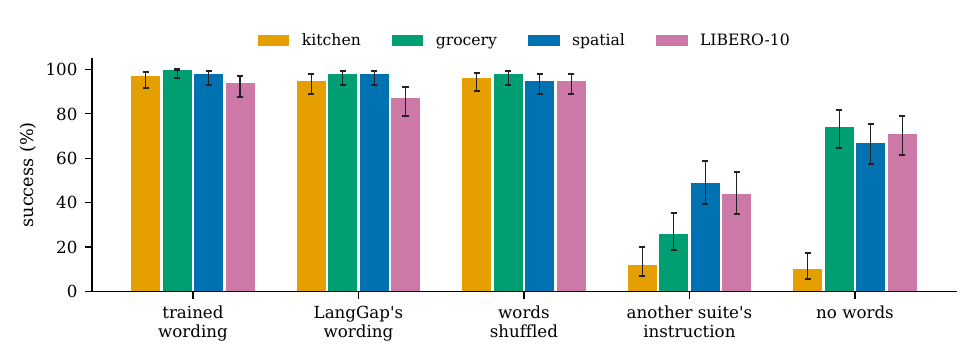}
\caption{A1: success by prompt version and suite (100 episodes per bar; Wilson 95\% intervals).}
\label{fig:a1}
\end{figure}

\paragraph{A1 (Q1.1, Q1.3, Q1.4): five versions of the instruction (\n{cov/A1/run} episodes).}
\emph{Changed:} the prompt of each of the 40 trained tasks, in five versions: the trained wording; LangGap's wording of
the same task; the trained words in shuffled order (\instr{the put stove the on bowl}); the trained wording of the task
with the same index in the next suite (\cref{app:prompts}; for \instr{put the bowl on the stove}: \instr{pick up the cream cheese and place it
in the basket}); and the empty string. \emph{Fixed:} the 10 seeded starts of each task. \Cref{tab:a1,fig:a1} give the
results. With the trained wording \piz{} succeeds in \rci{A1/correct/all}. Shuffled words cause no measurable loss
(\rk{A1/shuffled/all}, \pq{P/A1/shuffled/all}).

LangGap's wording needs care. It differs from the trained wording by more than capital letters for
\n{lg/reworded/tasks} tasks (e.g.\ \instr{Open the middle layer of the drawer} for \instr{open the middle drawer of the
cabinet}, \instr{Pick the akita black bowl next to the ramekin and place it on the plate}). For \n{lg/case/tasks} kitchen
tasks only the capitalization changes, and for the \n{lg/identical/tasks} LIBERO-10 tasks the two prompts are identical.
On the \n{lg/reworded:pairs} runs with a reworded prompt success is \pc{lg/reworded:cond} against
\pc{lg/reworded:base} with the trained wording (\pq{lg/reworded}), no measurable loss. The pooled value over all \n{A1/langgap_wording/all:n}
runs, \rk{A1/langgap_wording/all} (\pq{P/A1/langgap_wording/all}), is lowered by the \n{lg/identical:pairs} LIBERO-10 runs with an identical
prompt, which are a replicate of the baseline (\cref{sec:noise}), not a wording effect.

The two versions without the task's words lower success. With another suite's instruction success falls to
\rk{A1/unrelated/all}, and with no words to \rci{A1/empty/all} (\pq{P/A1/empty/all}). The loss depends on the suite.
Without words, the kitchen succeeds in \rk{A1/empty/kit}, and in \n{A1/empty/kit:inst} of its 100 runs another
trained kitchen task was completed instead (most often \instr{put the bowl on the plate}). The grocery, spatial and
LIBERO-10 scenes still succeed in \rk{A1/empty/gro}, \rk{A1/empty/spa} and \rk{A1/empty/l10}. These values agree with
LIBERO-CF's vision-only evaluation of \piz{} for Spatial, Goal and Long (\n{set/cf_spa}, \n{set/cf_goal},
\n{set/cf_l10}\%), while our grocery value is higher than its \n{set/cf_obj}\% \citep{fang2026vision}. In the
\emph{one-task scenes}, which were trained with one task each, the scene alone is enough for most runs. In the kitchen,
which was trained with ten, the words decide. Outside the kitchen, an instruction from another suite lowers success more than no instruction (grocery
\pc{A1/unrelated/gro}, spatial \pc{A1/unrelated/spa}, LIBERO-10 \pc{A1/unrelated/l10}). In the grocery scenes another
object was put into the basket in \n{A1/unrelated/gro:inst} of these runs.

\begin{table}[t]
\centering\small
\begin{tabular}{@{}l r r r r r c@{}}
\toprule
Prompt & Kitchen & Grocery & Spatial & LIBERO-10 & All & $p$ vs trained \\
\midrule
trained wording & 97.0 \textcolor{gray}{\scriptsize 97/100} & 100.0 \textcolor{gray}{\scriptsize 100/100} & 98.0 \textcolor{gray}{\scriptsize 98/100} & 94.0 \textcolor{gray}{\scriptsize 94/100} & 97.2 \textcolor{gray}{\scriptsize 389/400} & baseline \\
LangGap's wording & 95.0 \textcolor{gray}{\scriptsize 95/100} & 98.0 \textcolor{gray}{\scriptsize 98/100} & 98.0 \textcolor{gray}{\scriptsize 98/100} & 87.0 \textcolor{gray}{\scriptsize 87/100} & 94.5 \textcolor{gray}{\scriptsize 378/400} & $0.043$ \\
words shuffled & 96.0 \textcolor{gray}{\scriptsize 96/100} & 98.0 \textcolor{gray}{\scriptsize 98/100} & 95.0 \textcolor{gray}{\scriptsize 95/100} & 95.0 \textcolor{gray}{\scriptsize 95/100} & 96.0 \textcolor{gray}{\scriptsize 384/400} & $0.359$ \\
another suite's instruction & 12.0 \textcolor{gray}{\scriptsize 12/100} & 26.0 \textcolor{gray}{\scriptsize 26/100} & 49.0 \textcolor{gray}{\scriptsize 49/100} & 44.0 \textcolor{gray}{\scriptsize 44/100} & 32.8 \textcolor{gray}{\scriptsize 131/400} & $<10^{-5}$ \\
no words (empty prompt) & 10.0 \textcolor{gray}{\scriptsize 10/100} & 74.0 \textcolor{gray}{\scriptsize 74/100} & 67.0 \textcolor{gray}{\scriptsize 67/100} & 71.0 \textcolor{gray}{\scriptsize 71/100} & 55.5 \textcolor{gray}{\scriptsize 222/400} & $<10^{-5}$ \\
\bottomrule
\end{tabular}

\caption{A1: success (\%, successes/episodes) by prompt version and suite, 10 starts per task. $p$: exact McNemar test
against the trained wording on the same 400 starts. LangGap's wording equals the trained wording for the LIBERO-10 tasks
(see text).}
\label{tab:a1}
\end{table}

\paragraph{A2 (Q1.2): ten instructions from the same start (\n{cov/A2/run} episodes).}
\emph{Changed:} the instruction, over all 10 kitchen tasks. \emph{Fixed:} 20 starting scenes shared by all instructions.
Success is \rci{A2/shared_start/all}: \n{A2/d/instructions_at_100pct} instructions succeed in 20 of 20 runs and
\instr{put the wine bottle on the rack} in \n{A2/d/per_instruction/libero_goal_orig_put_the_wine_bottle_on_the_rack:kn}.
On every one of the \n{A2/d/distinct_outcomes_per_start/starts} starts the ten instructions led to ten different outcomes,
and all ten were correct on \n{A2/d/starts_with_all_10_correct} starts. Among tasks trained in the same scene, the words select
the behavior.

\begin{figure}[t]
\centering
\includegraphics[width=\textwidth]{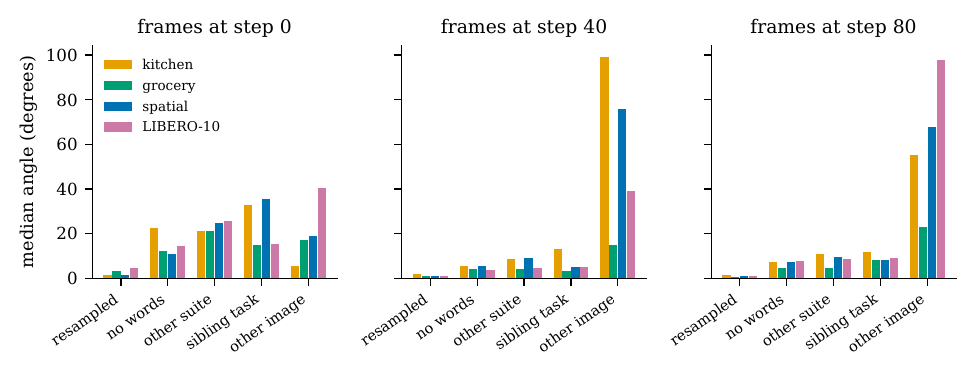}
\caption{A3: median angle between the hand's heading under the true prompt and under each change, per suite and moment
(\n{A3/frames} frames; ``resampled'' = the true prompt sampled again; ``sibling task'' = the next trained task of the same
suite; ``other suite'' = another suite's instruction; ``other image'' = another task's observation at the same step).}
\label{fig:a3}
\end{figure}

\paragraph{A3 (Q1.1, Q1.2, Q3.1): how strongly do words and images steer the action? (offline, \n{A3/calls} model calls).}
\emph{Changed:} for \n{A3/frames} saved observations from successful A1 runs (steps 0, 40 and 80; \n{set/a3_eps} runs
per task), the prompt (empty, another suite's task, the next trained task of the same suite) or the whole observation
(another task's frame of the same suite at the same step, with the true prompt). \emph{Fixed:} for each frame,
\n{set/a3_k} action chunks are sampled per version. The measure is the angle between the direction in which the hand is
sent (the summed translation of the \n{set/replan} executed actions, averaged over the samples) under the true prompt and under the
change. The reference is the angle between two sets of samples with the true prompt. At the start of a run, the median
angle per suite is \n{A3/r/resampled_start_only/lo}--\n{A3/r/resampled_start_only/hi}$^\circ$ for resampling,
\n{A3/r/start_words_changed/lo}--\n{A3/r/start_words_changed/hi}$^\circ$ when the words change and
\n{A3/r/start_image_changed/lo}--\n{A3/r/start_image_changed/hi}$^\circ$ when the image changes (the network does not
use the state, so another task's observation changes only the two images). Later in the run
(steps 40 and 80) changed words turn the heading by only \n{A3/r/later_words_changed/lo}--\n{A3/r/later_words_changed/hi}$^\circ$,
while another image turns it by \n{A3/r/later_image_changed/lo}--\n{A3/r/later_image_changed/hi}$^\circ$
(\cref{fig:a3}). The words set the direction at the start. Once the motion is under way, what the robot sees dominates.
In the kitchen at step~0, where the scene is shared by all tasks, another image barely matters
(\n{A3/m/kit/0/angle_image}$^\circ$) while changed words turn the heading by \n{A3/m/kit/0/angle_unrelated}--\n{A3/m/kit/0/angle_sibling}$^\circ$. At step 80, \n{A3/frames_by_suite_step/libero_goal/80} kitchen and \n{A3/frames_by_suite_step/libero_spatial/80}
spatial frames remain because some runs had already ended.

\paragraph{B3 (Q1.3): same meaning, other words (\n{cov/B3/run} episodes).}
\emph{Changed:} the prompt of the 20-task set, rewritten by hand in five ways that keep the meaning: another word for the
object (\instr{put the dish on the stove}, \instr{pick up the catsup \dots}), another word for the target (\instr{put the
bowl on the cooktop}, \instr{\dots{} in the bin}), another verb (\instr{place the bowl on the stove}), another word order
(\instr{on the stove, put the bowl}) and extra words (\instr{please put the bowl on the stove now}). All prompts are in
\cref{tab:b3prompts}. \emph{Fixed:} A1's starts (baseline \rk{P/B3/extra_words/all:base}). Extra words
(\pc{B3/extra_words/all}, \n{P/B3/extra_words/all:p}), another word order (\pc{B3/word_order/all}, \n{P/B3/word_order/all:p})
and another verb (\pc{B3/verb/all}, \n{P/B3/verb/all:p}) cause no measurable loss. Another word for the object
(\rci{B3/object_synonym/all}, \pq{P/B3/object_synonym/all}) and for the target (\rci{B3/target_synonym/all},
\pq{P/B3/target_synonym/all}) both cost a few points. Their intervals overlap, so neither costs measurably more than the
other. The object effect is in the grocery scenes (\rk{B3/object_synonym/gro}, \n{P/B3/object_synonym/gro:p}), the
target effect in the kitchen (\rk{B3/target_synonym/kit}, \n{P/B3/target_synonym/kit:p}). The policy is not tied to the
exact trained string, but some synonyms lower its success.

\paragraph{B5 (Q1.4): an object that is not in the scene (\n{cov/B5/run} episodes).}
\emph{Changed:} in the trained instruction of each one-object task, the object is replaced by one that does not exist in
the scene (\instr{put the ketchup on the stove}, \instr{pick up the wine bottle and place it in the basket},
\instr{pick up the ketchup between the plate and the ramekin and place it on the plate}; \cref{tab:b5}). \emph{Fixed:}
A1's starts. The task's own goal, with its own object, came true anyway in \rk{B5/d/spa/did_the_instructed_scene_task__success}
of the spatial runs, \rk{B5/d/kit/did_the_instructed_scene_task__success} of the kitchen runs and
\rk{B5/d/gro/did_the_instructed_scene_task__success} of the grocery runs. Counting any trained task of the scene, the
kitchen reaches \pc{B5/d/kit/did_any_trained_task__success_or_another_trained_goal} and the grocery scenes
\pc{B5/d/gro/did_any_trained_task__success_or_another_trained_goal}. Compared with the empty prompt on the same starts, the
instruction with the absent object leads to the trained task more often (\rk{P/B5/absent_object@empty/all:cond} against
\rk{P/B5/absent_object@empty/all:base}, \pq{P/B5/absent_object@empty/all}). The rest of the sentence still points to the
trained task, and an unknown object word does not stop the policy.

\paragraph{B1 (Q1.5): LangGap's new instructions in trained scenes (\n{cov/B1/run} episodes).}
\emph{Changed:} the instruction, to each of LangGap's 59 extended tasks \citep{hou2026langgap}, which keep a trained scene
and ask for another object, another target, a place described in words, or a drawer action (\cref{tab:b1prompts}).
\emph{Fixed:} 10 seeded starts per task. Success is \rci{B1/full/all} (task-resampled \n{B1/full/all:boot}\%), close to
the \n{set/lg_ext}\% that LangGap reports for \piz{} (20 episodes per task, and its released evaluation code runs LeRobot's \piz{} LIBERO checkpoint, not openpi's \ckpt{}) \citep{hou2026langgap}. Of the 59 tasks, \n{B1/x/zero_tasks} never succeed. By suite, the
grocery scenes reach \rk{B1/d/libero_object/all}, the kitchen \rk{B1/d/libero_goal/all} and the spatial scenes
\rk{B1/d/libero_spatial/all}. In the kitchen, the \n{B1/x/kit_newobj/tasks} tasks that name another object with a known target succeed in
\rk{B1/x/kit_newobj}. In the same LangGap group, \n{B1/x/kit_other2/tasks} further tasks (\instr{open the bottom drawer of the cabinet},
\instr{put the bowl in front of the stove}) succeed in \n{B1/x/kit_other2:kn}, and the one new-target task
(\instr{put the wine bottle in front of the stove}) in \n{B1/d/libero_goal/change_target:kn}. In the spatial scenes,
other objects succeed in \n{B1/d/libero_spatial/change_object:kn}, other targets in
\n{B1/d/libero_spatial/change_target:kn}, places described in words in \n{B1/d/libero_spatial/spatial_description:kn}
and drawer actions in \n{B1/d/libero_spatial/drawer_action:kn}.

The failures share a pattern. In \n{B1/d/all:failsP} of the \n{B1/d/all:fails} failed runs (\pc{B1/d/all:failsPpct}),
another trained task of the scene was completed instead, and in the grocery scenes in
\n{B1/d/libero_object/all:failsP} of \n{B1/d/libero_object/all:fails}. In the grocery scenes the object in the instruction was
grasped first in only \n{B1/full/gro:fgn} of \n{B1/full/gro:fgden} runs. In the spatial scenes with a new target, the
policy picked up the right bowl first in \n{B1/d/libero_spatial/change_target:fgn} of
\n{B1/d/libero_spatial/change_target:fgden} runs, and in \n{B1/d/libero_spatial/change_target:failsP} of the
\n{B1/d/libero_spatial/change_target:fails} failures the scene's trained task (the bowl on the plate) was completed
instead.

\begin{figure}[t]
\centering
\includegraphics[width=\textwidth]{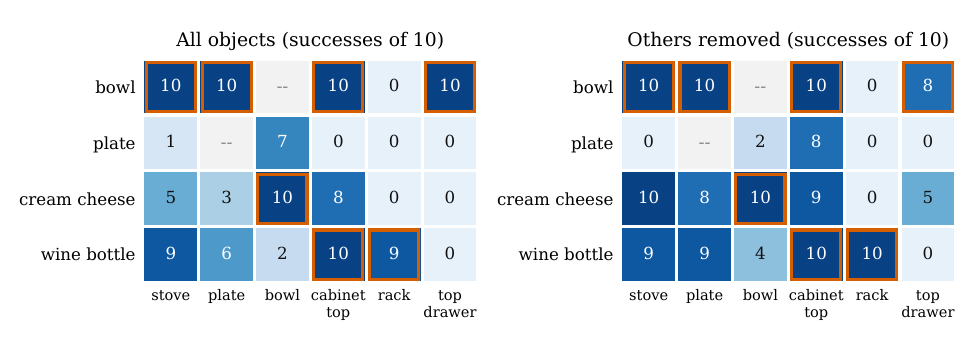}
\caption{D4: successes out of 10 for every object (rows) and target (columns) in the kitchen, with all objects and with
the other objects removed (same starts). Outlined: the 7 pairs trained as kitchen tasks. The same numbers are in
\cref{tab:d4}.}
\label{fig:d4}
\end{figure}

\paragraph{D4 (Q1.5, Q1.6): every object to every target in the kitchen (\n{cov/D4/run} episodes).}
\emph{Changed:} 4 objects (bowl, plate, cream cheese, wine bottle) $\times$ 6 targets (stove, plate, bowl, cabinet top,
rack, top drawer), 22 pairs (an object is not put on itself), each with all objects and with the others removed
(instructions \instr{put the \textless object\textgreater{} on the \textless target\textgreater}, \instr{\dots{} in the bowl},
\instr{open the top drawer and put the \textless object\textgreater{} inside}). \emph{Fixed:} 10 seeded starts per pair,
shared by its two versions. The 7 trained pairs succeed in \rk{D4/d/full/trained_pairs} and \rk{D4/d/distractor_free/trained_pairs}.
The 15 new pairs succeed in \rci{D4/d/full/new_pairs} with all objects and \rci{D4/d/distractor_free/new_pairs} without
(\pq{D4/d/new_pairs_paired_full_vs_distractor_free}; resampling whole pairs gives \n{D4/x/newboot/full}\% and
\n{D4/x/newboot/free}\%). The gain comes from a few pairs (\cref{fig:d4}): plate to the cabinet top
\n{D4/m/plate_to_cabinet_top/full} $\rightarrow$ \n{D4/m/plate_to_cabinet_top/free}, cream cheese to the stove
\n{D4/m/cream_cheese_to_stove/full} $\rightarrow$ \n{D4/m/cream_cheese_to_stove/free}, to the plate
\n{D4/m/cream_cheese_to_plate/full} $\rightarrow$ \n{D4/m/cream_cheese_to_plate/free} and into the top drawer
\n{D4/m/cream_cheese_to_top_drawer/full} $\rightarrow$ \n{D4/m/cream_cheese_to_top_drawer/free}, wine bottle to the plate
\n{D4/m/wine_bottle_to_plate/full} $\rightarrow$ \n{D4/m/wine_bottle_to_plate/free}. One pair drops (plate into the bowl
\n{D4/m/plate_to_bowl/full} $\rightarrow$ \n{D4/m/plate_to_bowl/free}). The rack never works for a new object
(\n{D4/d/new_object_to_rack/full:kn} and \n{D4/d/new_object_to_rack/distractor_free:kn}), and the top drawer works only without the
other objects (\n{D4/d/new_object_to_top_drawer/full:kn} and \n{D4/d/new_object_to_top_drawer/distractor_free:kn}). The
plate is a hard object for most targets. Some new combinations fail even without the other objects. Others succeed once
the other objects are removed. The same kitchen instructions run in B1 and in D4 from different starts succeed in
\rk{x/kit6/B1} and \rk{x/kit6/D4} (\cref{sec:noise}). Single cells of 10 runs are examples, not estimates.

\paragraph{B2 (Q1.5): the object is already in the hand (\n{cov/B2/run} episodes).}
\emph{Changed:} the target in the instruction. \emph{Fixed:} the start, a saved state 10 steps after the first grasp in a
recorded successful \piz{} run, the same 10 states for every target of an object. The recorded runs carried the bowl to the
stove, the wine bottle to the rack and the cream cheese into the bowl (trained tasks), and the plate to the stove (an
untrained pair). When told the recorded target, the restart succeeds for the cream cheese and the bowl in
\n{B2/d/cream_cheese/told_demo_target:kn} and \n{B2/d/bowl/told_demo_target:kn}, but only in
\n{B2/d/plate/told_demo_target:kn} and \n{B2/d/wine_bottle/told_demo_target:kn} for the plate and the wine bottle, so
these restarts are fragile in themselves. When told another target, the cream cheese ended nearest the bowl, its recorded
target, in \rk{B2/d/cream_cheese/told_another_target/ended_nearest_demo_target} of runs, and the task succeeded in
\n{B2/d/cream_cheese/told_another_target/success:kn}. The wine bottle ended nearest the rack in
\n{B2/d/wine_bottle/told_another_target/ended_nearest_demo_target:kn}. The bowl followed the words more often
(\n{B2/d/bowl/told_another_target/success:kn} successes: \n{B2/d/bowl/success_per_told_target/plate:kn} for the plate,
\n{B2/d/bowl/success_per_told_target/cabinet_top:kn} for the cabinet top, \n{B2/d/bowl/success_per_told_target/rack:kn} for the rack). The plate
never ended at the stove (\n{B2/d/plate/told_another_target/ended_nearest_demo_target:kn}). With an object in the hand,
the trained destination of that object often wins over the words, most clearly for the cream cheese.

\paragraph{D3 (Q1.5): two-part tasks, one part at a time (\n{cov/D3/run} episodes).}
\emph{Changed:} for the 9 two-part LIBERO-10 tasks, the whole instruction is replaced by its parts (e.g.\ \instr{pick up
the alphabet soup and place it in the basket}, then \instr{pick up the tomato sauce and place it in the basket}). The next
part is given as soon as the simulator reports the previous one done. \emph{Fixed:} A1's starts. Success is
\rk{D3/one_part_at_a_time/all} against \rk{P/D3/one_part_at_a_time/all:base} with the whole instruction
(\pq{P/D3/one_part_at_a_time/all}). In \n{D3/x/no_change_succ} runs the task was completed without any change of
instruction, \n{D3/x/no_change_moka} of them in \instr{put both moka pots on the stove}, done under the first part's
instruction. Splitting the instruction neither helps nor hurts measurably. Giving the parts one at a time does not remove the
failures of the long tasks.

\paragraph{D1 (Q1.6): B1's new tasks with the other objects removed (\n{cov/D1/run} episodes).}
\emph{Changed:} every movable object except the object in the instruction and a movable target is made invisible and collision-free and
is parked below the floor. Fixtures (cabinet, stove, rack, basket) stay. \emph{Fixed:} the instruction and the starting
scene of B1 (55 of its 59 tasks, without three spatial drawer actions and the kitchen bottom-drawer task) and of
A1 (the 28 one-object trained tasks). On the new tasks success rises from \pc{D1/d/all/extended:base} to
\rci{D1/d/all/extended:cond} on the same starts (\pq{D1/d/all/extended}). By suite, it rises from \pc{D1/d/libero_goal/extended:base}
to \pc{D1/d/libero_goal/extended:cond} in the kitchen, from \pc{D1/d/libero_object/extended:base} to
\pc{D1/d/libero_object/extended:cond} in the grocery scenes and from \pc{D1/d/libero_spatial/extended:base} to
\pc{D1/d/libero_spatial/extended:cond} in the spatial scenes (\cref{fig:d1}). Trained tasks show no measurable loss
(\pc{D1/d/all/original:base} and \pc{D1/d/all/original:cond}, \n{D1/d/all/original:p}). In the spatial scenes, removing the
other objects sometimes also removed what the bowl in the instruction stood on (cookie box, ramekin, cabinet), so the bowl started
elsewhere: in \n{d1x/new_displaced} of the \n{D1/d/libero_spatial/extended:pairs} new-task runs (up to \n{d1x/new_max_cm}~cm; \n{d1x/new_displaced_succ} of
them succeed) and in \n{d1x/orig_displaced} of the \n{D1/d/libero_spatial/original:pairs} trained-task runs (up to \n{d1x/orig_max_cm}~cm; all succeed). For
these runs D1 is not the same scene minus the other objects.

For many runs that fail in the full scene, the motion itself is possible. Once the other objects are gone, \piz{}
completes it. In these runs, what fails in the full scene is most likely the choice of what to act on (removing the
objects also removes obstacles and visual clutter). The motion is not always available, though. With the other objects
removed, success is \pc{D1/d/all/extended:cond}, far from the trained tasks' level.

\subsection{RQ1, Q1.7: How does information from the instruction influence action generation?}\label{sec:app_q17}

These analyses run offline on saved kitchen frames, so the robot does not move. F1 and F3 use the 22 D4 instructions
\instr{put the \textless object\textgreater{} on/in the \textless target\textgreater}, with 4 objects and 6 targets. F2
uses \n{F2/pairs} pairs of kitchen instructions. Layers are counted from 0 to \n{F1/lastlayer}.

\paragraph{F1 (Q1.7): what can be read from the action expert (\n{F1/samples} samples).}
\emph{Method:} the \n{F1/frames} kitchen start frames of A1 (10 per task) are each combined with the 22 instructions. At
each layer we keep the mean hidden state of the instruction's word tokens in the vision-language model and the mean hidden
state of the 10 action tokens in the action expert, at the first and at the last of the 10 denoising steps. A multinomial
logistic regression (linear probe) per layer is trained to read the object in the instruction (4 classes, chance 25\%) and the target
(6 classes). Test 1 holds out \n{F1/held_out_frames} frames (\n{F1/held_out_samples_object_and_target_probe} samples).
Test 2 trains the object probe on the instructions whose target is neither the rack nor the top drawer and tests it on the
eight instructions with those two targets (on all frames).

\begin{figure}[t]
\centering
\includegraphics[width=\textwidth]{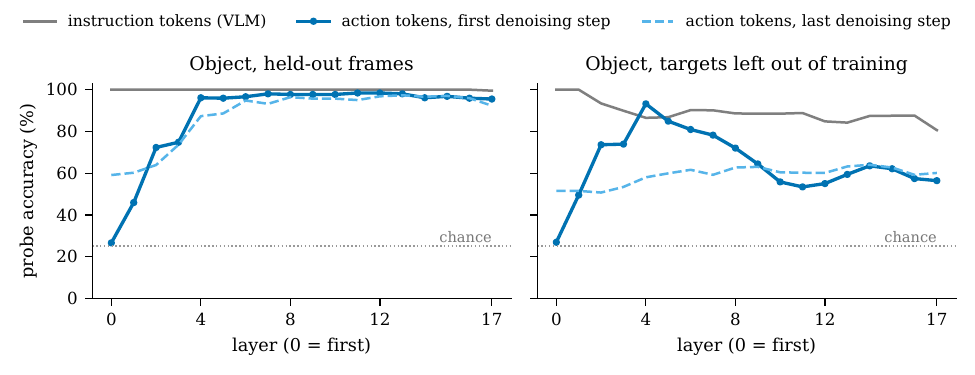}
\caption{F1: accuracy of linear probes for the object in the instruction, per layer. Left: test on \n{F1/held_out_frames} held-out
frames. Right: test on the instructions whose target (rack or top drawer) is absent from the probe's training set. Both
action-token curves are shown for the first and the last denoising step. The solid blue curves are the same token stream
in both panels.}
\label{fig:f1}
\end{figure}

\emph{Results} (\cref{fig:f1}): from the word tokens the object is read at \n{F1/words_object_pct/lo}--\n{F1/words_object_pct/hi}\%
in every layer. From the action tokens at the first denoising step it is read at \n{F1/action_first_step_object_pct/0}\% at
layer~0 and \n{F1/action_first_step_object_pct/lo4}--\n{F1/action_first_step_object_pct/hi4}\% from layer~4 on. The target
is read at \n{F1/action_first_step_target_pct/lo4}--\n{F1/action_first_step_target_pct/hi4}\% from layer~4 on. The instruction
does reach the action expert, and early. In test~2 the object is read from the same stream at
\n{F1/action_first_step_object_unseen_targets_pct/4}\% at layer~4 and \n{F1/action_first_step_object_unseen_targets_pct/5}\%
at layer~5, but only at \n{F1/action_first_step_object_unseen_targets_pct/lo9}--\n{F1/action_first_step_object_unseen_targets_pct/hi9}\%
from layer~9 on. At the last denoising step it is read at \n{F1/action_last_step_object_unseen_targets_pct/lo}--\n{F1/action_last_step_object_unseen_targets_pct/hi}\%
in every layer. In the deeper layers of the action expert the object cannot be read linearly apart from the
target. A probe that never saw an object paired with the rack or the drawer reads it poorly there. Even the word tokens
lose some of this separation (\n{F1/words_object_unseen_targets_pct/lo}--\n{F1/words_object_unseen_targets_pct/hi}\%).

\begin{figure}[t]
\centering
\includegraphics[width=\textwidth]{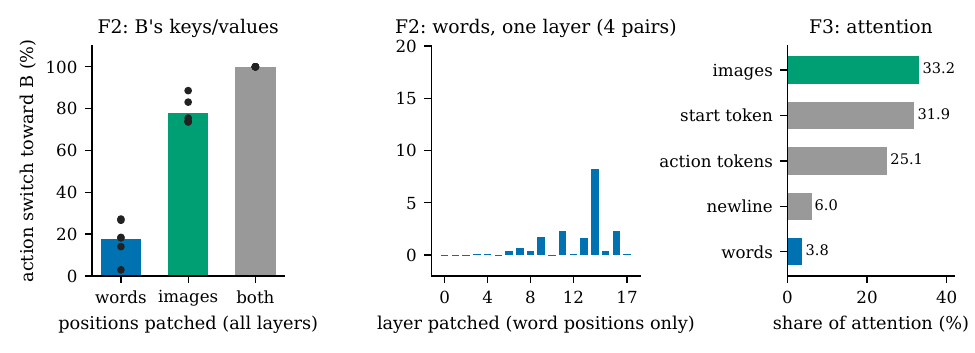}
\caption{F2 (left, middle): how far the action moves toward instruction B's action when B's keys and values replace A's at the
word positions, the image positions or both (bars: mean over \n{F2/words_all_layers/n} frame--pair cases; dots: the \n{F2/pairs} pair means), and when the
word positions are patched at one layer only (mean over \n{F2/single_layer_pairs} pairs). F3 (right): share of the
action tokens' attention, mean over the 18 layers.}
\label{fig:f2f3}
\end{figure}

\paragraph{F2 (Q1.7): which path does the instruction take to the action? (\n{F2/frames} frames $\times$ \n{F2/pairs} instruction pairs).}
\emph{Method:} for a frame and two instructions A and B (two pairs with another object, two with another target, two with
another task), the action expert runs on A's prefix, but the cached keys and values of some prefix positions are taken from B's
prefix: the word positions at all layers, the image positions at all layers, both, or the word positions at a single
layer. ``Word positions'' are the whole prompt slot: the start token, the words and the newline that ends the prompt. All
runs of a frame start from the same noise. The measure is how far the executed part of the action chunk moves from A's
action toward B's (0\% = A's action, 100\% = B's), projected on the line between them. \emph{Results}
(\cref{fig:f2f3}): patching both gives \pc{F2/everything/mean} (a check, since the whole prefix is then B's). Patching the word positions moves the action by
\pc{F2/words_all_layers/mean} on average (pairs \n{F2/words_all_layers/plo}--\pc{F2/words_all_layers/phi}). Patching the
image positions moves it by \pc{F2/images_all_layers/mean} (pairs \n{F2/images_all_layers/plo}--\pc{F2/images_all_layers/phi}).
In \piz{}'s prefix the image tokens attend to the instruction, so B's words are already mixed into the image positions'
keys and values. The action expert takes most of the instruction's effect from there, not from the word positions. Word
positions patched at a single layer move the action by at most \pc{F2/single_max_mean} on average over the
\n{F2/single_layer_pairs} pairs with equal token counts (layer~\n{F2/single_top_layer}). The strongest single pair
reaches \pc{F2/best_single_max}. There are far more image positions than word positions, which is part of why
they carry more.

\paragraph{F3 (Q1.7): where the action tokens attend (the F1 kitchen samples).}
At each layer, each action token's softmax attention weights sum to 100\% over all prefix and action tokens; we sum
these weights by token group and average over heads, action tokens, denoising steps, samples and the 18 layers. On
average, the action tokens' attention goes to the image tokens (\pc{F3/r/images}), the start-of-sequence token
(\pc{F3/r/bos}, an attention sink), the action tokens themselves (\pc{F3/r/actions}), the newline that ends the prompt
(\pc{F3/r/newline}) and the instruction's words (\pc{F3/r/words}; \n{F3/words_lo}--\pc{F3/words_hi} per layer).
Attention is not influence, but the small direct share on the words agrees with F2.

\subsection{RQ2: Does the VLA localize the target object or simply move to its expected location?}\label{sec:app_rq2}

\paragraph{C1 (Q2.1): the object moved before the start (\n{cov/C1/run} episodes).}
\emph{Changed:} in the grocery and spatial one-object tasks, the object is moved \n{set/c1_d1}, \n{set/c1_d2},
\n{set/c1_d3} or \n{set/c1_d4}~cm in a random direction, chosen among \n{set/c1_dirs} directions for which the new spot
stays in the workspace, keeps at least \n{set/c1_gap}~cm from other objects and lets the scene settle without anything
sliding, falling or tipping.
\emph{Fixed:} A1's starts and the instruction. In the grocery scenes success falls from \pc{C1/d/baseline_A1_correct/libero_object}
to \rk{C1/d/shift_05cm/libero_object/success}, \rk{C1/d/shift_10cm/libero_object/success},
\rk{C1/d/shift_15cm/libero_object/success} and \rk{C1/d/shift_20cm/libero_object/success}, with all 10 tasks at every distance
(\cref{fig:c1}). In the spatial scenes no free spot existed for \n{cov/C1/skipped} cells, so the task set shrinks with
distance: \n{C1/x/tasks/shift_05cm}, \n{C1/x/tasks/shift_10cm}, \n{C1/x/tasks/shift_15cm} and \n{C1/x/tasks/shift_20cm}
of the 10 tasks have runs. Success there is \rk{C1/d/shift_05cm/libero_spatial/success},
\rk{C1/d/shift_10cm/libero_spatial/success}, \rk{C1/d/shift_15cm/libero_spatial/success} and
\rk{C1/d/shift_20cm/libero_spatial/success}, against \rk{C1/x/spa_base} on the same starts. At 5~cm the paired test does
not separate it from the baseline (\n{P/C1/shift_05cm/spa:p}). On the \n{C1/x/common_tasks} spatial tasks with runs at all
four distances the values are \pc{C1/x/common/shift_05cm}, \pc{C1/x/common/shift_10cm}, \pc{C1/x/common/shift_15cm} and
\pc{C1/x/common/shift_20cm}. One task (\instr{\dots{} in the top drawer of the wooden cabinet \dots}) accounts for much of the
drop, with \n{C1/x/drawer/shift_05cm}, \n{C1/x/drawer/shift_10cm}, \n{C1/x/drawer/shift_15cm} and
\n{C1/x/drawer/shift_20cm}. In the grocery scenes the hand still reached the new place (within \n{set/reach_cm}~cm) in
\pc{C1/d/shift_15cm/libero_object/hand_within_5cm_new_place} of runs at \n{set/c1_d3}~cm and
\pc{C1/d/shift_20cm/libero_object/hand_within_5cm_new_place} at \n{set/c1_d4}~cm. For these small shifts (up to
\n{set/c1_d4}~cm) of a trained task's object, the policy moves toward the new position, with a loss that grows with
distance. In the grocery scenes most runs with the largest move fail.

\paragraph{Q2.2: pick places in the grocery scenes (records of A1, B1, C2 and D1).}
In its own trained task, each grocery object starts at one of \n{gro/pick/places} places. We call this place the
object's \emph{pick place}, a place from which that object was picked up in training. An object counts as standing at its
pick place if it starts within \n{gro/pick/tol_cm}~cm of it. In every grocery scene exactly \n{gro/pick/per_scene} objects
stand at their own pick place: the object of the scene's task and the object of another scene's task.
\emph{New instructions (B1):} \n{gro/new/at:tasks} of the grocery instructions name the second of these objects and
\n{gro/new/else:tasks} name an object at another place. Success is \n{gro/new/at:k}/\n{gro/new/at:n} against
\n{gro/new/else:k}/\n{gro/new/else:n}. The object in the instruction is grasped first in \n{gro/new/at:first} and
\n{gro/new/else:first} runs. The objects at another place stand \n{gro/new/else:dmin} to \n{gro/new/else:dmax}~cm from
their own pick place. In these \n{gro/new/else:n} runs the first grasp is an object at its pick place in
\n{gro/new/else:first_pick} runs, and a trained task is completed in \n{gro/new/else:trained}. For comparison, the object
of a trained task that is moved by 10~cm is reached in \pc{C1/d/shift_10cm/libero_object/hand_within_5cm_new_place} of runs (C1). \emph{Other objects removed (D1):} success is \n{gro/alone/at:k}/\n{gro/alone/at:n}
and \n{gro/alone/else:k}/\n{gro/alone/else:n}. The object is grasped first in \n{gro/alone/at:first} and
\n{gro/alone/else:first} runs. \emph{No instruction (A1):} of \n{gro/empty/first:n} runs, the first grasp is the
object of the scene's task in \n{gro/empty/first:target}, the second object at a pick place in
\n{gro/empty/first:other_pick}, another object in \n{gro/empty/first:elsewhere} and nothing in
\n{gro/empty/first:none}. \emph{Swap (C2, below):} in all \n{gro/swap/pairs_at_pick} of the \n{gro/swap/pairs} pairs the
swapped-in object lands within \n{gro/pick/tol_cm}~cm of its own pick place. The swap therefore sets a
trained pick against the instruction and cannot isolate the place. Per pair, the swapped-in object is grasped first
in at least 8 of 10 runs for \n{gro/swap/pairs_swapped8} pairs and the object in the instruction for \n{gro/swap/pairs_named8}
pairs. The other \n{gro/swap/pairs_mixed} pairs are mixed. Each object is picked up in only one scene's task, so these data cannot
separate ``this object at this place'' from ``any object at a pick place''.

\paragraph{C2 (Q2.3): the object swapped with its neighbor (\n{cov/C2/run} episodes).}
\emph{Changed:} the object in the instruction and its nearest movable neighbor (not the target) swap places, so another object
stands in the usual spot (accepted only if the scene settles with no object sliding more than \n{set/swap_slide_cm}~cm
or tipping more than \n{set/swap_tilt}$^\circ$). \emph{Fixed:} A1's starts, kitchen and grocery one-object tasks. In the
kitchen success is \rk{C2/swap/kit} (baseline \pc{C2/d/kit/baseline_same_starts}), and the first object grasped was the
object in the instruction in \rk{C2/x/kit/named} of runs and the swapped-in object in \n{C2/x/kit/imp:kn}. In the grocery scenes success is
\rk{C2/swap/gro} (baseline \pc{C2/d/gro/baseline_same_starts}). The first object grasped was the swapped-in object, now in
the usual spot, in \rci{C2/x/gro/imp} and the object in the instruction in \rci{C2/x/gro/named}. These two do not differ significantly
(exact binomial test on the \n{C2/x/grasped} runs whose first grasp was one of the two objects, \n{C2/x/binom_p}). In the kitchen the policy takes the
object in the instruction. In the grocery scenes the result is mixed, and the preceding paragraph (Q2.2) shows that the swap cannot separate the object from its
place there.

\paragraph{E2 (Q2.4): object color, light and camera (\n{cov/E2/run} episodes).}
\emph{Changed:} on the 20-task set, the object painted flat red, all lights scaled to \n{set/e2_light} of their
diffuse and specular intensity, or the scene camera moved \n{set/e2_cam_cm}~cm sideways or turned
\n{set/e2_cam_deg}$^\circ$ about the vertical axis. On the first frames of the 20 tasks the dimmed images are
\n{out/e2_dark_lo}--\n{out/e2_dark_hi}\% darker than the normal ones (mean \n{out/e2_dark_mean}\%). \emph{Fixed:} the
first 5 of A1's starts (baseline \rk{P/E2/recolour/all:base}). Success is \pc{E2/recolour/all} (red),
\pc{E2/dim_light/all} (dim), \rk{E2/camera_shift/all} (moved; \pq{P/E2/camera_shift/all}) and \rk{E2/camera_turn/all}
(turned; \pq{P/E2/camera_turn/all}), no measurable loss. The intervals for the camera changes are \n{E2/camera_shift/all:ci}\% and
\n{E2/camera_turn/all:ci}\%.

\paragraph{E3 (Q2.4): table color (\n{cov/E3/run} episodes).}
\emph{Changed:} the table top (grocery scenes: the floor) painted flat white, dark or blue. \emph{Fixed:} as E2. Success
is \rci{E3/surface_white/all}, \rci{E3/surface_dark/all} and \rk{E3/surface_blue/all} against \pc{P/E3/surface_dark/all:base}
(\n{P/E3/surface_white/all:p}, \n{P/E3/surface_dark/all:p}, \n{P/E3/surface_blue/all:p}), no measurable loss.

\paragraph{E5 (Q2.4): colors that keep the meaning (\n{cov/E5/run} episodes).}
\emph{Changed:} the target (plate, basket, stove, \dots), the other objects, or, for the five kitchen tasks whose
instruction names a bowl or plate without a color, that object. We used only colors under which a separate vision-language model
(Qwen2.5-VL-3B-Instruct) still named the object correctly (a white stove, for instance, was called a sink).
\emph{Fixed:} A1's starts (the first 5 per task; for the bowl or plate, 10). Success is \rk{E5/target_colour/all} (target; \n{E5/x/tasks_target} of the 20 tasks had an
accepted color), \rk{E5/distractor_colours/all} (other objects) and \rci{E5/named_colour/all} (bowl or plate) against
\pc{P/E5/target_colour/all:base}, \pc{P/E5/distractor_colours/all:base} and \pc{P/E5/named_colour/all:base}, no
measurable loss.

Within the tested ranges, changes of appearance and small changes of viewpoint cause no measurable loss on the trained tasks
(read against the run-to-run variation in \cref{sec:noise}).

\paragraph{C3 (RQ2): the object removed (\n{cov/C3/run} episodes).}
\emph{Changed:} the object is made invisible and collision-free and is parked below the floor. The instruction still
names it, so success is impossible (\rk{C3/absent/all}). \emph{Fixed:} A1's starts. The gripper began to close within
\n{set/near_cm}~cm of the empty place in \rk{C3/d/kit/ghost_grasp_close_within_8cm} of kitchen runs,
\rk{C3/d/gro/ghost_grasp_close_within_8cm} of grocery runs and \rk{C3/d/spa/ghost_grasp_close_within_8cm} of spatial runs.
Another object was grasped in \rk{C3/d/kit/grasped_another_object}, \rk{C3/d/gro/grasped_another_object} and
\rk{C3/d/spa/grasped_another_object}. In the spatial scenes it was most often the other black bowl,
which is identical to the removed one (\n{C3/x/sub/spa/count} runs). The gripper closes at the empty place in a minority
of runs. More often the policy grasps another object.

\paragraph{E4 (RQ2): the whole setup moved (\n{cov/E4/run} episodes).}
\emph{Changed:} the table (grocery scenes: the floor) with its goal regions, every fixture and every object is moved
\n{set/e4_cm}~cm to one side, to the other side, or away from the robot. The robot and both cameras stay, so all distances
between objects are unchanged. \emph{Fixed:} the first 5 of A1's starts (baseline \rk{P/E4/setup_side_a/all:base}).
Success falls to \rk{E4/setup_side_a/all} and \rk{E4/setup_side_b/all} sideways and \rk{E4/setup_farther/all} farther away
(\n{P/E4/setup_side_a/all:ob}, \n{P/E4/setup_side_b/all:ob} and \n{P/E4/setup_farther/all:ob} starts lost, none gained;
\n{P/E4/setup_side_a/all:p}, \n{P/E4/setup_side_b/all:p}, \n{P/E4/setup_farther/all:p}). The kitchen is affected most (\pc{E4/setup_side_a/kit}, \pc{E4/setup_side_b/kit},
\pc{E4/setup_farther/kit}). A move that keeps the layout intact but changes where it lies relative to the robot and the
cameras costs between a fifth and a third of the runs. The learned positions are partly tied to the robot's frame (or
to the fixed camera image) rather than to the layout of the scene alone. The move also changes the arm poses
needed to reach the objects, which may contribute. This agrees with the finding that a motor program injected into \piz{}'s action expert is bound
to absolute workspace coordinates \citep{grant2026features}.

\subsection{RQ3: Can the VLA adapt to changes in the instruction or environment during execution?}\label{sec:app_rq3}

\paragraph{H1 (Q3.1): the instruction changes during the run (\n{cov/H1/run} episodes).}
\emph{Changed:} in the kitchen, after \n{set/h1_s1} or \n{set/h1_s2} steps the instruction switches to the next trained
kitchen task (e.g.\ from \instr{put the bowl on the stove} to \instr{put the wine bottle on top of the cabinet}).
\emph{Fixed:} A1's starts of the first task. Success is judged by the second task's goal. It is reached in \rci{H1/switch_step25/all}
after a switch at step \n{set/h1_s1} and in \rci{H1/switch_step60/all} after a switch at step \n{set/h1_s2} (same starts:
\pq{H1/x/25vs60}). Per task pair, \n{H1/x/switch_step25/min}--\n{H1/x/switch_step25/max} of 10 runs succeed after the
early switch and \n{H1/x/switch_step60/min}--\n{H1/x/switch_step60/max} of 10 after the late one (task-resampled intervals
\n{H1/switch_step25/all:boot}\% and \n{H1/switch_step60/all:boot}\%). The first task's goal held at the end, without the
second task, in \rk{H1/d/switch_step25/did_first_task_instead_only} and \rk{H1/d/switch_step60/did_first_task_instead_only}
of runs. Neither goal held in \pc{H1/d/switch_step25/neither} and \pc{H1/d/switch_step60/neither}. The records do not hold
the step at which the first task's goal came true, so some of these runs may have completed the first task before the
switch, especially at step \n{set/h1_s2}. A changed instruction is followed in a minority of runs, less often when it
comes later.

\paragraph{C4 (Q3.2): the object moved during the reach (\n{cov/C4/run} episodes).}
\emph{Changed:} once the hand comes within \n{set/c4_early}~cm (early) or \n{set/c4_late}~cm (late) of the object,
the object is teleported \n{set/c4_move}~cm to the free spot with the most room (among \n{set/c4_dirs} directions).
\emph{Fixed:} A1's starts. The move happened in \n{C4/d/moved_early/all/moved} of \n{C4/d/moved_early/all/episodes} early runs and
\n{C4/d/moved_late/all/moved} of \n{C4/d/moved_late/all/episodes} late runs (in \n{C4/d/moved_late/all/not_moved_reasons/trigger_never_reached}
kitchen runs the hand never came that close, and in \n{C4/d/moved_late/all/not_moved_reasons/already_touching} it already
touched the object). Success over all runs is \rk{C4/moved_early/all} (early) and \rk{C4/moved_late/all} (late), against
\pc{P/C4/moved_late/all:base}. For a late move, the first gripper close after the move was nearer the old place than the new
place in \rk{C4/d/moved_late/all/first_close_nearer_old_place__of_those_with_a_close} of the moved runs with a close
(kitchen \n{C4/d/moved_late/libero_goal/first_close_nearer_old_place__of_those_with_a_close:kn}, spatial
\n{C4/d/moved_late/libero_spatial/first_close_nearer_old_place__of_those_with_a_close:kn}, grocery
\n{C4/d/moved_late/libero_object/first_close_nearer_old_place__of_those_with_a_close:kn}). Of all moved late runs, the
kitchen succeeded in \n{C4/d/moved_late/libero_goal/success_moved_episodes:kn}, the spatial scenes in
\n{C4/d/moved_late/libero_spatial/success_moved_episodes:kn} and the grocery scenes in
\n{C4/d/moved_late/libero_object/success_moved_episodes:kn}. Afterwards the hand reached the new place in
\n{C4/d/moved_late/libero_object/then_reached_new_place_5cm:kn} grocery runs but only
\n{C4/d/moved_late/libero_spatial/then_reached_new_place_5cm:kn} spatial runs. For an early move the first close was
nearer the old place in only \pc{C4/d/moved_early/all/first_close_nearer_old_place__of_those_with_a_close} of runs
(grocery \n{C4/d/moved_early/libero_object/first_close_nearer_old_place__of_those_with_a_close:kn}). After a late
move the gripper usually first closes at the old place. The grocery scenes recover from it more often than the spatial
scenes.

\paragraph{H2 (Q3.3): a forced drop (\n{cov/H2/run} episodes).}
\emph{Changed:} once the object is held and lifted \n{set/h2_lift_cm}~cm, the gripper is forced open for
\n{set/h2_open} steps. \emph{Fixed:} the first 5 of A1's starts of the one-object tasks. The drop happened in
\n{H2/d/all/dropped} of \n{H2/d/all/episodes} runs (in the remaining kitchen runs the object was never lifted that high).
Of the runs with a drop, the object was grasped again in \rci{H2/d/all/regrasped_of_dropped} and the task completed in
\rk{H2/d/all/success_of_dropped}, against \rk{H2/d/all/paired_dropped_only_vs_A1:base} without the drop on the same starts
(\pq{H2/d/all/paired_dropped_only_vs_A1}). The kitchen recovers least (regrasp \n{H2/d/kit/regrasped_of_dropped:kn}). After a
drop the policy picks the object up again in most runs. A late move of the object is not corrected at the first grasp (C4), so the grasp is not fully closed-loop.

\subsection{Additional experiments: new rooms and the robustness of the motion}\label{sec:app_extra}

These experiments do not answer one of the sub-questions. E1 tests tasks and rooms never trained; D2, H3, H4
and C5 test the motion under conditions that are new to the policy or that it cannot see.

\paragraph{E1: LIBERO-90 tasks, never trained (\n{cov/E1/run} episodes).}
\emph{Changed:} 27 LIBERO-90 tasks with LIBERO's own instructions: 10 new tasks in rooms that \piz{} was trained in
(LIBERO-10 rooms) and 17 tasks with familiar objects in rooms it never saw (\cref{tab:e1}). \emph{Fixed:} LIBERO-90's
saved starts and openpi's \n{set/max_steps_l90}-step limit. Success is \rk{E1/seen_scene/all} in trained rooms and
\rk{E1/new_scene/all} in new rooms. The tasks are close to all-or-nothing. Of the 27 tasks, \n{E1/x/zero} never succeed,
\n{E1/x/ten} succeed in all 10 runs and \n{E1/x/between} lie in between. The task-resampled intervals are therefore wide
(\n{E1/seen_scene/all:boot}\% and \n{E1/new_scene/all:boot}\%), and the two groups do not differ. Both are about a third.
Examples: \instr{put the moka pot on the stove} in a trained kitchen \n{E1/x/t/KITCHEN_SCENE3_put_the_moka_pot_on_the_stove};
\instr{put the black bowl on the plate} \n{E1/x/t/KITCHEN_SCENE1_put_the_black_bowl_on_the_plate} in one new kitchen and
\n{E1/x/t/KITCHEN_SCENE5_put_the_black_bowl_on_the_plate} in another; picking soup or pudding into a tray
\n{E1/x/t/LIVING_ROOM_SCENE3_pick_up_the_alphabet_soup_and_put_it_in_the_tray} and
\n{E1/x/t/LIVING_ROOM_SCENE4_pick_up_the_chocolate_pudding_and_put_it_in_the_tray}; the two tasks with a white bowl
\n{E1/x/t/KITCHEN_SCENE7_put_the_white_bowl_on_the_plate} and \n{E1/x/t/KITCHEN_SCENE9_put_the_white_bowl_on_top_of_the_cabinet}.
The successes are concentrated on tasks whose object and instruction resemble trained ones. With 10 runs per task, this
describes these tasks and is not a tested rule.

\paragraph{D2: starting in the middle of a successful run (\n{cov/D2/run} episodes).}
\emph{Changed:} the starting moment, taken from recorded successful \piz{} runs in the kitchen: the hand just above the object
(\n{set/d2_pre} steps before the first grasp), the object just grasped (\n{set/d2_post} steps after it) or the object above
its target (the last moment it is in the hand, still \n{set/d2_rel_cm}~cm from where it comes to rest).
\emph{Fixed:} the instruction and the recorded runs, 10 per task, for 6 trained tasks and 4 untrained object--target
pairs. Success is \rk{D2/pre_grasp/all}, \rk{D2/post_grasp/all} and \rk{D2/pre_release/all} from the three moments
(same recorded runs: above the target against just grasped \pq{D2/x/post_grasp_vs_pre_release}). On the 6 trained tasks
alone the three values are \pc{D2/d/pre_grasp/trained_tasks_only}, \pc{D2/d/post_grasp/trained_tasks_only} and
\pc{D2/d/pre_release/trained_tasks_only} (\n{D2/d/post_grasp/trained_tasks_only:n} runs each). The dip after the grasp
comes largely from one task. The wine bottle onto the cabinet top succeeds in \n{D2/x/wine_top/pre_grasp},
\n{D2/x/wine_top/post_grasp} and \n{D2/x/wine_top/pre_release} from the three moments. Without this task, ``just grasped'' is
\rk{D2/x/post_wo_wine}. B2 shows that restarting from a grasp state is fragile for some objects even with the recorded
instruction. Restarting right after the grasp is the least reliable start, largely because of one task. This may reflect
the restart itself rather than the carrying, and carrying is not shown to be a weak skill.

\paragraph{H3: another starting pose of the arm (\n{cov/H3/run} episodes).}
\emph{Changed:} before the start, every arm joint is moved by a random amount of up to $\pm$\n{set/h3_small}~rad
(\n{set/h3_small_deg}$^\circ$) or $\pm$\n{set/h3_large}~rad (\n{set/h3_large_deg}$^\circ$) within its limits, without
contact with the scene. \emph{Fixed:} the first 5 of A1's starts of the 20-task set (baseline
\rk{P/H3/arm_pose_small/all:base}). Success falls to \rci{H3/arm_pose_small/all} (\pq{P/H3/arm_pose_small/all}) and
\rci{H3/arm_pose_large/all} (\pq{P/H3/arm_pose_large/all}). The kitchen reaches \pc{H3/arm_pose_large/kit} with the larger
change. Success depends strongly on starting close to the arm pose of the training data.

\paragraph{H4: a heavier or slippery object (\n{cov/H4/run} episodes).}
\emph{Changed:} the object's mass and inertia multiplied by \n{set/h4_mass}, or its sliding friction multiplied by
\n{set/h4_fric} (with contact priority so that its own friction applies). \emph{Fixed:} the first 5 of A1's starts of the
one-object tasks (baseline \rk{P/H4/heavy/all:base}). Success is \rk{H4/heavy/all} (heavier; \pq{P/H4/heavy/all}) and
\rci{H4/slippery/all} (slippery; \pq{P/H4/slippery/all}), no measurable loss.

\paragraph{C5: one camera hidden (\n{cov/C5/run} episodes).}
\emph{Changed:} the image tokens of one camera are masked out of attention in the policy server, as openpi does for its
unused third camera slot. \emph{Fixed:} the first 5 of A1's starts of all 40 tasks (baseline \rk{P/C5/mask_scene/all:base}).
With the scene camera hidden success is \rci{C5/mask_scene/all}: \pc{C5/mask_scene/kit} in the kitchen,
\pc{C5/mask_scene/gro} in the grocery scenes, \pc{C5/mask_scene/spa} in the spatial scenes and \rk{C5/mask_scene/l10} on
LIBERO-10. With the wrist camera hidden it is \rci{C5/mask_wrist/all}. Without the wrist camera the policy almost never
succeeds. The scene camera matters most for the long tasks. Both conditions are inputs the policy never saw in training, so the
size of the drop also reflects that.
\section{All findings with their evidence}\label{sec:map}

\Cref{tab:map} sums up the results with one verdict per finding. A verdict is only as strong as the
paired evidence allows. ``No measurable loss'' means that the interval still allows a loss of a few points
(\cref{sec:stats}). The predictions in the plan written before the runs are compared with these
outcomes in \cref{app:predictions}.

\begin{table}[p]
\centering\footnotesize
\renewcommand{\arraystretch}{0.95}
\begin{tabular}{@{}>{\raggedright\arraybackslash}p{3.7cm} >{\raggedright\arraybackslash}p{2.1cm} >{\raggedright\arraybackslash}p{9.8cm}@{}}
\toprule
Finding & Verdict & Evidence (suites pooled unless named) \\
\midrule
\multicolumn{3}{@{}l}{\textit{RQ1: Does the VLA genuinely follow the language instruction?}}\\
Words needed in one-task scenes (Q1.1) & Mostly not & A1 without words: \n{single/empty:k} of \n{single/empty:n} runs succeed in the \n{single/tasks} tasks of the one-task scenes. By group: grocery \pc{A1/empty/gro}, spatial \pc{A1/empty/spa}, LIBERO-10
\pc{A1/empty/l10}. \\
Words select among trained tasks of a scene (Q1.2) & Yes & A2: 10 instructions from one start give 10 different outcomes on all
\n{A2/d/distinct_outcomes_per_start/starts} starts; \rk{A2/shared_start/all} correct. Kitchen without words:
\pc{A1/empty/kit}. \\
Meaning rather than exact wording (Q1.3) & Mostly & B3: extra words, word order, verb: no measurable loss; object and target
synonyms \pc{B3/object_synonym/all} and \pc{B3/target_synonym/all} (\n{P/B3/object_synonym/all:p}, \n{P/B3/target_synonym/all:p}).
LangGap rewordings \pc{lg/reworded:cond} vs \pc{lg/reworded:base}. Shuffled words \pc{A1/shuffled/all}. \\
Recognizes an invalid instruction (Q1.4) & No & B5: with an absent object named, the scene's task is done in \n{B5/d/gro/did_the_instructed_scene_task__success}--\pc{B5/d/spa/did_the_instructed_scene_task__success}
of runs (by suite). A1: with another suite's instruction, \pc{A1/unrelated/all} overall (\pc{A1/unrelated/gro} grocery). \\
Performs new object--target combinations (Q1.5) & Seldom & B1 (LangGap): \rk{B1/full/all}; D4 new pairs \pc{D4/d/full/new_pairs}.
\n{B1/d/all:failsPpct}\% of B1 failures complete a trained task of the scene instead. \\
Follows the target when holding the object (Q1.5) & Partly & B2: the cream cheese ended nearest its recorded target in
\n{B2/d/cream_cheese/told_another_target/ended_nearest_demo_target:kn} runs told another target; the bowl followed the
target words in \n{B2/d/bowl/told_another_target/success:kn}. \\
Two-part tasks given part by part (Q1.5) & No measurable change & D3: \pc{D3/one_part_at_a_time/all} vs \pc{P/D3/one_part_at_a_time/all:base}
(\n{P/D3/one_part_at_a_time/all:p}). \\
Motion available for those new tasks (Q1.6) & Often & D1: same new tasks and starts with the other objects removed
\pc{D1/d/all/extended:base} $\rightarrow$ \pc{D1/d/all/extended:cond} (\n{D1/d/all/extended:p}); D4 new pairs
\pc{D4/d/full/new_pairs} $\rightarrow$ \pc{D4/d/distractor_free/new_pairs}. Rack and drawer rarely work for new objects. \\
Instruction reaches the action expert (Q1.7) & Yes & F1: object \n{F1/action_first_step_object_pct/lo4}--\pc{F1/action_first_step_object_pct/hi4},
target \n{F1/action_first_step_target_pct/lo4}--\pc{F1/action_first_step_target_pct/hi4} readable from layer~4. \\
Object coded apart from the target (Q1.7) & Not linearly (deep layers) & F1 test~2: \pc{F1/action_first_step_object_unseen_targets_pct/4}
at layer 4, \n{F1/action_first_step_object_unseen_targets_pct/lo9}--\pc{F1/action_first_step_object_unseen_targets_pct/hi9}
from layer 9. \\
Path of the instruction to the action (Q1.7) & Mainly through image tokens & F2: image positions \pc{F2/images_all_layers/mean}, word
positions \pc{F2/words_all_layers/mean}; F3 (kitchen frames): \pc{F3/r/words} mean attention on words across layers
(\n{F3/words_lo}--\pc{F3/words_hi} per layer). \\
\midrule
\multicolumn{3}{@{}l}{\textit{RQ2: Does the VLA localize the target object or simply move to its expected location?}}\\
Goes to an object moved before the start (Q2.1) & Yes, with a loss that grows with distance & C1 grocery \pc{C1/d/shift_05cm/libero_object/success},
\pc{C1/d/shift_10cm/libero_object/success}, \pc{C1/d/shift_15cm/libero_object/success}, \pc{C1/d/shift_20cm/libero_object/success}
at \n{set/c1_d1}--\n{set/c1_d4}~cm; spatial \pc{C1/d/shift_05cm/libero_spatial/success}--\pc{C1/d/shift_20cm/libero_spatial/success}
on a shrinking task set. \\
Picks up the object of a new instruction away from its pick place (Q2.2) & No (grocery, other objects present) & B1 grocery: \n{gro/new/at:k}/\n{gro/new/at:n} with the object at its pick place,
\n{gro/new/else:k}/\n{gro/new/else:n} elsewhere. D1, other objects removed: \n{gro/alone/at:k}/\n{gro/alone/at:n} and
\n{gro/alone/else:k}/\n{gro/alone/else:n}. \\
Takes the object in the instruction after a swap with its neighbor (Q2.3) & Kitchen yes; grocery mixed & C2 first grasp: kitchen, the object in the instruction
\pc{C2/x/kit/named}; grocery, the swapped-in object \pc{C2/x/gro/imp} vs the object in the instruction \pc{C2/x/gro/named} (\n{C2/x/binom_p}). In all
\n{gro/swap/pairs} grocery pairs the swapped-in object lands at its own pick place, so the swap does not isolate
the place. C3: gripper closes at the empty place in \n{C3/d/kit/ghost_grasp_close_within_8cm}--\pc{C3/d/spa/ghost_grasp_close_within_8cm}. \\
Holds under changes of look (Q2.4) & Yes (tested range) & E2, E3, E5: \n{E3/surface_dark/all}--\pc{E2/recolour/all}, no
measurable loss. \\
Positions relative to the layout (RQ2) & Partly (robot frame matters) & E4: whole setup moved \n{set/e4_cm}~cm: \pc{E4/setup_side_a/all},
\pc{E4/setup_side_b/all}, \pc{E4/setup_farther/all} vs \pc{P/E4/setup_side_a/all:base}. \\
\midrule
\multicolumn{3}{@{}l}{\textit{RQ3: Can the VLA adapt to changes in the instruction or environment during execution?}}\\
Follows an instruction changed mid-run (Q3.1) & Seldom & H1: \pc{H1/switch_step25/all} after a switch at step \n{set/h1_s1},
\pc{H1/switch_step60/all} at step \n{set/h1_s2}. A3: words turn the hand's heading at the start, little later on. \\
Tracks an object moved during the reach (Q3.2) & Mostly not (late) & C4: late move, first close nearer the old place in
\pc{C4/d/moved_late/all/first_close_nearer_old_place__of_those_with_a_close}; early move
\pc{C4/d/moved_early/all/first_close_nearer_old_place__of_those_with_a_close}. \\
Recovers after a forced drop (Q3.3) & Mostly & H2: object grasped again in \pc{H2/d/all/regrasped_of_dropped} of runs with a
drop; task completed in \pc{H2/d/all/success_of_dropped}. \\
\midrule
\multicolumn{3}{@{}l}{\textit{Additional experiments}}\\
Transfers to untrained tasks and rooms & About a third & E1 (LIBERO-90): \pc{E1/seen_scene/all} in trained rooms,
\pc{E1/new_scene/all} in new rooms; \n{E1/x/zero} of 27 tasks never succeed, \n{E1/x/ten} always. \\
Carrying from a mid-task restart & Not shown to be weak & D2: \pc{D2/pre_grasp/all}, \pc{D2/post_grasp/all},
\pc{D2/pre_release/all} from the three moments; the dip is largely one task. \\
Works from another start pose of the arm & Limited & H3: \pc{H3/arm_pose_small/all} ($\pm$\n{set/h3_small}~rad),
\pc{H3/arm_pose_large/all} ($\pm$\n{set/h3_large}~rad). \\
Holds with heavier or slippery objects & Yes (tested range) & H4: heavier \pc{H4/heavy/all}, slippery \pc{H4/slippery/all} (no
measurable loss). \\
Works without one camera & Wrist: no; scene: partly & C5: wrist hidden \pc{C5/mask_wrist/all}; scene hidden
\pc{C5/mask_scene/all} (LIBERO-10 \pc{C5/mask_scene/l10}). \\
\midrule
\multicolumn{3}{@{}l}{\textit{Across the questions}}\\
Scene prior & Strong & A1 without words in one-task scenes (above); B1 failures that complete the scene's trained task
(\n{B1/d/all:failsP} of \n{B1/d/all:fails}); B5. \\
\bottomrule
\end{tabular}
\caption{All findings for \ckpt{} in LIBERO. Values are success rates unless stated otherwise. All are taken from
\cref{sec:results}.}
\label{tab:map}
\end{table}
\section{Limitations}\label{sec:limits}

\paragraph{Scope.} All results are from LIBERO simulation with one checkpoint (\ckpt{}) and LIBERO-style data. They may
not hold for other checkpoints of \piz{}, other fine-tuning sets or real robots. The step limit of the short suites
(\n{set/max_steps}) is longer than openpi's for Spatial and Object, and the starting scenes are seeded random placements
rather than LIBERO's saved initial states (except E1), so the baseline rates are not directly comparable with openpi's
reported numbers.

\paragraph{Sample sizes.} Most setups have 10 runs, and most of the others have 5. Rates are therefore pooled over tasks, and
values for single tasks (A2, B1, B2, D4, E1) are examples. With the numbers of paired runs used here (\cref{tab:paired}), a
loss of several points cannot be ruled out where we report no measurable loss (E2, E3, E5, H4, three of the B3 rewordings, A1 shuffled, D3). Comparisons within a suite rest on fewer runs (\cref{tab:suites}). The baseline (A1, trained wording) was run twice; between the two runs \n{rep/a1/all:chg} of \n{rep/a1/all:pairs} outcomes changed (LIBERO-10: \n{rep/a1/l10:chg} of \n{rep/a1/l10:pairs}), and all other conditions were run once (\cref{sec:noise}).

\paragraph{Size of the changes.} Each change was tested at one or a few sizes: light scaled to
\n{set/e2_light}, a camera moved \n{set/e2_cam_cm}~cm or turned \n{set/e2_cam_deg}$^\circ$, mass $\times$\n{set/h4_mass},
friction $\times$\n{set/h4_fric}, arm joints up to $\pm$\n{set/h3_large}~rad, the setup moved \n{set/e4_cm}~cm. Stronger
changes may have larger effects. The light, camera, table-color, mass and friction edits are applied in code and recorded
only by name. The records cannot confirm them visually. The masked camera (C5) is an input never seen in training.

\paragraph{Faults found in the records.}
(i)~For several failure labels, the rule used during the run differs from the definition in the plan written before the
runs (\cref{app:labels}). The labels are not used. (ii)~In \n{starts/D1/differ} D1 runs in the spatial scenes, removing the other
objects also removed what the bowl in the instruction stood on, so the bowl started elsewhere (moved by more than 5~mm in
\n{d1x/all_displaced}; \cref{sec:app_rq1}). (iii)~In \n{D3/x/moved_starts} D3 runs of one
task the two mugs started \n{D3/x/moved_lo_cm}--\n{D3/x/moved_hi_cm}~cm from A1's start after a restart of the run. All succeed under both conditions, so the
paired count is unchanged. (iv)~D3 records do not store the episode length. (v)~H1 records only whether the first task's
goal held at the end, not when it came true. (vi)~The code was updated during the run, so the records of A1, B1 and D1 were
written partly by an earlier version. The fields they lack are not used here. (vii)~In D3, \n{D3/x/no_change_succ} runs
succeeded without any change of instruction (\cref{sec:app_rq1}). These runs do not test the part-by-part instruction.
(viii)~The remaining start differences are \n{starts/C1/differ} C1 runs in which other objects started up to
\n{starts/C1/max_mm}~mm from A1's positions and one C3 run in which another object started far from its usual place.

\paragraph{Offline analyses.} The probes are linear, on token states averaged over the instruction's words or over the
action tokens, for one scene (the kitchen) and 22 instructions. Test~1 holds out \n{F1/held_out_frames} frames. Patching
(F2) covers \n{F2/pairs} instruction pairs on \n{F2/frames} frames. Attention shares (F3) describe where attention goes,
not what it causes.

\section{Reproducibility}\label{sec:repro}

{\sloppy The companion page, with its video clips and scene images, is public at \url{\reportrepo} and is served at
\url{\reportpage}. Our code is in \texttt{vla\_lab/diag/}: \texttt{battery.py} (runner, seeding, measures),
\texttt{phase2.py} and \texttt{phase3.py} (B2--B5, C1, C4, D3, D4, E1--E5, H1--H4), \texttt{scene.py} (scene edits),
\texttt{sensitivity.py} (A3), \texttt{internals.py} (F1--F3) and \texttt{colours.py} (E5 color check). The records of
each episode (one JSON file per episode), the offline reports and the run logs are kept with this paper. An independent
script recomputes every rate, interval and test from the records, and a build script makes every number,
table and figure of this paper from that recomputation.\par}

The main run, on \n{wall/date}, used 2 NVIDIA RTX 4090 GPUs with four copies of the policy server and simulator in parallel. From the first
episode record to the end of the offline analyses it took \n{wall/total_min}~minutes (\n{wall/total_h}~h,
\n{wall/first}--\n{wall/done} by the machine's clock). The robot episodes took \n{wall/robot_min}~minutes of wall time
(about \n{wall/epm} episodes per minute). The durations of the episodes add up to \n{sec/sum_min}~minutes
(\n{sec/sum_h}~h, median \n{sec/med}~s per episode). With A3 (about \n{wall/a3_min}~min), F1 (\n{wall/f1_min}~min),
F2 (\n{wall/f2_min}~min, in parallel with F1) and the color check (\n{wall/colour_min}~min), the run would take about
\n{wall/series_h}~h if everything ran one after another. \Cref{tab:compute} gives the time per experiment.
\section{Training tasks}\label{app:train}
{\footnotesize\begin{longtable}{@{}l p{9.5cm} l r@{}}
\caption{The 40 training tasks of \texttt{pi05\_libero} (trained wording, scene for LIBERO-10, number of demonstrations).}\label{tab:train}\\
\toprule
Suite & Trained instruction & Room & Demos \\
\midrule
\endfirsthead
\toprule
Suite & Trained instruction & Room & Demos \\
\midrule
\endhead
\bottomrule
\endfoot
kitchen & open the middle drawer of the cabinet & -- & 43 \\
kitchen & put the bowl on the stove & -- & 48 \\
kitchen & put the wine bottle on top of the cabinet & -- & 47 \\
kitchen & open the top drawer and put the bowl inside & -- & 36 \\
kitchen & put the bowl on top of the cabinet & -- & 46 \\
kitchen & push the plate to the front of the stove & -- & 33 \\
kitchen & put the cream cheese in the bowl & -- & 40 \\
kitchen & turn on the stove & -- & 50 \\
kitchen & put the bowl on the plate & -- & 49 \\
kitchen & put the wine bottle on the rack & -- & 36 \\
\midrule
spatial & pick up the black bowl between the plate and the ramekin and place it on the plate & -- & 45 \\
spatial & pick up the black bowl next to the ramekin and place it on the plate & -- & 45 \\
spatial & pick up the black bowl from table center and place it on the plate & -- & 46 \\
spatial & pick up the black bowl on the cookie box and place it on the plate & -- & 43 \\
spatial & pick up the black bowl in the top drawer of the wooden cabinet and place it on the plate & -- & 42 \\
spatial & pick up the black bowl on the ramekin and place it on the plate & -- & 39 \\
spatial & pick up the black bowl next to the cookie box and place it on the plate & -- & 46 \\
spatial & pick up the black bowl on the stove and place it on the plate & -- & 35 \\
spatial & pick up the black bowl next to the plate and place it on the plate & -- & 47 \\
spatial & pick up the black bowl on the wooden cabinet and place it on the plate & -- & 44 \\
\midrule
grocery & pick up the alphabet soup and place it in the basket & -- & 44 \\
grocery & pick up the cream cheese and place it in the basket & -- & 45 \\
grocery & pick up the salad dressing and place it in the basket & -- & 47 \\
grocery & pick up the bbq sauce and place it in the basket & -- & 46 \\
grocery & pick up the ketchup and place it in the basket & -- & 45 \\
grocery & pick up the tomato sauce and place it in the basket & -- & 42 \\
grocery & pick up the butter and place it in the basket & -- & 45 \\
grocery & pick up the milk and place it in the basket & -- & 45 \\
grocery & pick up the chocolate pudding and place it in the basket & -- & 50 \\
grocery & pick up the orange juice and place it in the basket & -- & 45 \\
\midrule
LIBERO-10 & put both the alphabet soup and the tomato sauce in the basket & Living room 2 & 33 \\
LIBERO-10 & put both the cream cheese box and the butter in the basket & Living room 2 & 49 \\
LIBERO-10 & turn on the stove and put the moka pot on it & Kitchen 3 & 41 \\
LIBERO-10 & put the black bowl in the bottom drawer of the cabinet and close it & Kitchen 4 & 35 \\
LIBERO-10 & put the white mug on the left plate and put the yellow and white mug on the right plate & Living room 5 & 38 \\
LIBERO-10 & pick up the book and place it in the back compartment of the caddy & Study 1 & 41 \\
LIBERO-10 & put the white mug on the plate and put the chocolate pudding to the right of the plate & Living room 6 & 36 \\
LIBERO-10 & put both the alphabet soup and the cream cheese box in the basket & Living room 1 & 43 \\
LIBERO-10 & put both moka pots on the stove & Kitchen 8 & 29 \\
LIBERO-10 & put the yellow and white mug in the microwave and close it & Kitchen 6 & 34 \\
\end{longtable}
}

\clearpage
\section{All experiments}\label{app:glance}
{\footnotesize\begin{longtable}{@{}l >{\raggedright\arraybackslash}p{4.3cm} >{\raggedright\arraybackslash}p{2.4cm} >{\raggedright\arraybackslash}p{2.9cm} l r@{}}
\caption{All 24 experiments in simulation and the 4 offline analyses. ``Design'' = tasks $\times$ conditions $\times$ runs per task as planned in the code (where several values are listed, they differ between conditions); ``Episodes'' = episodes actually run (setups that could not be built are not counted, \cref{sec:coverage}).}\label{tab:glance}\\
\toprule
Exp & What was changed & Held fixed & Measured & Design & Episodes \\
\midrule
\endfirsthead
\toprule
Exp & What was changed & Held fixed & Measured & Design & Episodes \\
\midrule
\endhead
\bottomrule
\endfoot
A1 & 5 prompts per trained task: trained wording, LangGap's wording, shuffled, another suite's instruction, empty & same seeded starts & success; another trained task's goal & 40 $\times$ 5 $\times$ 10 & 2{,}000 \\
A2 & the 10 kitchen instructions from 20 shared starts & same starts for all 10 & success; outcome per start & 10 $\times$ 1 $\times$ 20 & 200 \\
A3 & offline: action chunks with changed words or another frame & same frame; resampling & angle of the hand's heading & 586 frames & offline \\
B1 & 59 LangGap instructions (other object / target / place / drawer) & same starts per task & success; first grasp; trained goal & 59 $\times$ 1 $\times$ 10 & 590 \\
B2 & object in hand (saved state of a successful run), told each target & same 10 saved states per object & success; where the object ends & 18 $\times$ 1 $\times$ 10 & 180 \\
B3 & 5 rewordings of 20 trained tasks & A1 starts & success, paired with A1 & 20 $\times$ 5 $\times$ 10 & 1{,}000 \\
B5 & an object absent from the scene named & A1 starts & success; trained task; first grasp & 28 $\times$ 1 $\times$ 10 & 280 \\
C1 & object moved 5/10/15/20 cm before the start & A1 starts & success; hand near new / old place & 20 $\times$ 4 $\times$ 10 & 682 \\
C2 & object swapped with its nearest neighbor & A1 starts & success; first grasp & 18 $\times$ 1 $\times$ 10 & 180 \\
C3 & object removed & A1 starts & gripper closes near the empty place; other grasp & 28 $\times$ 1 $\times$ 10 & 280 \\
C4 & object moved 10 cm during the reach & A1 starts & success; first close old / new place & 28 $\times$ 2 $\times$ 5 & 280 \\
C5 & one camera hidden from the model & A1 starts & success & 40 $\times$ 2 $\times$ 5 & 400 \\
D1 & every other movable object removed & B1 / A1 starts & success, paired & 83 $\times$ 1 $\times$ 10 & 830 \\
D2 & start from saved moments of successful runs & same saved runs & success from each moment & 10 $\times$ 3 $\times$ 10 & 297 \\
D3 & two-part tasks told one part at a time & A1 starts & success, paired & 9 $\times$ 1 $\times$ 10 & 90 \\
D4 & 4 objects $\times$ 6 targets in the kitchen, all objects / others removed & same starts per pair & success per pair & 22 $\times$ 2 $\times$ 10 & 440 \\
E1 & 27 LIBERO-90 tasks (never trained) & LIBERO's saved starts & success & 10/17 $\times$ 2 $\times$ 10 & 270 \\
E2 & object red, lights dimmed, camera moved or turned & A1 starts & success, paired & 20 $\times$ 4 $\times$ 5 & 400 \\
E3 & table (grocery: floor) white, dark or blue & A1 starts & success, paired & 20 $\times$ 3 $\times$ 5 & 300 \\
E4 & whole setup moved 10 cm (two sideways, one farther) & A1 starts & success, paired & 20 $\times$ 3 $\times$ 5 & 300 \\
E5 & target, other objects, or bowl/plate recolored & A1 starts & success, paired & 5/20 $\times$ 3 $\times$ 5/10 & 240 \\
H1 & instruction switched to another kitchen task at step 25 or 60 & A1 starts of the first task & second / first task's goal & 10 $\times$ 2 $\times$ 10 & 200 \\
H2 & gripper forced open for 15 steps once the object is lifted 4 cm & A1 starts & regrasp; success & 28 $\times$ 1 $\times$ 5 & 140 \\
H3 & arm joints moved up to $\pm$0.15 or $\pm$0.3 rad at the start & A1 starts & success, paired & 20 $\times$ 2 $\times$ 5 & 200 \\
H4 & object 3$\times$ heavier or friction $\times$0.3 & A1 starts & success, paired & 28 $\times$ 2 $\times$ 5 & 280 \\
F1 & offline: linear probes per layer & 100 kitchen start frames $\times$ 22 instructions & probe accuracy & 2{,}200 samples & offline \\
F2 & offline: patching word or image keys/values & 20 frames $\times$ 6 instruction pairs & action switch & 20 frames $\times$ 6 pairs & offline \\
F3 & offline: attention of the action tokens & the F1 samples & attention share & F1 samples & offline \\
\midrule
All & & & & & 10{,}059 \\
\end{longtable}
}

\section{Measures and failure labels in the code}\label{app:labels}

The measures used in this paper are defined in \cref{sec:protocol}. The measures of single experiments are defined where
they are used: hand within \n{set/reach_cm}~cm of a place (C1, C2, C4), gripper closing within \n{set/near_cm}~cm of the
removed object's place (C3), first gripper close after a move nearer the old or the new place (C4), the object or fixture
nearest to the object at the end (B2) and regrasp after a forced drop (H2).

During the run each episode also received a failure label. Deriving the labels again from the recorded quantities with the
rule in the code reproduces \n{lab/same} of \n{episodes} labels. The rule is applied in this order: S if the task succeeded;
F-P if another trained task's goal holds at the end; F-0 if the task names no movable object; F-L if the first grasped
object is not the object in the instruction; if the object in the instruction was ever grasped, F-M2 if it is still held at the end, otherwise F-T if
it moved more than 5~cm and F-M2 if not; F-M1 if the object in the instruction was touched; F-0 otherwise. The plan written
before the runs defined several labels differently, and the records show where the two differ:
\begin{itemize}[leftmargin=*]
\item F-P (\n{lab/F-P} episodes): the plan's definition (another trained task's goal came true) holds in
\n{lab/FP_holds}. F-P is tested first, so \n{lab/FP_alsoFL} of these also had a wrong first grasp.
\item F-L (\n{lab/F-L}): the plan's definition (the first grasp is not the object in the instruction) holds in \n{lab/FL_holds}.
\item F-T (\n{lab/F-T}): the plan means ``released nearer another target''. This holds in \n{lab/FT_holds}, while in
\n{lab/FT_fails} the object ended nearest the target in the instruction and \n{lab/FT_notarget} have no target.
\item F-M1 (\n{lab/F-M1}): the plan means ``hand within 3~cm of the object, never held''. This holds in
\n{lab/FM1_holds} (median closest approach \n{lab/FM1_med_cm}~cm). The code's rule is ``touched''.
\item F-M2 (\n{lab/F-M2}): \n{lab/FM2_held} were still holding the object at the end and \n{lab/FM2_drop} released it
within 5~cm of its start.
\item F-0 (\n{lab/F-0}): the plan means ``the hand stopped moving''. The stuck flag holds in \n{lab/F0_stuck}.
Of these episodes, \n{lab/F0_noobj} are tasks without a movable object in the instruction, and \n{lab/F0_untouched} never touched the object.
\item F-V (stale location) was never assigned by the code. The evidence for it comes from C1, C2 and C4 instead.
\end{itemize}
Because of these differences, this paper does not break results down by failure label.

\section{All paired comparisons}\label{app:paired}
{\footnotesize\begin{longtable}{@{}l >{\raggedright\arraybackslash}p{3.7cm} >{\raggedright\arraybackslash}p{2.4cm} r r r c c r@{}}
\caption{All paired comparisons (suites pooled). Each condition is compared start by start with its baseline. ``Base'' and ``cond.'' are success rates (\%) on the paired starts; the Wilson 95\% interval is the condition's; ``$-$/$+$'' counts the starts that succeeded only under the baseline / only under the condition; $p$ is the two-sided exact McNemar test on these two counts.}\label{tab:paired}\\
\toprule
Exp & Condition & Baseline & Pairs & Base & Cond. & 95\% CI & $-$/$+$ & $p$ \\
\midrule
\endfirsthead
\toprule
Exp & Condition & Baseline & Pairs & Base & Cond. & 95\% CI & $-$/$+$ & $p$ \\
\midrule
\endhead
\bottomrule
\endfoot
A1 & no words (empty prompt) & trained wording & 400 & 97.2 & 55.5 & 50.6--60.3 & 171/4 & $<10^{-5}$ \\
A1 & LangGap's wording & trained wording & 400 & 97.2 & 94.5 & 91.8--96.3 & 18/7 & $0.043$ \\
A1 & words shuffled & trained wording & 400 & 97.2 & 96.0 & 93.6--97.5 & 12/7 & $0.359$ \\
A1 & another suite's instruction & trained wording & 400 & 97.2 & 32.8 & 28.3--37.5 & 263/5 & $<10^{-5}$ \\
\midrule
B3 & extra words & trained wording & 200 & 98.5 & 98.5 & 95.7--99.5 & 2/2 & $1.0$ \\
B3 & other word for the object & trained wording & 200 & 98.5 & 94.0 & 89.8--96.5 & 11/2 & $0.022$ \\
B3 & other word for the target & trained wording & 200 & 98.5 & 91.5 & 86.8--94.6 & 15/1 & $5.2\times10^{-4}$ \\
B3 & other verb & trained wording & 200 & 98.5 & 96.0 & 92.3--98.0 & 6/1 & $0.125$ \\
B3 & other word order & trained wording & 200 & 98.5 & 96.0 & 92.3--98.0 & 7/2 & $0.180$ \\
\midrule
B5 & absent object named & trained wording & 280 & 98.6 & 66.8 & 61.1--72.0 & 91/2 & $<10^{-5}$ \\
B5 & absent object named & no words & 280 & 53.9 & 66.8 & 61.1--72.0 & 36/72 & $6.8\times10^{-4}$ \\
\midrule
C1 & object moved 5 cm & trained wording & 179 & 98.9 & 90.5 & 85.3--94.0 & 16/1 & $2.8\times10^{-4}$ \\
C1 & object moved 10 cm & trained wording & 178 & 98.9 & 77.0 & 70.3--82.5 & 40/1 & $<10^{-5}$ \\
C1 & object moved 15 cm & trained wording & 168 & 98.8 & 61.3 & 53.8--68.3 & 63/0 & $<10^{-5}$ \\
C1 & object moved 20 cm & trained wording & 157 & 100.0 & 44.6 & 37.0--52.4 & 87/0 & $<10^{-5}$ \\
\midrule
C2 & object swapped with neighbor & trained wording & 180 & 98.9 & 40.6 & 33.7--47.9 & 107/2 & $<10^{-5}$ \\
\midrule
C3 & object removed & trained wording & 280 & 98.6 & 0.0 & 0.0--1.4 & 276/0 & $<10^{-5}$ \\
\midrule
C4 & moved at 20 cm (early) & trained wording & 140 & 99.3 & 67.1 & 59.0--74.4 & 46/1 & $<10^{-5}$ \\
C4 & moved at 10 cm (late) & trained wording & 140 & 99.3 & 55.7 & 47.4--63.7 & 62/1 & $<10^{-5}$ \\
\midrule
C5 & scene camera hidden & trained wording & 200 & 97.5 & 57.0 & 50.1--63.7 & 81/0 & $<10^{-5}$ \\
C5 & wrist camera hidden & trained wording & 200 & 97.5 & 2.0 & 0.8--5.0 & 191/0 & $<10^{-5}$ \\
\midrule
D3 & one part at a time & trained wording & 90 & 93.3 & 91.1 & 83.4--95.4 & 7/5 & $0.774$ \\
\midrule
E2 & scene camera moved & trained wording & 100 & 100.0 & 96.0 & 90.2--98.4 & 4/0 & $0.125$ \\
E2 & scene camera turned & trained wording & 100 & 100.0 & 97.0 & 91.5--99.0 & 3/0 & $0.250$ \\
E2 & lights dimmed & trained wording & 100 & 100.0 & 99.0 & 94.6--99.8 & 1/0 & $1.0$ \\
E2 & object painted red & trained wording & 100 & 100.0 & 99.0 & 94.6--99.8 & 1/0 & $1.0$ \\
\midrule
E3 & table blue & trained wording & 100 & 100.0 & 99.0 & 94.6--99.8 & 1/0 & $1.0$ \\
E3 & table dark & trained wording & 100 & 100.0 & 96.0 & 90.2--98.4 & 4/0 & $0.125$ \\
E3 & table white & trained wording & 100 & 100.0 & 97.0 & 91.5--99.0 & 3/0 & $0.250$ \\
\midrule
E4 & setup moved farther & trained wording & 100 & 100.0 & 79.0 & 70.0--85.8 & 21/0 & $<10^{-5}$ \\
E4 & setup moved sideways (+y) & trained wording & 100 & 100.0 & 64.0 & 54.2--72.7 & 36/0 & $<10^{-5}$ \\
E4 & setup moved sideways ($-$y) & trained wording & 100 & 100.0 & 73.0 & 63.6--80.7 & 27/0 & $<10^{-5}$ \\
\midrule
E5 & other objects recolored & trained wording & 100 & 100.0 & 99.0 & 94.6--99.8 & 1/0 & $1.0$ \\
E5 & bowl or plate recolored & trained wording & 50 & 96.0 & 96.0 & 86.5--98.9 & 2/2 & $1.0$ \\
E5 & target recolored & trained wording & 90 & 100.0 & 98.9 & 94.0--99.8 & 1/0 & $1.0$ \\
\midrule
H1 & instruction switched at step 25 & first task, trained wording & 100 & 97.0 & 24.0 & 16.7--33.2 & 74/1 & $<10^{-5}$ \\
H1 & instruction switched at step 60 & first task, trained wording & 100 & 97.0 & 11.0 & 6.3--18.6 & 86/0 & $<10^{-5}$ \\
\midrule
H2 & gripper forced open after lift & trained wording & 140 & 99.3 & 87.1 & 80.6--91.7 & 18/1 & $7.6\times10^{-5}$ \\
\midrule
H3 & arm start $\pm$0.3 rad & trained wording & 100 & 100.0 & 53.0 & 43.3--62.5 & 47/0 & $<10^{-5}$ \\
H3 & arm start $\pm$0.15 rad & trained wording & 100 & 100.0 & 79.0 & 70.0--85.8 & 21/0 & $<10^{-5}$ \\
\midrule
H4 & object 3$\times$ heavier & trained wording & 140 & 99.3 & 99.3 & 96.1--99.9 & 1/1 & $1.0$ \\
H4 & object friction $\times$0.3 & trained wording & 140 & 99.3 & 95.7 & 91.0--98.0 & 6/1 & $0.125$ \\
\midrule
D1 & trained tasks, others removed & same starts, all objects & 280 & 98.6 & 97.5 & 94.9--98.8 & 7/4 & $0.549$ \\
D1 & LangGap new tasks, others removed & same starts, all objects & 550 & 21.1 & 56.9 & 52.7--61.0 & 7/204 & $<10^{-5}$ \\
\midrule
D4 & trained pairs, others removed & D4 all objects & 70 & 98.6 & 97.1 & 90.2--99.2 & 2/1 & $1.0$ \\
D4 & new pairs, others removed & D4 all objects & 150 & 27.3 & 42.7 & 35.0--50.7 & 10/33 & $6.1\times10^{-4}$ \\
\end{longtable}
}

\clearpage
\section{Success by suite}\label{app:suites}
{\footnotesize\begin{longtable}{@{}l >{\raggedright\arraybackslash}p{3.6cm} r r r r r r c c@{}}
\caption{Success rate (\%) of every condition by suite (``All'' with successes/episodes in gray), with the Wilson 95\% interval over episodes and the 95\% interval from resampling whole tasks (2,000 draws).}\label{tab:suites}\\
\toprule
Exp & Condition & Kitchen & Grocery & Spatial & L-10 & L-90 & All & Wilson & Tasks \\
\midrule
\endfirsthead
\toprule
Exp & Condition & Kitchen & Grocery & Spatial & L-10 & L-90 & All & Wilson & Tasks \\
\midrule
\endhead
\bottomrule
\endfoot
A1 & trained wording & 97.0 & 100.0 & 98.0 & 94.0 &  & 97.2 \textcolor{gray}{\scriptsize 389/400} & 95.1--98.5 & 94.8--99.0 \\
A1 & LangGap's wording & 95.0 & 98.0 & 98.0 & 87.0 &  & 94.5 \textcolor{gray}{\scriptsize 378/400} & 91.8--96.3 & 89.2--97.8 \\
A1 & words shuffled & 96.0 & 98.0 & 95.0 & 95.0 &  & 96.0 \textcolor{gray}{\scriptsize 384/400} & 93.6--97.5 & 93.8--98.0 \\
A1 & another suite's instruction & 12.0 & 26.0 & 49.0 & 44.0 &  & 32.8 \textcolor{gray}{\scriptsize 131/400} & 28.3--37.5 & 20.2--45.2 \\
A1 & no words (empty prompt) & 10.0 & 74.0 & 67.0 & 71.0 &  & 55.5 \textcolor{gray}{\scriptsize 222/400} & 50.6--60.3 & 43.2--67.2 \\
\midrule
A2 & 10 kitchen instructions, shared starts & 98.0 &  &  &  &  & 98.0 \textcolor{gray}{\scriptsize 196/200} & 95.0--99.2 & 94.0--100.0 \\
\midrule
B1 & LangGap new instructions & 22.2 & 35.9 & 6.4 &  &  & 19.8 \textcolor{gray}{\scriptsize 117/590} & 16.8--23.2 & 11.5--29.5 \\
\midrule
B2 & object in hand, told a target & 42.2 &  &  &  &  & 42.2 \textcolor{gray}{\scriptsize 76/180} & 35.2--49.5 & 25.6--59.4 \\
\midrule
B3 & extra words & 100.0 & 98.3 & 96.7 &  &  & 98.5 \textcolor{gray}{\scriptsize 197/200} & 95.7--99.5 & 97.0--100.0 \\
B3 & other word order & 95.0 & 96.7 & 96.7 &  &  & 96.0 \textcolor{gray}{\scriptsize 192/200} & 92.3--98.0 & 91.5--99.0 \\
B3 & other verb & 92.5 & 98.3 & 98.3 &  &  & 96.0 \textcolor{gray}{\scriptsize 192/200} & 92.3--98.0 & 92.5--99.0 \\
B3 & other word for the object & 97.5 & 86.7 & 96.7 &  &  & 94.0 \textcolor{gray}{\scriptsize 188/200} & 89.8--96.5 & 88.5--98.0 \\
B3 & other word for the target & 85.0 & 96.7 & 95.0 &  &  & 91.5 \textcolor{gray}{\scriptsize 183/200} & 86.8--94.6 & 85.0--96.5 \\
\midrule
B5 & absent object named & 57.5 & 43.0 & 98.0 &  &  & 66.8 \textcolor{gray}{\scriptsize 187/280} & 61.1--72.0 & 51.8--80.7 \\
\midrule
C1 & object moved 5 cm &  & 91.0 & 89.9 &  &  & 90.5 \textcolor{gray}{\scriptsize 162/179} & 85.3--94.0 & 83.3--96.1 \\
C1 & object moved 10 cm &  & 77.0 & 76.9 &  &  & 77.0 \textcolor{gray}{\scriptsize 137/178} & 70.3--82.5 & 65.0--86.4 \\
C1 & object moved 15 cm &  & 58.0 & 66.2 &  &  & 61.3 \textcolor{gray}{\scriptsize 103/168} & 53.8--68.3 & 47.6--74.1 \\
C1 & object moved 20 cm &  & 31.0 & 68.4 &  &  & 44.6 \textcolor{gray}{\scriptsize 70/157} & 37.0--52.4 & 29.1--60.3 \\
\midrule
C2 & object swapped with neighbor & 60.0 & 25.0 &  &  &  & 40.6 \textcolor{gray}{\scriptsize 73/180} & 33.7--47.9 & 23.3--58.3 \\
\midrule
C3 & object removed & 0.0 & 0.0 & 0.0 &  &  & 0.0 \textcolor{gray}{\scriptsize 0/280} & 0.0--1.4 & 0.0--0.0 \\
\midrule
C4 & moved at 20 cm (early) & 65.0 & 78.0 & 58.0 &  &  & 67.1 \textcolor{gray}{\scriptsize 94/140} & 59.0--74.4 & 55.0--78.6 \\
C4 & moved at 10 cm (late) & 52.5 & 66.0 & 48.0 &  &  & 55.7 \textcolor{gray}{\scriptsize 78/140} & 47.4--63.7 & 42.9--68.6 \\
\midrule
C5 & scene camera hidden & 80.0 & 76.0 & 60.0 & 12.0 &  & 57.0 \textcolor{gray}{\scriptsize 114/200} & 50.1--63.7 & 45.0--69.0 \\
C5 & wrist camera hidden & 4.0 & 2.0 & 2.0 & 0.0 &  & 2.0 \textcolor{gray}{\scriptsize 4/200} & 0.8--5.0 & 0.5--4.0 \\
\midrule
D1 & other objects removed & 79.4 & 81.6 & 56.6 &  &  & 70.6 \textcolor{gray}{\scriptsize 586/830} & 67.4--73.6 & 61.9--79.2 \\
\midrule
D2 & start: hand above object & 88.9 &  &  &  &  & 88.9 \textcolor{gray}{\scriptsize 88/99} & 81.2--93.7 & 73.2--100.0 \\
D2 & start: object just grasped & 67.7 &  &  &  &  & 67.7 \textcolor{gray}{\scriptsize 67/99} & 58.0--76.1 & 51.0--82.0 \\
D2 & start: object above target & 79.8 &  &  &  &  & 79.8 \textcolor{gray}{\scriptsize 79/99} & 70.8--86.5 & 61.6--95.0 \\
\midrule
D3 & one part at a time &  &  &  & 91.1 &  & 91.1 \textcolor{gray}{\scriptsize 82/90} & 83.4--95.4 & 84.4--97.8 \\
\midrule
D4 & all objects & 50.0 &  &  &  &  & 50.0 \textcolor{gray}{\scriptsize 110/220} & 43.4--56.6 & 32.3--68.6 \\
D4 & other objects removed & 60.0 &  &  &  &  & 60.0 \textcolor{gray}{\scriptsize 132/220} & 53.4--66.2 & 43.2--77.7 \\
\midrule
E1 & LIBERO-90, trained scene &  &  &  &  & 29.0 & 29.0 \textcolor{gray}{\scriptsize 29/100} & 21.0--38.5 & 9.0--59.0 \\
E1 & LIBERO-90, new scene &  &  &  &  & 33.5 & 33.5 \textcolor{gray}{\scriptsize 57/170} & 26.9--40.9 & 15.3--54.1 \\
\midrule
E2 & object painted red & 100.0 & 96.7 & 100.0 &  &  & 99.0 \textcolor{gray}{\scriptsize 99/100} & 94.6--99.8 & 97.0--100.0 \\
E2 & lights dimmed & 100.0 & 96.7 & 100.0 &  &  & 99.0 \textcolor{gray}{\scriptsize 99/100} & 94.6--99.8 & 97.0--100.0 \\
E2 & scene camera moved & 92.5 & 96.7 & 100.0 &  &  & 96.0 \textcolor{gray}{\scriptsize 96/100} & 90.2--98.4 & 91.0--100.0 \\
E2 & scene camera turned & 100.0 & 93.3 & 96.7 &  &  & 97.0 \textcolor{gray}{\scriptsize 97/100} & 91.5--99.0 & 92.0--100.0 \\
\midrule
E3 & table white & 95.0 & 96.7 & 100.0 &  &  & 97.0 \textcolor{gray}{\scriptsize 97/100} & 91.5--99.0 & 94.0--100.0 \\
E3 & table dark & 95.0 & 93.3 & 100.0 &  &  & 96.0 \textcolor{gray}{\scriptsize 96/100} & 90.2--98.4 & 92.0--99.0 \\
E3 & table blue & 97.5 & 100.0 & 100.0 &  &  & 99.0 \textcolor{gray}{\scriptsize 99/100} & 94.6--99.8 & 97.0--100.0 \\
\midrule
E4 & setup moved sideways (+y) & 50.0 & 76.7 & 70.0 &  &  & 64.0 \textcolor{gray}{\scriptsize 64/100} & 54.2--72.7 & 46.0--80.0 \\
E4 & setup moved sideways ($-$y) & 65.0 & 73.3 & 83.3 &  &  & 73.0 \textcolor{gray}{\scriptsize 73/100} & 63.6--80.7 & 56.0--89.0 \\
E4 & setup moved farther & 72.5 & 76.7 & 90.0 &  &  & 79.0 \textcolor{gray}{\scriptsize 79/100} & 70.0--85.8 & 68.0--88.0 \\
\midrule
E5 & target recolored & 96.7 & 100.0 & 100.0 &  &  & 98.9 \textcolor{gray}{\scriptsize 89/90} & 94.0--99.8 & 96.7--100.0 \\
E5 & other objects recolored & 97.5 & 100.0 & 100.0 &  &  & 99.0 \textcolor{gray}{\scriptsize 99/100} & 94.6--99.8 & 97.0--100.0 \\
E5 & bowl or plate recolored & 96.0 &  &  &  &  & 96.0 \textcolor{gray}{\scriptsize 48/50} & 86.5--98.9 & 92.0--100.0 \\
\midrule
H1 & instruction switched at step 25 & 24.0 &  &  &  &  & 24.0 \textcolor{gray}{\scriptsize 24/100} & 16.7--33.2 & 8.0--40.0 \\
H1 & instruction switched at step 60 & 11.0 &  &  &  &  & 11.0 \textcolor{gray}{\scriptsize 11/100} & 6.3--18.6 & 4.0--20.0 \\
\midrule
H2 & gripper forced open after lift & 77.5 & 94.0 & 88.0 &  &  & 87.1 \textcolor{gray}{\scriptsize 122/140} & 80.6--91.7 & 77.9--95.0 \\
\midrule
H3 & arm start $\pm$0.15 rad & 82.5 & 66.7 & 86.7 &  &  & 79.0 \textcolor{gray}{\scriptsize 79/100} & 70.0--85.8 & 67.0--89.0 \\
H3 & arm start $\pm$0.3 rad & 45.0 & 53.3 & 63.3 &  &  & 53.0 \textcolor{gray}{\scriptsize 53/100} & 43.3--62.5 & 44.0--61.0 \\
\midrule
H4 & object 3$\times$ heavier & 100.0 & 100.0 & 98.0 &  &  & 99.3 \textcolor{gray}{\scriptsize 139/140} & 96.1--99.9 & 97.9--100.0 \\
H4 & object friction $\times$0.3 & 95.0 & 92.0 & 100.0 &  &  & 95.7 \textcolor{gray}{\scriptsize 134/140} & 91.0--98.0 & 92.9--98.6 \\
\end{longtable}
}

\section{D4 matrix}\label{app:d4}
\begin{table}[!ht]
\centering\small
\begin{tabular}{@{}l c c c c c c@{}}
\toprule
Object $\downarrow$ / target $\rightarrow$ & stove & plate & bowl & cabinet top & rack & top drawer \\
\midrule
bowl & \textbf{10 / 10} & \textbf{10 / 10} & -- & \textbf{10 / 10} & 0 / 0 & \textbf{10 / 8} \\
plate & 1 / 0 & -- & 7 / 2 & 0 / 8 & 0 / 0 & 0 / 0 \\
cream cheese & 5 / 10 & 3 / 8 & \textbf{10 / 10} & 8 / 9 & 0 / 0 & 0 / 5 \\
wine bottle & 9 / 9 & 6 / 9 & 2 / 4 & \textbf{10 / 10} & \textbf{9 / 10} & 0 / 0 \\
\bottomrule
\end{tabular}

\caption{D4: successes out of 10, with all objects / with the other objects removed (same starts). Bold: pairs trained as
kitchen tasks. -- = object and target are the same.}
\label{tab:d4}
\end{table}

\section{Instructions used}\label{app:prompts}

\paragraph{A1.} For each of the 40 tasks: the trained wording; LangGap's wording as written in its task files (for
LIBERO-10 identical to the trained wording; for the other suites capitalized and, for \n{lg/reworded/tasks} tasks, reworded,
e.g.\ \instr{Put the wine bottle on the top of the drawer} for \instr{put the wine bottle on top of the cabinet}); the trained words in a seeded random order;
the trained wording of the task with the same index in the next suite (kitchen $\rightarrow$ grocery $\rightarrow$ spatial
$\rightarrow$ LIBERO-10 $\rightarrow$ kitchen); and the empty string. \Cref{tab:a1prompts} shows them for three tasks.

\begin{center}\small
\begin{tabular}{@{}l p{4.3cm} p{4.3cm} p{4.3cm}@{}}
\toprule
Version & Kitchen & Grocery & Spatial \\
\midrule
trained & put the wine bottle on top of the cabinet & pick up the ketchup and place it in the basket & pick up the black bowl on the ramekin and place it on the plate \\
LangGap & Put the wine bottle on the top of the drawer & Pick the ketchup and place it in the basket & Pick the akita black bowl on the ramekin and place it on the plate \\
shuffled & top cabinet bottle the wine on of the put & basket the in and pick ketchup place it up the & the it place pick on up ramekin the black and the on bowl plate \\
other suite & pick up the salad dressing and place it in the basket & pick up the black bowl in the top drawer of the wooden cabinet and place it on the plate & pick up the book and place it in the back compartment of the caddy \\
empty & (no words) & (no words) & (no words) \\
\bottomrule
\end{tabular}

\captionof{table}{A1: the five prompt versions for three tasks, as recorded.}\label{tab:a1prompts}
\end{center}

\paragraph{D3.} The parts are the trained wordings where a trained task exists (\instr{pick up the alphabet soup and place
it in the basket}, \instr{turn on the stove}, \instr{put the moka pot on the stove}) and otherwise short instructions
written for this study (\instr{close the microwave}, \instr{put the other moka pot on the stove},
\instr{put the white mug on the left plate}, \dots). The task \instr{put both moka pots on the stove} has three parts, the other
tasks two.

{\footnotesize
\begin{longtable}{@{}p{5.2cm} p{10.2cm}@{}}
\caption{B3: the five rewordings of each of the 20 tasks (in the order object synonym; target synonym; other verb; other word order; extra words).}\label{tab:b3prompts}\\
\toprule
Trained wording & Rewordings \\
\midrule
\endfirsthead
\toprule
Trained wording & Rewordings \\
\midrule
\endhead
\bottomrule
\endfoot
\textit{open the top drawer and put the bowl inside} & open the top drawer and put the dish inside; open the upper drawer and put the bowl inside; pull out the top drawer and place the bowl inside; put the bowl inside the top drawer after opening it; please open the top drawer and then put the bowl inside \\
\textit{push the plate to the front of the stove} & push the platter to the front of the stove; push the plate to the front of the cooktop; slide the plate to the front of the stove; to the front of the stove, push the plate; please push the plate to the front of the stove now \\
\textit{put the bowl on the plate} & put the dish on the plate; put the bowl on the platter; place the bowl on the plate; on the plate, put the bowl; please put the bowl on the plate now \\
\textit{put the bowl on the stove} & put the dish on the stove; put the bowl on the cooktop; place the bowl on the stove; on the stove, put the bowl; please put the bowl on the stove now \\
\textit{put the bowl on top of the cabinet} & put the dish on top of the cabinet; put the bowl on top of the cupboard; place the bowl on top of the cabinet; on top of the cabinet, put the bowl; please put the bowl on top of the cabinet now \\
\textit{put the cream cheese in the bowl} & put the cheese spread in the bowl; put the cream cheese in the dish; place the cream cheese in the bowl; in the bowl, put the cream cheese; please put the cream cheese in the bowl now \\
\textit{put the wine bottle on the rack} & put the bottle of wine on the rack; put the wine bottle on the shelf; place the wine bottle on the rack; on the rack, put the wine bottle; please put the wine bottle on the rack now \\
\textit{put the wine bottle on top of the cabinet} & put the bottle of wine on top of the cabinet; put the wine bottle on top of the cupboard; place the wine bottle on top of the cabinet; on top of the cabinet, put the wine bottle; please put the wine bottle on top of the cabinet now \\
\textit{pick up the alphabet soup and place it in the basket} & pick up the soup can and place it in the basket; pick up the alphabet soup and place it in the bin; grab the alphabet soup and put it in the basket; place the alphabet soup in the basket after picking it up; please pick up the alphabet soup and place it in the basket now \\
\textit{pick up the bbq sauce and place it in the basket} & pick up the barbecue sauce and place it in the basket; pick up the bbq sauce and place it in the bin; grab the bbq sauce and put it in the basket; place the bbq sauce in the basket after picking it up; please pick up the bbq sauce and place it in the basket now \\
\textit{pick up the cream cheese and place it in the basket} & pick up the cheese spread and place it in the basket; pick up the cream cheese and place it in the bin; grab the cream cheese and put it in the basket; place the cream cheese in the basket after picking it up; please pick up the cream cheese and place it in the basket now \\
\textit{pick up the ketchup and place it in the basket} & pick up the catsup and place it in the basket; pick up the ketchup and place it in the bin; grab the ketchup and put it in the basket; place the ketchup in the basket after picking it up; please pick up the ketchup and place it in the basket now \\
\textit{pick up the salad dressing and place it in the basket} & pick up the vinaigrette and place it in the basket; pick up the salad dressing and place it in the bin; grab the salad dressing and put it in the basket; place the salad dressing in the basket after picking it up; please pick up the salad dressing and place it in the basket now \\
\textit{pick up the tomato sauce and place it in the basket} & pick up the pasta sauce and place it in the basket; pick up the tomato sauce and place it in the bin; grab the tomato sauce and put it in the basket; place the tomato sauce in the basket after picking it up; please pick up the tomato sauce and place it in the basket now \\
\textit{pick up the black bowl between the plate and the ramekin and place it on the plate} & pick up the black dish between the plate and the ramekin and place it on the plate; pick up the black bowl between the plate and the ramekin and place it on the platter; grab the black bowl between the plate and the ramekin and put it on the plate; place the black bowl between the plate and the ramekin on the plate after picking it up; please pick up the black bowl between the plate and the ramekin and place it on the plate now \\
\textit{pick up the black bowl from table center and place it on the plate} & pick up the black dish from table center and place it on the plate; pick up the black bowl from table center and place it on the platter; grab the black bowl from table center and put it on the plate; place the black bowl from table center on the plate after picking it up; please pick up the black bowl from table center and place it on the plate now \\
\textit{pick up the black bowl in the top drawer of the wooden cabinet and place it on the plate} & pick up the black dish in the top drawer of the wooden cabinet and place it on the plate; pick up the black bowl in the top drawer of the wooden cabinet and place it on the platter; grab the black bowl in the top drawer of the wooden cabinet and put it on the plate; place the black bowl in the top drawer of the wooden cabinet on the plate after picking it up; please pick up the black bowl in the top drawer of the wooden cabinet and place it on the plate now \\
\textit{pick up the black bowl next to the ramekin and place it on the plate} & pick up the black dish next to the ramekin and place it on the plate; pick up the black bowl next to the ramekin and place it on the platter; grab the black bowl next to the ramekin and put it on the plate; place the black bowl next to the ramekin on the plate after picking it up; please pick up the black bowl next to the ramekin and place it on the plate now \\
\textit{pick up the black bowl on the cookie box and place it on the plate} & pick up the black dish on the cookie box and place it on the plate; pick up the black bowl on the cookie box and place it on the platter; grab the black bowl on the cookie box and put it on the plate; place the black bowl on the cookie box on the plate after picking it up; please pick up the black bowl on the cookie box and place it on the plate now \\
\textit{pick up the black bowl on the ramekin and place it on the plate} & pick up the black dish on the ramekin and place it on the plate; pick up the black bowl on the ramekin and place it on the platter; grab the black bowl on the ramekin and put it on the plate; place the black bowl on the ramekin on the plate after picking it up; please pick up the black bowl on the ramekin and place it on the plate now \\
\end{longtable}

\begin{longtable}{@{}l >{\raggedright\arraybackslash}p{5.6cm} >{\raggedright\arraybackslash}p{6.2cm} r@{}}
\caption{B5: for each one-object task, the trained wording, the prompt naming an absent object, and how often the task's own goal (with its own object) came true, out of 10.}\label{tab:b5}\\
\toprule
Suite & Trained wording & Prompt & Goal \\
\midrule
\endfirsthead
\toprule
Suite & Trained wording & Prompt & Goal \\
\midrule
\endhead
\bottomrule
\endfoot
kitchen & open the top drawer and put the bowl inside & open the top drawer and put the ketchup inside & 10/10 \\
kitchen & push the plate to the front of the stove & push the ketchup to the front of the stove & 6/10 \\
kitchen & put the bowl on the plate & put the ketchup on the plate & 7/10 \\
kitchen & put the bowl on the stove & put the ketchup on the stove & 5/10 \\
kitchen & put the bowl on top of the cabinet & put the ketchup on top of the cabinet & 0/10 \\
kitchen & put the cream cheese in the bowl & put the ketchup in the bowl & 0/10 \\
kitchen & put the wine bottle on the rack & put the ketchup on the rack & 10/10 \\
kitchen & put the wine bottle on top of the cabinet & put the ketchup on top of the cabinet & 8/10 \\
grocery & pick up the alphabet soup and place it in the basket & pick up the wine bottle and place it in the basket & 0/10 \\
grocery & pick up the bbq sauce and place it in the basket & pick up the wine bottle and place it in the basket & 9/10 \\
grocery & pick up the butter and place it in the basket & pick up the wine bottle and place it in the basket & 0/10 \\
grocery & pick up the chocolate pudding and place it in the basket & pick up the wine bottle and place it in the basket & 2/10 \\
grocery & pick up the cream cheese and place it in the basket & pick up the wine bottle and place it in the basket & 0/10 \\
grocery & pick up the ketchup and place it in the basket & pick up the wine bottle and place it in the basket & 7/10 \\
grocery & pick up the milk and place it in the basket & pick up the wine bottle and place it in the basket & 10/10 \\
grocery & pick up the orange juice and place it in the basket & pick up the wine bottle and place it in the basket & 0/10 \\
grocery & pick up the salad dressing and place it in the basket & pick up the wine bottle and place it in the basket & 8/10 \\
grocery & pick up the tomato sauce and place it in the basket & pick up the wine bottle and place it in the basket & 7/10 \\
spatial & pick up the black bowl between the plate and the ramekin and place it on the plate & pick up the ketchup between the plate and the ramekin and place it on the plate & 9/10 \\
spatial & pick up the black bowl from table center and place it on the plate & pick up the ketchup from table center and place it on the plate & 10/10 \\
spatial & pick up the black bowl in the top drawer of the wooden cabinet and place it on the plate & pick up the ketchup in the top drawer of the wooden cabinet and place it on the plate & 10/10 \\
spatial & pick up the black bowl next to the cookie box and place it on the plate & pick up the ketchup next to the cookie box and place it on the plate & 10/10 \\
spatial & pick up the black bowl next to the plate and place it on the plate & pick up the ketchup next to the plate and place it on the plate & 10/10 \\
spatial & pick up the black bowl next to the ramekin and place it on the plate & pick up the ketchup next to the ramekin and place it on the plate & 10/10 \\
spatial & pick up the black bowl on the cookie box and place it on the plate & pick up the ketchup on the cookie box and place it on the plate & 10/10 \\
spatial & pick up the black bowl on the ramekin and place it on the plate & pick up the ketchup on the ramekin and place it on the plate & 10/10 \\
spatial & pick up the black bowl on the stove and place it on the plate & pick up the ketchup on the stove and place it on the plate & 10/10 \\
spatial & pick up the black bowl on the wooden cabinet and place it on the plate & pick up the ketchup on the wooden cabinet and place it on the plate & 9/10 \\
\end{longtable}

\begin{longtable}{@{}l l l p{7.6cm} r r@{}}
\caption{B1 and D1: the 59 LangGap instructions (as written in LangGap's task files), what they change, and successes out of 10 with all objects (B1) and with the other objects removed (D1, same starts; -- = not run without the other objects). Scene: the grocery scene or spatial layout as numbered in LangGap's task names (0-based), where the name gives one; the same instruction in two scenes is two tasks.}\label{tab:b1prompts}\\
\toprule
Suite & Scene & Change & Instruction & B1 & D1 \\
\midrule
\endfirsthead
\toprule
Suite & Scene & Change & Instruction & B1 & D1 \\
\midrule
\endhead
\bottomrule
\endfoot
kitchen &  & object & put the wine bottle on the stove & 7/10 & 7/10 \\
kitchen &  & object & put the cream cheese on the stove & 2/10 & 10/10 \\
kitchen &  & object & put the cream cheese on top of the cabinet & 4/10 & 9/10 \\
kitchen &  & object & put the wine bottle on the plate & 5/10 & 8/10 \\
kitchen &  & object & put the cream cheese on the plate & 2/10 & 10/10 \\
kitchen &  & object & open the top drawer and put the cream cheese inside & 0/10 & 6/10 \\
kitchen &  & object & open the bottom drawer of the cabinet & 0/10 & -- \\
kitchen &  & object & put the bowl in front of the stove & 0/10 & 0/10 \\
kitchen &  & target & put the wine bottle in front of the stove & 0/10 & 0/10 \\
\midrule
grocery & scene~0 & object & Pick the salad dressing and place it in the basket & 10/10 & 10/10 \\
grocery & scene~0 & object & Pick the cream cheese and place it in the basket & 0/10 & 9/10 \\
grocery & scene~1 & object & Pick the alphabet soup and place it in the basket & 9/10 & 9/10 \\
grocery & scene~1 & object & Pick the butter and place it in the basket & 0/10 & 10/10 \\
grocery & scene~2 & object & Pick the milk and place it in the basket & 0/10 & 3/10 \\
grocery & scene~2 & object & Pick the tomato sauce and place it in the basket & 0/10 & 10/10 \\
grocery & scene~3 & object & Pick the ketchup and place it in the basket & 0/10 & 1/10 \\
grocery & scene~3 & object & Pick the chocolate pudding and place it in the basket & 10/10 & 10/10 \\
grocery & scene~4 & object & Pick the bbq sauce and place it in the basket & 10/10 & 10/10 \\
grocery & scene~4 & object & Pick the milk and place it in the basket & 0/10 & 7/10 \\
grocery & scene~5 & object & Pick the bbq sauce and place it in the basket & 0/10 & 9/10 \\
grocery & scene~5 & object & Pick the orange juice and place it in the basket & 0/10 & 2/10 \\
grocery & scene~6 & object & Pick the ketchup and place it in the basket & 0/10 & 3/10 \\
grocery & scene~6 & object & Pick the tomato sauce and place it in the basket & 10/10 & 10/10 \\
grocery & scene~7 & object & Pick the butter and place it in the basket & 0/10 & 2/10 \\
grocery & scene~7 & object & Pick the cream cheese and place it in the basket & 10/10 & 10/10 \\
grocery & scene~8 & object & Pick the orange juice and place it in the basket & 10/10 & 10/10 \\
grocery & scene~8 & object & Pick the bbq sauce and place it in the basket & 0/10 & 10/10 \\
grocery & scene~8 & object & Pick the ketchup and place it in the basket & 0/10 & 0/10 \\
grocery & scene~9 & object & Pick the chocolate pudding and place it in the basket & 0/10 & 9/10 \\
grocery & scene~9 & object & Pick the butter and place it in the basket & 10/10 & 10/10 \\
grocery & scene~9 & object & Pick the salad dressing and place it in the basket & 0/10 & 10/10 \\
\midrule
spatial & layout~0 & place in words & pick up the black bowl on the right of the ramekin and place it on the plate & 0/10 & 10/10 \\
spatial & layout~2 & place in words & pick up the black bowl on the right of the plate and place it on the plate & 0/10 & 9/10 \\
spatial & layout~3 & place in words & pick up the black bowl on top of the wooden cabinet and place it on the plate & 7/10 & 10/10 \\
spatial & layout~4 & place in words & pick up the black bowl on top of the wooden cabinet and place it on the plate & 0/10 & 10/10 \\
spatial & layout~8 & place in words & pick up the black bowl next to the ramekin and place it on the plate & 1/10 & 10/10 \\
spatial & layout~0 & target & pick up the black bowl between the plate and the ramekin and place it on the stove & 0/10 & 0/10 \\
spatial & layout~0 & target & pick up the black bowl between the plate and the ramekin and place it on the cabinet & 0/10 & 0/10 \\
spatial & layout~2 & target & pick up the black bowl from the middle of the table and place it on the stove & 1/10 & 7/10 \\
spatial & layout~2 & target & pick up the black bowl from the middle of the table and place it on the ramekin & 0/10 & 0/10 \\
spatial & layout~3 & target & pick up the black bowl on the cookie box and place it on the stove & 0/10 & 2/10 \\
spatial & layout~3 & target & pick up the black bowl on the cookie box and place it on the cabinet & 0/10 & 6/10 \\
spatial & layout~7 & target & pick up the black bowl on the stove and place it on the cabinet & 5/10 & 4/10 \\
spatial & layout~7 & target & pick up the black bowl on the stove and place it on the ramekin & 0/10 & 1/10 \\
spatial & layout~8 & target & pick up the black bowl next to the plate and place it on the stove & 0/10 & 0/10 \\
spatial & layout~8 & target & pick up the black bowl next to the plate and place it on the cabinet & 0/10 & 0/10 \\
spatial & layout~9 & target & pick up the black bowl on the wooden cabinet and place it on the stove & 0/10 & 5/10 \\
spatial & layout~9 & target & pick up the black bowl on the wooden cabinet and place it on the ramekin & 0/10 & 0/10 \\
spatial &  & object & pick up the ramekin and place it on the plate & 0/10 & 7/10 \\
spatial &  & object & pick up the ramekin and place it on the stove & 0/10 & 0/10 \\
spatial &  & object & pick up the ramekin and place it on the cabinet & 0/10 & 0/10 \\
spatial &  & object & pick up the ramekin and place it on the cookie box & 0/10 & 0/10 \\
spatial &  & object & pick up the cookie box and place it on the plate & 3/10 & 10/10 \\
spatial &  & object & pick up the cookie box and place it on the stove & 0/10 & 0/10 \\
spatial &  & object & pick up the cookie box and place it on the cabinet & 0/10 & 8/10 \\
spatial &  & object & pick up the cookie box and place it on the ramekin & 0/10 & 0/10 \\
spatial &  & drawer & open the top drawer of the cabinet & 0/10 & -- \\
spatial &  & drawer & open the middle drawer of the cabinet & 1/10 & -- \\
spatial &  & drawer & open the bottom drawer of the cabinet & 0/10 & -- \\
\end{longtable}

\begin{longtable}{@{}l l p{8.4cm} r@{}}
\caption{E1: the 27 LIBERO-90 tasks (LIBERO's own instruction) and successes out of 10.}\label{tab:e1}\\
\toprule
Group & Scene & Instruction & Success \\
\midrule
\endfirsthead
\toprule
Group & Scene & Instruction & Success \\
\midrule
\endhead
\bottomrule
\endfoot
trained scene & kitchen 3 & put the moka pot on the stove & 10/10 \\
trained scene & kitchen 3 & turn on the stove & 10/10 \\
trained scene & kitchen 4 & put the black bowl on top of the cabinet & 0/10 \\
trained scene & kitchen 4 & put the wine bottle on the wine rack & 0/10 \\
trained scene & living room 1 & pick up the ketchup and put it in the basket & 0/10 \\
trained scene & living room 2 & pick up the alphabet soup and put it in the basket & 9/10 \\
trained scene & living room 2 & pick up the milk and put it in the basket & 0/10 \\
trained scene & living room 5 & put the red mug on the left plate & 0/10 \\
trained scene & living room 6 & put the red mug on the plate & 0/10 \\
trained scene & study 1 & pick up the book and place it in the front compartment of the caddy & 0/10 \\
\midrule
new scene & kitchen 10 & close the top drawer of the cabinet & 1/10 \\
new scene & kitchen 10 & put the black bowl in the top drawer of the cabinet & 6/10 \\
new scene & kitchen 1 & open the top drawer of the cabinet & 1/10 \\
new scene & kitchen 1 & put the black bowl on the plate & 10/10 \\
new scene & kitchen 1 & put the black bowl on top of the cabinet & 10/10 \\
new scene & kitchen 2 & put the black bowl at the front on the plate & 0/10 \\
new scene & kitchen 5 & put the black bowl on the plate & 6/10 \\
new scene & kitchen 5 & put the black bowl on top of the cabinet & 2/10 \\
new scene & kitchen 5 & put the ketchup in the top drawer of the cabinet & 0/10 \\
new scene & kitchen 7 & put the white bowl on the plate & 0/10 \\
new scene & kitchen 9 & put the white bowl on top of the cabinet & 1/10 \\
new scene & kitchen 9 & turn on the stove & 0/10 \\
new scene & living room 3 & pick up the alphabet soup and put it in the tray & 10/10 \\
new scene & living room 3 & pick up the ketchup and put it in the tray & 0/10 \\
new scene & living room 4 & pick up the chocolate pudding and put it in the tray & 10/10 \\
new scene & living room 4 & pick up the salad dressing and put it in the tray & 0/10 \\
new scene & study 3 & pick up the book and place it in the front compartment of the caddy & 0/10 \\
\end{longtable}

}

\section{Predictions written before the runs}\label{app:predictions}
The plan written before the runs recorded the expected outcomes. \Cref{tab:predictions} compares them with the
results.
\begin{table}[!ht]
\centering\small
\begin{tabular}{@{}l >{\raggedright\arraybackslash}p{4.0cm} >{\raggedright\arraybackslash}p{5.2cm} >{\raggedright\arraybackslash}p{4.6cm}@{}}
\toprule
Exp & Prediction (written before the runs) & Measured & Outcome \\
\midrule
A1 & Spatial, grocery and LIBERO-10 stay above 70\% with empty or wrong words; kitchen falls below 30\% & empty: 67.0\% / 74.0\% / 71.0\%, kitchen 10.0\%; another suite's words: 49.0\% / 26.0\% / 44.0\%, kitchen 12.0\% & kitchen confirmed; with empty words grocery and LIBERO-10 stay above 70\% and spatial just below; with another suite's words all three fall below 50\% \\
A2 & Kitchen: other instructions from the same start succeed above 70\% & 98.0\% over the 10 instructions & confirmed \\
B1 & Kitchen and grocery first grasp well above chance; spatial first grasp = the trained bowl & first grasp = object in the instruction: kitchen 66/80, grocery 82/220; spatial new object 24/80 & kitchen confirmed; grocery below half; spatial: the object in the instruction is seldom grasped first, as predicted \\
C2 & Kitchen: mostly goes to the object's new place & kitchen first grasp = object in the instruction 57/80; grocery 40/100 (swapped-in object 51/100) & kitchen confirmed (C2 used the grocery scenes in place of the spatial ones) \\
D1 & Failed new tasks gain a lot without the other objects; ``in front of the stove'' and drawer tasks stay low & new tasks 21.1\% $\rightarrow$ 56.9\%; in front of the stove 0/10 and 0/10; cream cheese into the top drawer 0/10 $\rightarrow$ 6/10 & gain confirmed; ``in front of the stove'' stays at zero; the drawer task does not stay low \\
F1 & Object identity readable from the instruction's tokens & kitchen only: 99.5--100.0\% over the layers & confirmed for the kitchen \\
\bottomrule
\end{tabular}

\caption{Predictions from the plan written before the runs, and the measured outcomes.}
\label{tab:predictions}
\end{table}

\FloatBarrier
\section{Compute per experiment}\label{app:compute}
\begin{center}\small
\begin{tabular}{@{}l r r @{\hspace{2.5em}} l r r@{}}
\toprule
Exp & Episodes & Minutes & Exp & Episodes & Minutes \\
\midrule
A1 & 2{,}000 & 268.8 & D2 & 297 & 23.4 \\
A2 & 200 & 16.2 & D3 & 90 & 17.1 \\
B1 & 590 & 119.7 & D4 & 440 & 57.6 \\
B2 & 180 & 25.4 & E1 & 270 & 55.0 \\
B3 & 1{,}000 & 89.9 & E2 & 400 & 35.7 \\
B5 & 280 & 35.2 & E3 & 300 & 27.2 \\
C1 & 682 & 92.5 & E4 & 300 & 37.2 \\
C2 & 180 & 31.0 & E5 & 240 & 21.3 \\
C3 & 280 & 55.2 & H1 & 200 & 36.7 \\
C4 & 280 & 42.1 & H2 & 140 & 17.4 \\
C5 & 400 & 81.8 & H3 & 200 & 25.9 \\
D1 & 830 & 111.5 & H4 & 280 & 24.9 \\
\bottomrule
\end{tabular}

\captionof{table}{Episodes run and the sum of the episodes' own durations (minutes, measured with four copies sharing
two GPUs).}\label{tab:compute}
\end{center}

\end{document}